\documentclass[11pt,a4paper]{article}

\usepackage[utf8]{inputenc}
\usepackage[T1]{fontenc}
\usepackage{lmodern}
\usepackage[margin=1in]{geometry}
\usepackage{amsmath,amssymb,amsthm,mathtools,bm}
\usepackage{mathrsfs}
\usepackage{booktabs,array,multirow}
\usepackage{graphicx}
\usepackage{enumitem}
\usepackage{hyperref}
\usepackage{algorithm}
\usepackage{algpseudocode}
\usepackage[authoryear, round]{natbib}
\usepackage[capitalize,noabbrev]{cleveref}

\usepackage[round]{natbib}

\usepackage{graphicx} 
\usepackage{xcolor}
\usepackage{array}

\usepackage{amsmath,amssymb,amsthm}
\usepackage{hyperref}
\usepackage{bm}
\usepackage{enumitem}
\usepackage{booktabs,colortbl}
\usepackage[capitalize,noabbrev]{cleveref}
\newcommand{\N}{\mathbb{N}}
\newcommand{\R}{\mathbb{R}}
\newcommand{\E}{\mathbb{E}}
\newcommand{\Z}{\mathbb{Z}}
\newcommand{\Prob}{\mathbb{P}}

\newcommand{\cB}{\mathcal{B}}
\newcommand{\cD}{\mathcal{D}}
\newcommand{\cF}{\mathcal{F}}
\newcommand{\cZ}{\mathcal{Z}}

\newcommand{\cN}{\mathcal{N}}
\newcommand{\cT}{\mathcal{T}}
\newcommand{\bX}{\mathbf{X}}
\newcommand{\bY}{\mathbf{Y}}
\newcommand{\btheta}{\bm{\theta}}
\newcommand{\Mrho}{M_{\rho}}

\newcommand{\supp}{\operatorname{supp}}
\newcommand{\Clip}{\mathrm{Clip}}
\newcommand{\Read}{\mathrm{Read}}
\newcommand{\Emb}{\mathrm{Embed}}
\newcommand{\Attn}{\mathrm{Attn}}
\newcommand{\FFN}{\mathrm{FFN}}
\newcommand{\TF}{\mathrm{TF}}

\newcommand{\dff}{d_{\mathrm{ff}}}
\newcommand{\de}{d_e}

\newcommand{\TFest}{\widetilde{f}_{\mathrm{TF}}}
\newcommand{\Kst}{\mathsf{K}}

\newcommand{\ind}{\mathbf{1}}

\DeclareMathOperator{\relu}{ReLU}

\DeclareMathOperator{\Embed}{Embed}

\theoremstyle{plain}
\newtheorem{theorem}{Theorem}[section]
\newtheorem{proposition}[theorem]{Proposition}
\newtheorem{lemma}[theorem]{Lemma}
\newtheorem{corollary}[theorem]{Corollary}
\newtheorem{assumption}{Assumption}[section]

\theoremstyle{definition}
\newtheorem{definition}[theorem]{Definition}

\theoremstyle{remark}
\newtheorem{remark}[theorem]{Remark}

\begin{document}

\title{Softmax Transformers Adaptively Learn Heterogeneous Functions in In-Context Nonparametric Regression}

\author{
    \begin{tabular}{c}
        Thomas Anato$^{*}$ \\ CentraleSupélec / RIKEN AIP
    \end{tabular}
    \and
    \begin{tabular}{c}
        Mana Sakai$^{*}$ \\ The University of Tokyo/  RIKEN AIP
    \end{tabular}
    \and
    \begin{tabular}{c}
    Masaaki Imaizumi \\ The University of Tokyo / RIKEN AIP / Kyoto University
    \end{tabular}
}

\date{}

\begingroup
\renewcommand{\thefootnote}{*}
\footnotetext[1]{Co-first authors.}
\endgroup

\maketitle

\begin{abstract}
    We investigate the generalization performance of Transformers in an in-context nonparametric regression setting.
    While Transformers have been shown to learn general classes of smooth functions in-context, it remains unclear whether Transformers can learn functions whose smoothness varies across the input domain.
    In this study, we show that softmax Transformers can adapt to spatially heterogeneous smoothness in in-context nonparametric regression over Besov classes, including those with a small integrability index.
    Specifically, we prove that Transformers can achieve a minimax optimal rate up to a logarithmic factor by adapting to local variations in smoothness across the input domain.
    A key aspect of our proof is that softmax attention enables Transformers to approximate a multiscale estimation procedure that selects among bandwidths of a fixed-order kernel.
\end{abstract}

\section{Introduction}

The theoretical properties of Transformers \citep{vaswani2017attention} have been investigated from several complementary perspectives, including approximation theory, computational expressivity, and statistical learning theory.
\citet{yun2020universal} establish universal approximation results for continuous sequence-to-sequence functions.
Other studies demonstrate the Turing completeness of hard-attention architectures \citep{perez2021attention} and derive capacity bounds that connect the inductive biases of self-attention to sample complexity \citep{edelman2022inductive}.
While these results characterize the expressive power of Transformers, a further question is how this expressive power translates into statistically efficient inference from a finite set of observations.

In-context learning (ICL) provides a setting in which this question can be studied directly: a pretrained Transformer predicts on a new task using examples supplied in its prompt. 
Recent work has established statistical guarantees for this setup.
\citet{kim2024minimax} prove nearly minimax optimal rates for nonparametric regression, including Besov classes with integrability index $p\geq 2$. 
For H\"older regression, \citet{ching2026efficient} obtain minimax optimal rates through an efficient implementation of local polynomial estimation.
Further results establish adaptation to task-level smoothness and robustness to shifts in the task distribution \citep{ma2026optimal}, as well as nearly optimal dynamic regret in nonstationary bandit environments \citep{chen2025dynamic}.
Inference-time feature learning has also been theoretically established for single-index models, demonstrating that nonlinear attention can adapt to a task using its observed context \citep{nishikawa2025feature}.

A remaining challenge is optimal in-context estimation of functions with \emph{spatially heterogeneous smoothness}, whose regularity varies across the input domain.
For example, in spectral reconstruction, pretraining on related spectra could help recover a new spectrum from a limited number of observations.
When spectra exhibit narrow peaks at varying locations and widths on otherwise smooth backgrounds, the estimator needs to adapt its resolution not only across tasks but also within each task.

Besov spaces with a small integrability index $p\in[1,2)$ provide a natural framework for such heterogeneity, as they penalize spatially concentrated irregularities less strongly.
In this regime, classical linear estimators can be rate-suboptimal, motivating nonlinear spatial adaptation \citep{donoho1998minimax,lepski1997optimal}.
The limitation of nonadaptive representations for $p<2$ is also identified in the ICL analysis of \citet{kim2024minimax}.

In this work, we show that Transformers with softmax activation achieve spatial adaptivity and optimality in in-context nonparametric regression with spatially heterogeneous functions.
Specifically, we consider a setting in which each task is generated from a function in the Besov space $\cB_{p,q}^{s}([0,1])$ with $1\le p,q\le \infty$ and a smoothness index $s>(1/p-1/2)_{+}$ including the heterogeneous regime $p \in [1,2)$.
Under the stated assumptions and a sufficiently large pretraining budget, our risk bound achieves the rate
\begin{equation}
    \widetilde{O}\left( N^{-\frac{2s}{2s+1}} \right),
\end{equation}
where $N$ is the number of observations in each context and $\widetilde{O}$ suppresses logarithmic factors.
We give a matching minimax lower bound up to logarithmic factors and show that, under uniform design, clipped affine-in-response rules are rate-suboptimal in the heterogeneous regime.
These results imply that even for classes with strong spatial heterogeneity ($p \in [1,2)$), Transformers can achieve optimality by acquiring spatial adaptation, a capability not captured by previous theoretical guarantees.
A summary is provided in Table \ref{tab:intro-besov-scope}.

\begin{table}[t]
\centering
\caption{Risk rates of in-context estimation over one-dimensional Besov classes as the context length $N$ grows.
Each rate holds under the corresponding result's assumptions and with sufficient pretraining.
Our result requires $s>(1/p-1/2)_{+}$, while \citet{kim2024minimax} assume $s>1/p$.
$\widetilde O$ suppresses logarithmic factors.
The shaded cell highlights the heterogeneous regime covered by this work.}
\label{tab:intro-besov-scope}
\begingroup
\small
\setlength{\tabcolsep}{6pt}
\renewcommand{\arraystretch}{1.35}
\begin{tabular}{
  >{\raggedright\arraybackslash}m{\dimexpr .40\linewidth-2\tabcolsep\relax}
  >{\centering\arraybackslash}m{\dimexpr .30\linewidth-2\tabcolsep\relax}
  >{\centering\arraybackslash}m{\dimexpr .30\linewidth-2\tabcolsep\relax}
  }
\toprule
\textbf{ICL method / guarantee}
  & \textbf{Besov classes:} $2\le p\le\infty$
  & \textbf{Besov classes:} $1\le p<2$ \\
\midrule
Representation-based ICL\newline
\citet{kim2024minimax}
  & $\widetilde O\!\left(N^{-\frac{2s}{2s+1}}\right)$
  & Not covered \\
\addlinespace[3pt]
\textbf{Softmax Transformer ICL  (this work)}
  & $\widetilde O\!\left(N^{-\frac{2s}{2s+1}}\right)$
  & \cellcolor{black!8}
    $\widetilde O\!\left(N^{-\frac{2s}{2s+1}}\right)$ \\
\bottomrule
\end{tabular}
\endgroup
\par\smallskip
\begin{minipage}{\linewidth}
\end{minipage}
\end{table}

The key technique of our proof is a constructive approximation of a spatially adaptive estimator based on Lepski's procedure \citep{lepski1997optimal}.
At each query location, this procedure compares kernel estimates across multiple bandwidths and selects a proper bandwidth whose estimate is compatible with the others.
We show that a Transformer can reproduce this selection mechanism by combining the computation of kernel estimates with comparisons across bandwidths.
Softmax attention plays a central role in the construction: it aggregates and routes the quantities needed for the candidate estimates, and implements a smooth approximation to the final bandwidth selection.
We show that the resulting mean squared approximation error is of order $O(N^{-1})$ and combine this construction with covering-number bounds to obtain the pretraining guarantee.

\subsection{Basic Notation}
\label{sec:notation}

We write $\N=\{1,2,\ldots\}$.
For $n\in\N$, we set $[n]:=\{1,\ldots,n\}.$
For $x=(x_1,\ldots,x_d)\in\R^d$, we use the supremum norm $\|x\|_\infty:=\max_{1\leq i\leq d}|x_i|.$
For a matrix $A=(A_{ij})\in\R^{p\times q}$, we use the entrywise supremum norm $\|A\|_\infty:=\max_{1\leq i\leq p,\ 1\leq j\leq q}|A_{ij}|.$
For $1\le p<\infty$, let $L^{p}([0,1])$ denote the family of Lebesgue-measurable functions $f:[0,1]\to\R$ such that $\|f\|_{L^{p}([0,1])}:=(\int_{0}^{1}|f(x)|^{p}dx)^{1/p}<\infty$.
For $p=\infty$, we use the essential supremum norm.
For an event $E$, we denote by $\ind_E$, or equivalently by $\ind\{E\}$, its indicator function.
For a metric space $(\cF,d)$, let $\cN(\varepsilon,\cF,d)$ denote the $\varepsilon$-covering number of $\cF$.
We use this notion for classes of functions equipped with the supremum distance $\|f-g\|_\infty:=\sup_{u}|f(u)-g(u)|$.
Throughout the paper, we use $C>0$ to denote positive constants that may change from line to line.

\section{Preliminary}
\label{sec:setup}

\subsection{In-Context Nonparametric Regression}\label{sec:contexts}

The covariates are drawn from a design distribution $\mu_X$ on $[0,1]$, which we assume to admit a density, still denoted by $\mu_X$, with respect to Lebesgue measure.
We assume that $\mu_X\in C^{2}([0,1])$, and there exist constants $0<\mu_{\min}\le\mu_{\max}<\infty$ such that
$0<\mu_{\min}\le\mu_X(x)\le\mu_{\max}$, for every $x\in[0,1]$.

Let $\Pi$ be a probability distribution on a class of measurable functions.
For each training task $t\in[T]$, we independently sample $ f_0^{(t)}\sim\Pi . $
Conditionally on $f_0^{(t)}$, the in-context observations are generated by
\begin{equation*}
  Y_i^{(t)} = f_0^{(t)}\big(X_i^{(t)}\big)+\xi_i^{(t)},
  ~
  X_i^{(t)}\sim\mu_X,~ \xi_i^{(t)}\sim N\big(0,\sigma_\xi^{2}\big),
\end{equation*}
for $i\in[N]$, where the covariates and noise variables are mutually independent conditional on $f_{0}^{(t)}$.
We collect the covariates and responses into vectors and write $\bX^{(t)}:=(X_1^{(t)},\dots,X_N^{(t)})\in[0,1]^{N}$ and $\bY^{(t)}:=(Y_1^{(t)},\dots,Y_N^{(t)})\in\R^{N}$.
Conditionally on $f_0^{(t)}$, we then draw a query point and its response in the same way: $x^{(t)}\sim\mu_X$ and $y^{(t)}\mid x^{(t)}\sim N(f_0^{(t)}(x^{(t)}),\sigma_\xi^{2})$, independently of $(\bX^{(t)},\bY^{(t)})$.
We write $Z^{(t)} := (\bX^{(t)},\bY^{(t)},x^{(t)})\in\cZ_N$ for the \emph{prompt} of task $t$, where $\cZ_N := [0,1]^{N}\times\R^{N}\times[0,1]$.
Neither the regression function $f_0^{(t)}$ nor the query response $y^{(t)}$ is part of the prompt.
An \emph{in-context estimator} is a measurable map $f:\cZ_N\to\R$, and the training sample is $\cD_T := \{(Z^{(t)},y^{(t)})\}_{t=1}^{T}$.

At test time a task is generated in the same way; we then drop the superscript and write $Z=(\bX,\bY,x)$ and $y$.
The goal of in-context learning is to estimate $f_0(x)$ from $Z$ alone.

\subsubsection{Besov Spaces for Heterogeneous Functions}

To model spatially heterogeneous smoothness, we use \emph{Besov spaces}, which characterize smoothness through differences across multiple resolutions.
Among the equivalent characterizations of Besov spaces, we use the one based on moduli of smoothness.
See \cite{gine2015mathematical} for further details on Besov spaces.

We first define the $m$-th forward difference of a function.
The $m$-th difference below vanishes for polynomials of degree less than $m$, so it measures departures from local polynomial behavior at scale $\rho$.
Let $m$ be an integer satisfying $m>s$.
For $\rho>0$, define the $m$-th forward difference by
\[
    \Delta_{\rho}^{m}f(x)
    =\sum_{\ell=0}^{m}(-1)^{m-\ell}\binom{m}{\ell}f(x+\ell\rho)1\{x\in[0,1-m\rho]\}
    .
\]
Then, for the integrability index $p \geq 1$ and $f\in L^{p}([0,1])$, we define the $m$-th modulus of smoothness
\[
    \omega_{m}(f,t)_{p}
    =\sup_{0<\rho\le t}\|\Delta_{\rho}^{m}f\|_{L^{p}([0,1])}
    ,\qquad t>0,
\]
which aggregates these departures over locations and considers all increments up to size $t$.
This permits a function to be smooth over most of the domain while having localized irregularities.

\begin{definition}[Besov space on the unit interval]\label{def:besov-interval}
    For $1\le p,q\le\infty$ and $s>0$, define $\|f\|_{\cB_{p,q}^{s}}=\|f\|_{L^{p}([0,1])}+|f|_{\cB_{p,q}^{s}}$, where $|f|_{\cB_{p,q}^{s}}$ is given by
    \begin{align*}
        |f|_{\cB_{p,q}^{s}}
        =
        \begin{cases}
            \displaystyle
            \left(\int_{0}^{\infty}\bigl[t^{-s}\omega_{m}(f,t)_{p}\bigr]^q\frac{dt}{t}\right)^{1/q},
            &1\le q<\infty
            ,\\
            \displaystyle
            \sup_{0<t}t^{-s}\omega_{m}(f,t)_{p},
            &q=\infty
            .
        \end{cases}
    \end{align*}
    The Besov space $\cB_{p,q}^{s}([0,1])$ is defined by $\cB_{p,q}^{s}([0,1])=\{f\in L^{p}([0,1]):\|f\|_{\cB_{p,q}^{s}}<\infty\}$.
    For $M_f,B_f>0$, we also define the closed ball $\cB_{p,q}^{s}(M_{f},B_{f})=\{f\in \cB_{p,q}^{s}([0,1]):\|f\|_{\cB_{p,q}^{s}}\le M_{f}, \|f\|_{\infty}\le B_{f}\}$.
\end{definition}

For the risk guarantees below, we assume $s>(1/p-1/2)_{+}$ and the task distribution $\Pi$ satisfies $\Pi(\cB_{p,q}^{s}(M_f,B_f))=1$ .
Thus, each training and test regression function belongs to this ball almost surely.

\begin{figure}[htbp]
    \centering
    \includegraphics[width=0.6\linewidth]{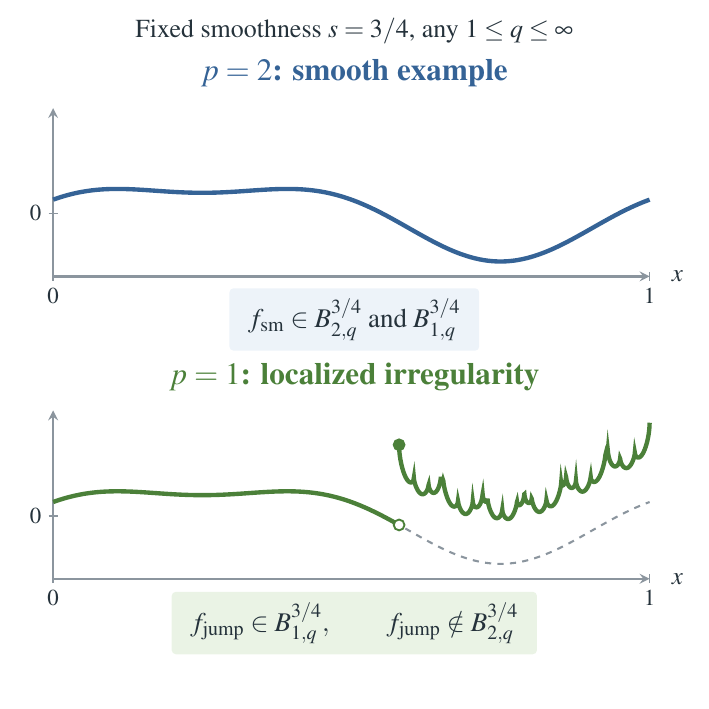}
    \caption{Spatial heterogeneity at fixed Besov smoothness $s=3/4$.
    For every $1\le q\le\infty$, the smooth function $f_{\rm sm}(x)=0.30\sin(2\pi x)+0.12\cos(4\pi x)$ (top) belongs to both $\cB^{3/4}_{2,q}$ and $\cB^{3/4}_{1,q}$.
    The bottom function agrees with $f_{\rm sm}$ to the left of $x=0.58$, jumps upward by $0.7$, and has additional square-root cusps on its right-hand branch.
    Its finite total variation and nonzero jump imply $f_{\rm jump}\in \cB^{3/4}_{1,q}$ but $f_{\rm jump}\notin \cB^{3/4}_{2,q}$.
    The dashed curve shows $f_{\rm sm}$.
    The differing local regularity illustrates the spatial heterogeneity permitted by smaller $p$.
    }
    \label{fig:example_besov}
\end{figure}

The three indices $s,p,q$ have different roles: the smoothness index $s$ controls how quickly the differences decay as the scale decreases, the integrability index $p$ controls how strongly spatially concentrated irregularities are penalized, and $q$ controls summability across scales.
Figure \ref{fig:example_besov} illustrates the types of spatial heterogeneity permitted by different values of $p$ at fixed $s$.

\subsection{Transformer Model}\label{sec:tf-model}

We introduce a Transformer model that takes $S$ tokens as input.
We represent $S$ tokens as the columns of $H=[h_1,\ldots,h_S]\in\R^{d_e\times S}$, where $d_e$ is the embedding dimension.
A Transformer consists of multiple blocks, each containing a self-attention layer and a feed-forward layer, both equipped with residual connections.
The construction in Appendix~\ref{app:tokenization} uses $S=N+M_{\rho}+1$ tokens: $N$ data tokens, $M_{\rho}$ bandwidth tokens, and one auxiliary token.

\subsubsection{Token-Wise Feed-Forward Layer}\label{sec:ff-layer}
We first introduce a feed-forward layer which acts token-wise.
Write $\relu(t)=\max\{t,0\}$, applied entrywise to vectors and matrices.
\begin{definition}[Feed-forward layer]\label{def:ff}
For $\theta_{\mathrm{ff}}=(W_1,W_2)$ with $W_1\in\R^{d_{\mathrm{ff}}\times d_e}$ and $W_2\in\R^{d_e\times d_{\mathrm{ff}}}$, define
\begin{equation}\label{eq:ff-layer}
    \FFN_{\theta_{\mathrm{ff}}}(H)
    :=H+W_2\relu(W_1H).
\end{equation}
Here $d_{\mathrm{ff}}$ is the hidden width and $\|\theta_{\mathrm{ff}}\|_\infty :=\max\{\|W_1\|_\infty,\|W_2\|_\infty\}$ is the entrywise parameter norm.
The same map $h\mapsto h+W_2\relu(W_1h)$ acts on every token; token-specific operations use type indicators and gating (Lemma~\ref{lem:gating}).
\end{definition}

\begin{remark}[Bias terms]\label{rem:bias}
The constant coordinate in the embedding of Appendix~\ref{app:tokenization} implements affine maps without explicit biases.
Adding biases would contribute $L(d_{\mathrm{ff}}+d_e)$ parameters and leave the order of the covering bound in Proposition~\ref{prop:covering} unchanged.
\end{remark}

\subsubsection{Self-Attention Layer}\label{sec:attn-layer}
We next introduce the self-attention layer.
Let $\sigma(z)_i=e^{z_i}/\sum_j e^{z_j}$ denote softmax.
$M$ denotes the number of heads, whereas $\Mrho$ denotes the number of bandwidths.
\begin{definition}[Self-attention layer]\label{def:attn}
For $\theta_{\mathrm{att}}=\{(Q_m,K_m,V_m)\}_{m=1}^M$ with $Q_m,K_m,V_m\in\R^{d_e\times d_e}$, the scores and row-wise attention weights are
\begin{align}
    \notag
    &\mathbf{S}_m(H):=(d_e)^{-1/2}(Q_mH)^\top(K_mH)
    \in\R^{S\times S}, \\
    &[A_m(H)]_{jk}:=\sigma\bigl(\mathbf{S}_m(H)_{j,\cdot}\bigr)_k,
    \qquad j,k\in[S].\label{eq:attn-weights}
\end{align}
The attention layer with a residual connection is
\begin{equation}\label{eq:attn-layer}
    \mathrm{Attn}_{\theta_{\mathrm{att}}}(H)
    :=H+\sum_{m=1}^M(V_mH)A_m(H)^\top.
\end{equation}
\end{definition}

Token $j$ receives $\sum_{m,k}[A_m(H)]_{jk}V_mh_k$: queries and keys determine the weights, and values carry the transferred information.
We set $\|\theta_{\mathrm{att}}\|_\infty :=\max_{m\in[M]}\max\{\|Q_m\|_\infty,\|K_m\|_\infty,\|V_m\|_\infty\}$.

\begin{remark}[Uniform averaging]\label{rem:uniform-head}
If $Q_m=0$ or $K_m=0$, then $[A_m(H)]_{jk}=1/S$, so the head broadcasts $S^{-1}\sum_k V_mh_k$ to every token.
Although the weights are nonnegative, the values may be signed, allowing the kernel averages used in Section~\ref{sec:Lepski}.
\end{remark}

\subsubsection{Transformer Architecture}\label{sec:tf-arch}

We introduce the Transformer model based on the layers defined above.
For $R_{\mathrm{act}}>0$, let $\Clip_{R_{\mathrm{act}}}(t)=\max\{-R_{\mathrm{act}},\min\{t,R_{\mathrm{act}}\}\}$, applied entrywise.
\begin{definition}[Clipped Transformer block]\label{def:tf}
Write $\theta^{(\ell)}=(\theta_{\mathrm{att}}^{(\ell)}, \theta_{\mathrm{ff}}^{(\ell)})$ and $\btheta=(\theta^{(1)},\ldots,\theta^{(L)})$, with $\|\theta^{(\ell)}\|_\infty :=\max\{\|\theta_{\mathrm{att}}^{(\ell)}\|_\infty, \|\theta_{\mathrm{ff}}^{(\ell)}\|_\infty\}$ and $\|\btheta\|_\infty:=\max_{\ell\in[L]}\|\theta^{(\ell)}\|_\infty$.
Starting from $H^{(0)}=H$, define
\begin{equation}\label{eq:tf-recursion}
    H^{(\ell)}:=\Clip_{R_{\mathrm{act}}}\!\left[
    \FFN_{\theta_{\mathrm{ff}}^{(\ell)}}\!\left(
    \mathrm{Attn}_{\theta_{\mathrm{att}}^{(\ell)}}(H^{(\ell-1)})
    \right)\right]
\end{equation}
for $\ell\in[L]$.
The resulting map is $\mathrm{TF}_{\btheta,R_{\mathrm{act}}}:\R^{d_e\times S}\to\R^{d_e\times S}$, $\mathrm{TF}_{\btheta,R_{\mathrm{act}}}(H)=H^{(L)}$.
\end{definition}

\begin{remark}[Role of clipping]\label{rem:clip-role}
Clipping bounds the intermediate activations for the stability and covering arguments.
The choice $R_{\mathrm{act}}=\Theta(N)$ in Theorem~\ref{thm:main} is sufficiently large to leave the constructed computations unchanged, as verified in Appendix~\ref{sec:calibration}.
\end{remark}

Finally, we define the function class induced by this Transformer architecture.
Let $\cT(d_e,d_{\mathrm{ff}},L,$ $M,B_\theta,R_{\mathrm{act}})$ be the class in Definition~\ref{def:tf} with the indicated dimensions and $\|\btheta\|_\infty\le B_\theta$.
To obtain an estimator, use the fixed embedding $\Embed_{d_e}:\cZ_N\to\R^{d_e\times S}$ of Definition~\ref{def:embedding} and the read map
\begin{equation}\label{eq:read}
    \Read_B(H):=\Clip_B(H_{1,S}).
\end{equation}
The embedding is fixed and parameter-free, and it contains $N$ data tokens, $M_{\rho}$ bandwidth tokens, and one auxiliary token.
The response in each data token is clipped at level $B_Y$.
Thus, the embedding depends on $N$, $M_{\rho}$, and $B_Y$, although we suppress this in the notation.
The specific choice of $B_Y$ used in our construction is given in Theorem~\ref{thm:main}.

\begin{definition}[Transformer class]\label{def:tf-class}
The class of maps $\cZ_N\to[-B,B]$ is
\begin{align}
    &\cF(d_e,d_{\mathrm{ff}},L,M,B_\theta,R_{\mathrm{act}},B):=\left\{
    \begin{aligned}
        &\Read_B\circ\mathrm{TF}_{\btheta,R_{\mathrm{act}}}\circ\Embed_{d_e}\\
        &\quad:\mathrm{TF}_{\btheta,R_{\mathrm{act}}}
        \in\cT(d_e,d_{\mathrm{ff}},L,M,B_\theta,R_{\mathrm{act}})
    \end{aligned}
    \right\}.
\end{align}
\end{definition}

\subsection{Transformer-Based In-Context Estimator}\label{sec:icl}

We are given a training sample $\cD_T=\{(Z^{(t)},y^{(t)})\}_{t=1}^{T}$ generated as described in Section~\ref{sec:contexts}.
In particular, the $T$ pairs $(Z^{(t)},y^{(t)})$ are i.i.d., with each pair associated with its own latent regression function $f_0^{(t)}\sim\Pi$.

We define the estimator using a Transformer model.
Given the class of Transformers $\cF_N=\cF(d_e,d_{\mathrm{ff}},L,M,B_\theta,R_{\mathrm{act}},B)$, we define the empirical risk
\[
    \hat{R}_T(f)
    := \frac{1}{T}\sum_{t=1}^{T}\Big(y^{(t)} - f\big(Z^{(t)}\big)\Big)^{2}
\]
and the estimator
\begin{equation}\label{eq:emp-risk}
    \hat{f}_{\mathrm{ERM}} \in \arg\min_{f\in\cF_N}\hat{R}_T(f)
    .
\end{equation}

For any $f\in\cF_N$, we define its population risk on a fresh test task drawn as in Section~\ref{sec:contexts} by
\begin{equation}\label{eq:pop-risk}
    R_N(f)
    := \E_{f_0,\bX,\bY,x}\Big[\big(f(Z)-f_0(x)\big)^{2}\Big],
\end{equation}
with $Z = (\bX,\bY,x)$.
The expectation is taken over all random quantities at test time: the latent function $f_0\sim\Pi$, the design points $\bX$, the in-context noise entering $\bY$, and the query point $x$.

Finally, we define the overall risk of the Transformer ERM, which serves as our main performance criterion.
Specifically, we measure its performance in expectation over the training sample,
    \begin{align}
        \label{eq:erm-risk}
        \overline{R}\big(\hat{f}_{\mathrm{ERM}}\big)
        &:= \E_{\cD_T}\Big[R_N\big(\hat{f}_{\mathrm{ERM}}\big)\Big]
        ,
    \end{align}
the inner expectation being over the test task alone, with $\hat{f}_{\mathrm{ERM}}$ held fixed, and the outer one over the $T$ training tasks.

\section{Main Results}
\label{sec:main-results}

\subsection{Upper Bound on Risk}

We evaluate the risk of the empirical risk minimizer $\hat{f}_{\mathrm{ERM}}$ defined in \eqref{eq:emp-risk}.

\begin{theorem}[Risk of in-context Transformer ERM]\label{thm:main}
    Suppose $\sigma_\xi>0$ and $T\ge N$.
    Fix constants $a>1$ and $C_{\min}\ge1$.
    Let $\cF_N=\cF(\de,\dff,L,M,B_\theta,R_{\mathrm{act}},B)$ be the Transformer class, whose parameters satisfy $L=10$, $M=\Mrho =1+\lfloor\log(N/(C_{\min}\log(eN)))/(\log a)\rfloor=\Theta(\log N)$,
    $\de=2\Mrho+6$, 
    $c_{\mathrm{ff}}N^{3/2}(\log(eN))^{2}\le d_{\mathrm{ff}}\le C_{\mathrm{ff}}N^{3/2}(\log(eN))^{2}$, $c_{\theta}N^{6}\le B_{\theta}\le C_{\theta}N^{6}$, $c_{\mathrm{act}}N\le R_{\mathrm{act}}\le C_{\mathrm{act}}N$, and $B=B_{f}$,
    with some constants $C_{\mathrm{ff}} > c_{\mathrm{ff}} > 0,C_{\theta} > c_{\theta} > 0, C_{\mathrm{act}} > c_{\mathrm{act}}>0$.
    The 
    clipping level is $B_{Y}=B_{f}+\sigma_{\xi}\sqrt{6\log(eN)}$.
    Then, there exist $N_0\ge3$ and $C_{\mathrm{main}}>0$ such that for every $N\ge N_0$,
    \begin{align*}
        &\overline{R}\big(\hat{f}_{\mathrm{ERM}}\big)\\
        &\quad\le C_{\mathrm{main}}\left[\left(\frac{\log N}{N}\right)^{\frac{2s}{2s+1}}+ \frac{N^{3/2}(\log N)^3 \log T}{T}\right].
    \end{align*}
\end{theorem}

The two terms in the upper bound in Theorem \ref{thm:main} correspond to different sample sizes.
The first is the error of estimating a fresh regression function from its $N$ context observations; the Transformer approximation error of order $N^{-1}$ is smaller than this term.
The second is the cost of learning a shared estimation rule from $T$ independent training tasks.
Longer contexts improve estimation within a task, but also increase the complexity of the constructed Transformer class, leading to a larger pretraining budget in our bound.

The architectural and pretraining requirements in Theorem~\ref{thm:main} are sufficient conditions arising from our proof.
The architectural requirements ensure sufficient approximation accuracy, while the pretraining requirement is driven by the dependence of the covering-number bound on the parameter count.

A convenient sufficient condition on the pretraining budget $T$ yields the following simplified rate:

\begin{corollary}\label{cor:main}
    In the setup of Theorem \ref{thm:main}, if $T\ge N^{5/2}(\log N)^{5}$, then
    \begin{equation}\label{eq:main-rate}
        \overline{R}\big(\hat{f}_{\mathrm{ERM}}\big)
        \le  2C_{\mathrm{main}}\left(\frac{\log N}{N}\right)^{\frac{2s}{2s+1}} .
    \end{equation}
\end{corollary}

This rate holds for all $p \geq 1$, including the spatially heterogeneous regime $p \in [1, 2)$, as shown in Table \ref{tab:intro-besov-scope}.

\subsection{Optimality of the Upper Bound}\label{sec:lower_bound}
We demonstrate optimality of the bound in Theorem \ref{thm:main} by deriving a corresponding lower bound up to logarithmic factors.
To discuss this lower bound while making the task distribution explicit, we introduce the following notation $\overline{R}_\Pi(\hat{f}):=\E_{\cD_T}[R_N(\hat{f})]$ with $ f_0\sim\Pi$.
Here $R_N$ is the population risk defined in \eqref{eq:pop-risk}, evaluated under the displayed task distribution $\Pi$.

In the lower bounds below, a learning and prediction rule $\hat{f}$ maps the pretraining sample $\cD_T$ and the test prompt $Z$ measurably to a prediction.
The infimum is over all such rules in Proposition~\ref{icl:rem:benchmark} and over the affine class in Proposition~\ref{icl:prop:clipped}.
In both propositions, the supremum is over task distributions $\Pi$ satisfying $\Pi(\cB_{p,q}^{s}(M_f,B_f))=1$.

\begin{proposition}
\label{icl:rem:benchmark}
Suppose $1\leq p,q\leq\infty$ and $s>(1/p-1/2)_+$.
For the fixed positive radii, noise level, and design bounds above, there exist $c>0$ and $N_0$ such that, for all $N\geq N_0$ and all $T\geq0$,
\begin{equation}
 \inf_{\hat{f}}\sup_\Pi\overline{R}_\Pi(\hat{f})
 \geq cN^{-2s/(2s+1)}.
 \label{icl:eq:benchmark}
\end{equation}
\end{proposition}

The proof uses a classical minimax argument.
Proposition \ref{icl:rem:benchmark} shows that the rate in Theorem \ref{thm:main} is optimal up to logarithmic factors.
Importantly, this optimality holds even when $p \in [1,2)$.

\subsection{Comparison with Affine In-Context Estimators}

We next compare the risk rate established in Theorem \ref{thm:main} with that of Transformer constructions implementing the affine in-context rules defined below.

We first define a class of affine in-context rules that contains constructions used in several previous Transformer analyses.

\begin{definition}[Affine in-context rules]
\label{icl:def:affine}
Fix a clipping level $B\geq B_f$ and use $\Clip_B(u)=\max\{-B,\min\{u,B\}\}$.
Let $\cF_{\mathrm{aff},B}$ be the subclass of the learning and prediction rules $\hat{f}$ above that have the form
\begin{equation*}
 \hat{f}(Z)
 =\Clip_B\left(
 b(\cD_T,\bX,x)+\sum_{i=1}^Nw_i(\cD_T,\bX,x)Y_i
 \right),
 \label{icl:eq:affine-class}
\end{equation*}
where $b,w_1,\ldots,w_N$ are finite real-valued measurable functions that do not depend on the fresh $\bY$.
\end{definition}

For example, the rule used in the proof of \citet{kim2024minimax}, translated into our notation with context length $N$, has the form
\begin{equation}
 \Clip_B\left(
    \frac1N\sum_{i=1}^N
       Y_i\phi(X_i)^\top\Gamma^\top\phi(x)
   \right).
 \label{eq:kim-model}
\end{equation}
The feature map $\phi$ and matrix $\Gamma$ are learned from pretraining data, while $\phi$ acts on covariates alone.
Thus this architecture belongs to $\mathcal F_{\rm aff,B}$.

Since the rules in Definition \ref{icl:def:affine} also allow an intercept and an output clipping, a classical lower bound for strictly linear estimators cannot be applied to this class without an additional argument.

\begin{proposition}[Lower bound with arbitrary pretraining]
\label{icl:prop:clipped}
Assume uniform design on $[0,1]$, $1\leq p<2$, $1\leq q\leq\infty$, and $s>1/p - 1/2$.
Define $s_{\mathrm{lin}}=s-(1/p-1/2)_+=s-1/p+1/2$ in this range.
For fixed $M_f,B_f,\sigma_\xi>0$ and $B\geq B_f$, there exist $c_{\rm aff}>0$ and $N_0$ such that, for all $N\geq N_0$ and all $T\geq0$,
\begin{align*}
 &\inf_{\hat{f}\in\cF_{\mathrm{aff},B}}
 \sup_\Pi\overline{R}_\Pi(\hat{f})
 \geq c_{\rm aff}N^{-\alpha(s,p)},\\
 &\alpha(s,p)= \begin{cases}
     \frac{2s_{\mathrm{lin}}}{(2s_{\mathrm{lin}}+1)}, & s>1/p \\
     \frac{sp}{(sp+1)}, & 1/p - 1/2<s\le1/p 
 \end{cases}
\end{align*}
and $\alpha(s,p) < \frac{2s}{2s+1}$ throughout this range.
\end{proposition}

Under uniform design, Proposition~\ref{icl:prop:clipped} shows that clipped affine-in-response rules are rate-suboptimal in the minimax sense throughout the heterogeneous regime $1\le p<2$ with $s>1/p-1/2$.
Our Transformer construction uses response-dependent bandwidth selection, and Theorem~\ref{thm:main} establishes near-minimax optimality under sufficient pretraining.

\section{Proof Strategy of Theorem~\ref{thm:main}}\label{sec:Lepski}

\begin{figure}[htbp]
    \centering
    \includegraphics[width=\linewidth]{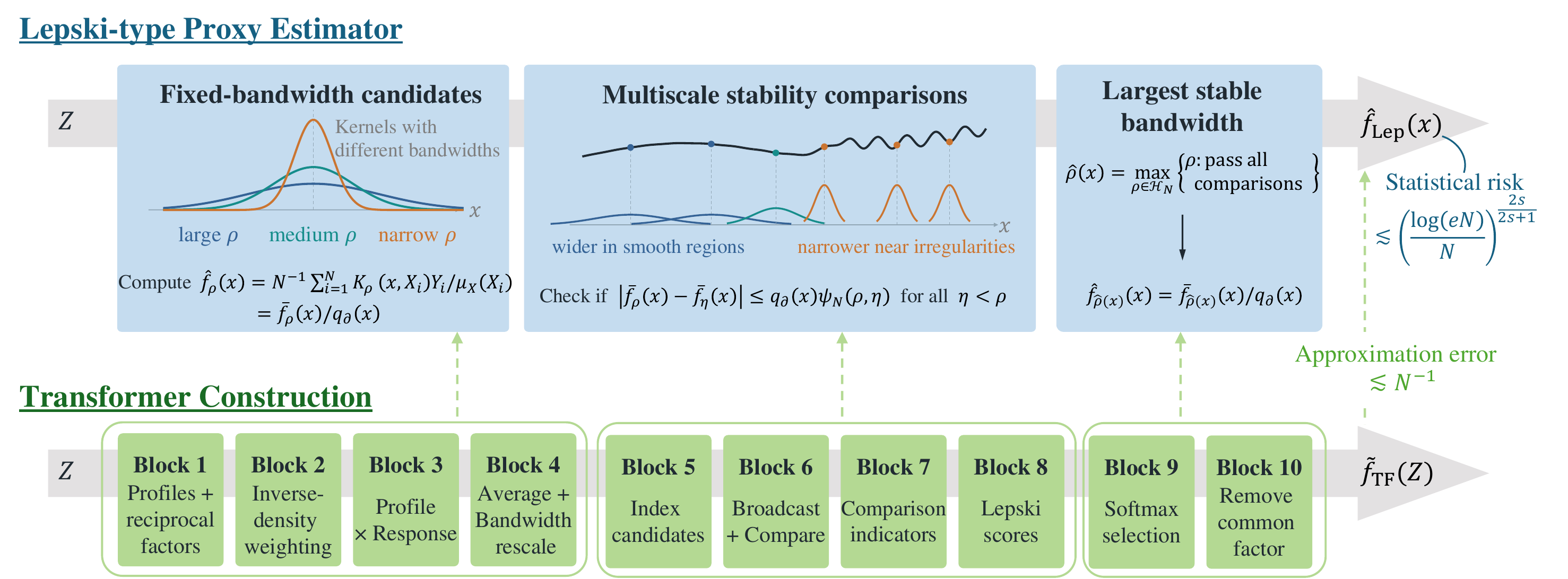}
    \caption{Approximation strategy.
    The top row illustrates the Lepski-type proxy estimator for random-design regression, and the bottom row summarizes the ten-block Transformer construction.}
    \label{fig:placeholder}
\end{figure}

The proof proceeds in three steps.
First, we derive an oracle inequality and use covering-number bounds to control the pretraining error.
Second, we establish a near-minimax risk bound for a spatially adaptive Lepski-type estimator.
Third, we construct a Transformer that approximates this estimator with a mean squared error of $O(N^{-1})$.
Figure~\ref{fig:placeholder} illustrates the last two steps.

\subsection{Risk Decomposition and Pretraining Error}\label{subsec:risk-decomp}

We first give an oracle inequality for empirical risk minimization over the Transformer class $\cF_N$.

\begin{proposition}[Oracle inequality for in-context ERM]
\label{prop:oracle-inequality}
    Suppose that the assumptions of Theorem \ref{thm:main} hold.
    Then, for every $\delta>0$, we have
    \begin{align*}
        &\overline{R}\bigl(\hat{f}_{\mathrm{ERM}}\bigr)
        \le4\inf_{f\in\cF_N}R_N(f)+C\left[\frac{\mathcal{V}}{T}+\bigl(B+\sigma_\xi\bigr) \delta\right],\\
        &\mathcal{V}:=\bigl(B^2+\sigma_\xi^2\bigr) \bigl[1+\log\cN(\delta,\cF_N,\|\cdot\|_\infty)\bigr]
    \end{align*}
    where $C>0$ is an absolute constant.
\end{proposition}

The oracle inequality separates the performance of the best estimation rule represented by $\cF_N$ from the cost of learning that rule using finitely many tasks.
The first term reflects both the information available in a context of length $N$ and the restriction imposed by the estimator class.
The covering-number term measures the statistical cost of selecting a shared rule from $T$ independent training tasks, while the last term is the discretization error.

\begin{proposition}[Covering number of a Transformer class]
\label{prop:covering}
Let $\cF$ be the class in Definition~\ref{def:tf-class}, with parameter count $P:=L(3Md_e^2+2d_ed_{\mathrm{ff}})$ and $R_{\mathrm{act}}\ge\max\{1,B_Y,M_{\rho}\}$.
Set $C_{\mathrm{cov},1}:=(1+d_ed_{\mathrm{ff}}B_\theta^2) [1+M(d_eB_\theta+Sd_e^{7/2}B_\theta^3R_{\mathrm{act}}^2)]$, $C_{\mathrm{cov},2}:=(1+d_ed_{\mathrm{ff}}B_\theta^2) M(Sd_e^{7/2}B_\theta^2R_{\mathrm{act}}^3+d_eR_{\mathrm{act}}) +2d_ed_{\mathrm{ff}}B_\theta R_{\mathrm{act}}(1+Md_eB_\theta)$, and $C_{\mathrm{cov},L}:=C_{\mathrm{cov},2}\sum_{k=0}^{L-1}C_{\mathrm{cov},1}^k$.
Then, for every $\varepsilon>0$, we have
\begin{equation}\label{eq:covering-bound}
  \log\cN(\varepsilon,\cF,\|\cdot\|_\infty)
  \le P\log\left(1+\frac{2B_\theta C_{\mathrm{cov},L}}{\varepsilon}\right).
\end{equation}
\end{proposition}

The bound follows by controlling the sensitivity to parameters and discretizing the parameter cube; see Appendix~\ref{app:covering}.
For fixed $L$, $C_{\mathrm{cov},L}$ is polynomial in the other architectural and magnitude parameters, although its growth with $L$ can be exponential.
It enters \eqref{eq:covering-bound} only logarithmically, whereas the parameter count $P$ multiplies this factor.

Taking $\delta=1/T$ in Proposition~\ref{prop:oracle-inequality} yields a pretraining error of order $P\log T/T$ under the architectural scaling of Theorem~\ref{thm:main}.
It remains to bound $\inf_{f\in\cF_{N}}R_{N}(f)$.

\subsection{Spatially Adaptive Lepski-Type Estimator}

To bound $\inf_{f\in\cF_{N}}R_{N}(f)$, we introduce a spatially adaptive proxy estimator based on Lepski's procedure \citep{lepski1997optimal}, adapted to random-design regression.
The estimator uses the true design density $\mu_{X}$, which is encoded in the parameters of the approximating Transformer.

For a fixed integer $k>s$ and a bandwidth $0<\rho\le1$, we consider a family of measurable kernels $\Kst_{\rho}(x,x')$ specifically constructed in Appendix~\ref{sec:kernels}.
The kernels have local support, unit mass, vanishing moments of orders $1,\ldots,k$, and a uniform supremum bound of order $\rho^{-1}$, as verified in Proposition~\ref{prop:kernel}.
These properties control the bias and variance of the Lepski-type estimator.
Their unnormalized profiles $\Psi_{\rho}$ admit exact shallow-ReLU representations, making them suitable for both statistical estimation and Transformer approximation.

For each fixed bandwidth $\rho$, define
\begin{equation}\label{eq:density-estimator}
    \hat{f}_{\rho}(x)
    =
    \sum_{i=1}^{N}w_{i,\rho}(x)Y_i,
    \quad
    w_{i,\rho}(x)
    =
    \frac{\Kst_{\rho}(x,X_i)}{N\mu_X(X_i)}.
\end{equation}
The density correction ensures that $\E[\hat{f}_{\rho}(x)\mid f_0]=\int_{0}^{1}\Kst_{\rho}(x,u)f_0(u)du$.
Thus, the family $\{\hat{f}_{\rho}\}_{\rho}$ provides fixed-bandwidth kernel estimates whose bias is governed directly by the approximation properties of the kernels.
Lepski's procedure selects, at each query location, the largest bandwidth whose estimate agrees with all finer-bandwidth estimates within prescribed thresholds.
This favors variance reduction in smooth regions while avoiding excessive smoothing near localized irregularities.

We use a finite geometric grid.
Fix constants $a>1$, $C_{\min}\ge1$, and $D\ge1$, and set $\rho_{\mathrm{floor}}=C_{\min}\log(eN)/N$, $J_N=\max\{j\in\mathbb{Z}_{\ge0}:a^{-j}\ge\rho_{\mathrm{floor}}\}$, and $\mathcal{H}_{N}=\{\rho_j=a^{-j}:0\le j\le J_N\}$.
For $\rho\in\mathcal{H}_{N}$, define $\phi_N(\rho)=v_N(\rho)\lambda_N(\rho)$ with $v_N(\rho)=(N\rho)^{-1/2}$ and $\lambda_N(\rho)=\max\{1,\sqrt{D\log(1/\rho)}\}$.
With a constant $A>0$ calibrated in \eqref{eq:calibration-A}, set $\psi_N(\rho,\eta)=A[\phi_N(\rho)+\phi_N(\eta)]$.
The location-dependent bandwidth is selected by the multiscale stability rule
\begin{align*}
    \hat{\rho}(x)
    =\max\left\{
    \begin{aligned}
        &\rho\in\mathcal{H}_{N}:
        |\hat{f}_{\rho}(x)-\hat{f}_\eta(x)|\le\psi_N(\rho,\eta)\\
        &\qquad\qquad\text{for every }\eta\in\mathcal{H}_{N},\ \eta<\rho
    \end{aligned}
    \right\}
    .
\end{align*}
The smallest bandwidth is always accepted because its comparison set is empty.
We then define the final estimator by $\hat{f}_{\mathrm{Lep}}(x)=\Clip_{B_f}(\hat{f}_{\hat{\rho}(x)}(x))$.
Theorem~\ref{thm:global-adaptive-s} proves, for all sufficiently large $N$ and for any $f_{0}\in \cB_{p,q}^{s}(M_{f},B_{f})$,
\begin{equation}\label{eq:Lepski-rate}
    \E_{(\bX,\bY)\mid f_{0}}\|\hat{f}_{\mathrm{Lep}}-f_{0}\|_{L^{2}([0,1])}^{2}
    \lesssim\left(\frac{\log(eN)}{N}\right)^{\frac{2s}{2s+1}}
    .
\end{equation}

\begin{figure}[htbp]
    \centering
    \includegraphics[width=0.9\textwidth]{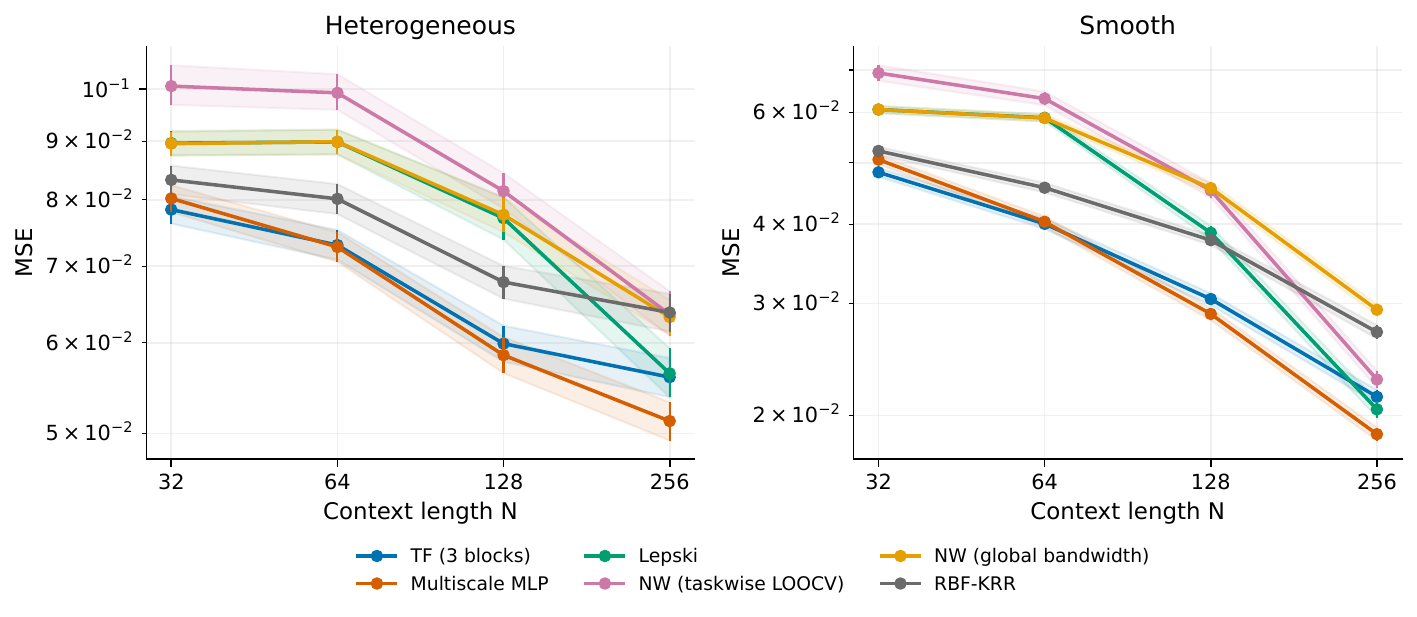}
    \caption{Mean squared error for heterogeneous tasks (left) and smooth controls (right).
    Each point reports the average over $384$ fresh tasks, with $128$ midpoint-grid queries per task.
    Shading and error bars show pointwise $95\%$ bootstrap percentile intervals based on $3{,}000$ function-level resamples.}
    \label{fig:simulation-risk}
\end{figure}

\subsection{Transformer Approximation}

We construct a Transformer that approximates the Lepski estimator above.
It uses $L=10$ blocks and $O(\log N)$ attention heads.
Let $\varrho_{1}<\cdots<\varrho_{\Mrho}$ be the increasing enumeration of $\mathcal{H}_{N}$ and write $\hat{f}_{r}=\hat{f}_{\varrho_{r}}$.
The embedding contains $N$ data tokens with $Y_{i}'=\Clip_{B_Y}(Y_i)$, one bandwidth token for each $\varrho_{r}$, and one auxiliary token.

\emph{Candidate computation (Blocks 1--4).}
Definition~\ref{def:kernel-network} gives the exactly representable profile $\Psi_{\rho}(x,u)=\rho^{2}q_{\partial}(x)\Kst_{\rho}(x,u)$, where $q_{\partial}(x)=x^{2}+(1-x)^{2}$.
Block~1 evaluates these profiles together with $Q_{\mu}\approx\mu_X^{-1}$, $Q_{\partial}\approx q_{\partial}$, and $J_{\partial}\approx q_{\partial}^{-1}$.
Blocks 2--4 use the multiplication network $\Phi_{\times}$ to apply the density correction and multiply the corrected responses by $\Psi_{\varrho_{r}}(x,u)$, followed by aggregation via attention to obtain
\[
    \check{f}_{r}(x)
    \approx\bar f_{r}'(x)
    =\frac{1}{N\varrho_{r}^{2}}\sum_{i=1}^{N}\Psi_{\varrho_{r}}(x,X_i)Y_{i}'\mu_X(X_i)^{-1}
    .
\]
When clipping is inactive, we have $\bar f_{r}'=q_{\partial}(x)\hat{f}_{r}(x)$.

\emph{Comparison and scoring (Blocks 5--8).}
Blocks~5--6 broadcast the scaled candidates $\check{f}_{r}(x)$ and, for $\ell<r$, form $\check{D}_{r,\ell}=|\check{f}_{r}(x)-\check{f}_{\ell}(x)|-Q_{\partial}(x)\psi_N(\varrho_r,\varrho_{\ell})$.
Block~7 computes $\widetilde{D}_{r,\ell}\approx\ind\{\check{D}_{r,\ell}>0\}$, and Block~8 aggregates these comparison outcomes into a score $\chi_r$ that favors larger bandwidths $\varrho_{r}$ satisfying $\check{D}_{r,\ell}\le0$ for all $\ell<r$.
Whenever quantities $\widetilde{D}_{r,\ell}$ correctly reproduce the acceptance decisions in Lepski's rule, the largest score is attained at the largest accepted bandwidth.

\emph{Selection and output (Blocks 9--10).}
Block~9 uses $\gamma\chi_r$ as attention logits and $\check{f}_{r}$ as values, with the auxiliary token as the query, yielding
\[
    z_{\mathrm{sel}}
    =\frac{\sum_{r=1}^{\Mrho}e^{\gamma\chi_{r}}\check{f}_{r}}
    {\sum_{r=1}^{\Mrho}e^{\gamma\chi_{r}}+(N+1)e^{-C_{\mathrm{mask}}}}
    .
\]
For calibrated $\gamma,C_{\mathrm{mask}}>0$, softmax concentrates on the bandwidth with the highest $\chi_r$.
Block~10 removes the common factor using $J_{\partial}(x)\approx q_{\partial}(x)^{-1}$, and the fixed readout returns $\TFest(Z)=\Clip_{B_f}(z_o)$, where $z_o\approx z_{\mathrm{sel}}J_{\partial}(x)$.
The approximation parameters are calibrated in Appendix~\ref{sec:calibration}, yielding an approximation to $\hat{f}_{\mathrm{Lep}}(x)$.
In particular, Theorem~\ref{thm:consistency} shows $\widetilde{f}_{\mathrm{TF}}\in\cF_N$ and
\[
    \sup_{\|f_0\|_\infty\le B_f}\E_{\bX,\bY,x\mid f_0}|\widetilde{f}_{\mathrm{TF}}(Z)-\hat{f}_{\mathrm{Lep}}(x)|^2
    \lesssim N^{-1}
    .
\]
Combining this bound with \eqref{eq:Lepski-rate} yields an upper bound on the approximation term $\inf_{f\in\cF_N}R_N(f)$ in Proposition \ref{prop:oracle-inequality}; see Appendix~\ref{subsec:proof-main}.

\section{Simulation}
\label{sec:simulation}

The ten-block construction in Section~\ref{sec:Lepski} provides a sufficient architecture for the approximation guarantee.
We evaluate the finite-sample performance of a smaller, three-block Transformer trained from random initialization by gradient-based optimization.

We generate one-dimensional tasks with uniform covariates, Gaussian noise, and context lengths $N\in\{32,64,128,256\}$.
The heterogeneous tasks include spatially concentrated wavelet components at relatively fine resolutions, whereas the smooth controls truncate the wavelet expansion at coarser resolutions.
A single three-block Transformer, denoted \emph{TF (3 blocks)}, is trained on a $75\%/25\%$ mixture of the two regimes and evaluated separately on each.
We compare it with a learned multiscale reference model (\emph{Multiscale MLP}), a practical Lepski estimator, two Nadaraya--Watson (NW) estimators, and Gaussian kernel ridge regression (RBF-KRR).
Experimental details are provided in Appendix~\ref{app:simulation}.

\paragraph{Overall prediction accuracy.}
Figure~\ref{fig:simulation-risk} shows that the Transformer's risk decreases with $N$ in both regimes.
At every tested context length, TF (3 blocks) achieves lower MSE than both NW baselines and RBF-KRR.
The Multiscale MLP generally performs better, particularly at larger context lengths, but unlike TF (3 blocks), it explicitly receives multiscale kernel estimates and engineered features.
At $N=256$, Lepski's method achieves MSE comparable to that of TF (3 blocks) on heterogeneous tasks and slightly better on smooth controls.
These results indicate that a trained three-block Transformer can achieve competitive finite-sample prediction accuracy on heterogeneous tasks.
\footnote{A log-log regression of MSE on $N$ gives decay exponents of $0.175$ and $0.392$ for TF (3 blocks) on heterogeneous and smooth tasks, respectively, compared with $0.223$ and $0.530$ for Lepski.
All evaluated methods exhibit exponents below the nominal minimax exponent $0.6$ for $s=3/4$ over the tested range.
These finite-sample results do not verify the theoretical rate.
}

\paragraph{Local prediction accuracy.}
Overall prediction MSE does not reveal how an estimator performs across regions with different local smoothness.
To examine whether the Transformer's relative predictive performance depends on local structure, we distinguish locations with strong local high-frequency components (\emph{High}) from those with weak ones (\emph{Low}) and evaluate prediction MSE separately in these two groups.
Table~\ref{tab:simulation-fine-energy-mse} reports the results at $N=256$, based on $384$ test tasks with $22$ query locations per group in each task.
The precise definitions and evaluation procedure are given in Appendix~\ref{app:simulation-fine-energy}.

\begin{table}[t]
    \centering
    \caption{Local prediction MSE on heterogeneous tasks at $N=256$.
    High and Low indicate locations with strong and weak local high-frequency components, respectively.
    Results are averaged over $384$ test tasks.
    Lower is better.}
    \label{tab:simulation-fine-energy-mse}
    \small
    \setlength{\tabcolsep}{4pt}
    \begin{tabular}{lrr}
        \toprule
        Method & High & Low \\
        \midrule
        \textbf{TF (3 blocks)} & \textbf{0.24040} & \textbf{0.00496} \\
        Multiscale MLP & 0.22214 & 0.00442 \\
        Lepski & 0.24118 & 0.00501 \\
        NW (global bandwidth) & 0.27526 & 0.00393 \\
        NW (taskwise LOOCV) & 0.26405 & 0.00895 \\
        RBF-KRR & 0.27417 & 0.00573 \\
        \bottomrule
    \end{tabular}
\end{table}

The relative performance of TF (3 blocks) depends on the local structure.
In the High group, TF (3 blocks) reduces MSE by $12.66\%$ compared with global-bandwidth NW.
In contrast, its MSE is $26.32\%$ higher than that of global-bandwidth NW in the Low group.
The Transformer also achieves MSE comparable to that of the practical Lepski baseline in both groups, although Multiscale MLP performs better in both.

These results show that the relative advantage of the trained Transformer over a global-bandwidth smoother varies with local fine-scale structure.
This provides performance-based evidence consistent with spatial adaptation.

\paragraph{Response-influence distance.}
To examine how the estimators use the observed responses, we measure the average distance from a query to the context points, weighted by the absolute derivatives of the prediction with respect to their responses.
We evaluate this \emph{response-influence distance} in the same High and Low regions as those used in Table~\ref{tab:simulation-fine-energy-mse}.
Table~\ref{tab:simulation-response-influence} reports the results at $N=256$.

\begin{table}[t]
    \centering
    \caption{Response-influence distance on heterogeneous tasks at $N=256$.
    High and Low refer to the fine-scale-energy groups defined for Table~\ref{tab:simulation-fine-energy-mse}.
    Values are averaged over $384$ tasks.
    These distances are not selected kernel bandwidths.}
    \label{tab:simulation-response-influence}
    \small
    \setlength{\tabcolsep}{4pt}
    \begin{tabular}{lrr}
        \toprule
        Method & High & Low \\
        \midrule
        \textbf{TF (3 blocks)} & \textbf{0.15868} & \textbf{0.09200} \\
        Multiscale MLP & 0.06561 & 0.04580 \\
        Lepski & 0.01200 & 0.07373 \\
        NW (global bandwidth) & 0.00628 & 0.00626 \\
        NW (taskwise LOOCV) & 0.00557 & 0.00552 \\
        RBF-KRR & 0.01107 & 0.01105 \\
        \bottomrule
    \end{tabular}
\end{table}

TF (3 blocks) exhibits a larger response-influence distance in High than in Low regions, with a Low-to-High ratio of $0.580$.
The practical Lepski baseline exhibits the opposite pattern, with a ratio of $6.143$, while both NW baselines have ratios close to one.
Thus, the Transformer's improved predictive performance in High regions does not imply a Lepski-like pattern of response dependence.
Definitions, derivative calculations, and results for other context lengths are given in Appendix~\ref{app:simulation-response-influence}.

\section{Conclusion}

We established that softmax Transformers can perform spatially adaptive in-context nonparametric regression over Besov classes, including the heterogeneous regime $1 \le p < 2$.
Under the stated assumptions and with sufficiently many pretraining tasks, Transformer empirical risk minimization achieves the minimax risk rate up to logarithmic factors in the context length.
Our proof establishes the required approximation property by constructing a ten-block Transformer that approximates a Lepski-type estimator.
Our lower bound further establishes that, under uniform design, clipped affine-in-response rules are rate-suboptimal throughout the spatially heterogeneous regime considered here.
Simulations provide complementary evidence that trained Transformers can effectively estimate spatially heterogeneous functions.

Several limitations remain.
Our statistical guarantees concern empirical risk minimizers and do not characterize gradient-based pretraining.
Extending these guarantees to practically trained Transformers and multivariate Besov classes, as well as evaluating spatial adaptivity on real-world data, are natural directions for future work.

\subsubsection*{Acknowledgements}

Thomas Anato was supported by RIKEN-AIP Overseas Student Collaboration Program.
Mana Sakai was supported by RIKEN Junior Research Associate Program.
Masaaki Imaizumi was supported by JSPS KAKENHI (Grant No. 24K02904), JST ERATO (Grant No. JPMJER2601),  JST ARiSE (Grant No. JPMJAR2633), JST FOREST (Grant No. JPMJFR216I), JST ASPIRE (Grant No. JPMJAP2329), and JST BOOST (Grant No. JPMJBY24A9).

\clearpage
\appendix

\section{Related Work}
\label{sec:related-work}

\paragraph{In-context learning as the implementation of learning algorithms.}
A central approach to understanding in-context learning is to identify the learning algorithms that a Transformer can implement through its forward pass.
\citet{garg2022what} empirically demonstrate in-context learning of several function classes, including linear functions, sparse linear functions, and decision trees.
For linear regression, \citet{akyurek2023what} construct Transformers implementing gradient-based updates and closed-form ridge regression, while \citet{vonoswald2023transformers} establish a correspondence between linear self-attention and gradient descent.
\citet{cheng2024functional} connect nonlinear Transformers to functional gradient descent, extending algorithmic interpretations beyond linear regression.
Beyond individual algorithms, \citet{bai2023statisticians} show that Transformers can implement several statistical procedures and select among them in context using testing and validation mechanisms, and \cite{lin2024transformers} further establish that Transformers can implement reinforcement learning algorithms in context.

\paragraph{Statistical foundations of in-context learning.}
Complementary theories examine why in-context learning generalizes and how it can emerge through training.
\citet{xie2022explanation} explain in-context learning as implicit Bayesian inference in a mixture-of-hidden-Markov-models setting, where the context identifies a shared latent concept.
More recently, \citet{wakayama2026bayesian} give finite-sample guarantees for Bayesian prediction with uniform-attention Transformers over mixtures of regression-task families, including posterior concentration under their stated assumptions.
\citet{li2023algorithms} develop generalization guarantees through algorithmic stability, covering both independent observations and dynamical-system contexts.
In a restricted linear-regression setting, \citet{zhang2024trained} analyze gradient flow for a single-layer linear-attention model and prove that training yields an in-context learner.
For classification, \citet{frei2025trained} establish generalization guarantees and demonstrate benign overfitting in context, while \citet{magen2025transformers} show that trained Transformers can act as near-optimal metalearners by exploiting shared low-dimensional structure across tasks. \citet{yoon2026transformers} extend statistical guarantees to multiclass classification and characterize the role of class-center geometry in generalization.

\paragraph{Nonparametric in-context regression.}
The most closely related statistical results concern in-context estimation over infinite-dimensional function classes.
\citet{kim2024minimax} establish nearly minimax optimal rates using pretrained representations and linear attention, including Besov classes with integrability index $p\geq 2$ under assumptions on the task distribution.
Their analysis also identifies limitations of fixed, nonadaptive representations in the regime $p<2$.
\citet{ching2026efficient} obtain efficient, minimax optimal in-context regression over H\"older classes through local polynomial estimation.
In a geometric setting, \citet{shen2026manifolds} construct Transformers implementing Gaussian kernel regression and derive prediction-risk bounds governed by intrinsic dimension for noiseless H\"older regression on manifolds.
\citet{seo2026nonparametric} establish minimax optimality for softmax Transformers over heterogeneous mixtures of manifolds by constructing geometry-adaptive local polynomial estimators. Their notion of heterogeneity concerns the geometry and component-specific regularity, whereas we study spatially heterogeneous smoothness of regression functions on a fixed domain through Besov spaces.

\paragraph{Adaptivity in in-context learning.}
Several studies have investigated the ability of Transformers to adapt their estimation procedures to the underlying statistical structure of in-context learning tasks.
For softmax attention, \citet{collins2024softmax} show that pretraining can calibrate an attention window to the Lipschitzness and noise level of the training tasks.
\citet{ma2026optimal} study adaptation to task-level smoothness and robustness to shifts in the task distribution.
In another form of adaptation, \citet{nishikawa2025feature} prove inference-time feature learning for single-index models, demonstrating how nonlinear attention uses the observed context to identify relevant features.
Our work investigates a different form of adaptivity: spatial adaptation to localized irregularities within an individual regression task.

\paragraph{Spatial adaptation in nonparametric estimation.}
Spatial adaptation has a long history in nonparametric statistics.
Wavelet shrinkage provides spatially adaptive estimators and adaptation to unknown smoothness \citep{donoho1994ideal,donoho1995adapting}; minimax analysis over Besov classes further explains why estimators linear in the observations can be suboptimal in spatially heterogeneous regimes \citep{donoho1998minimax}.
\citet{lepski1997optimal} develop a complementary kernel approach in the Gaussian white-noise model: bandwidths are selected locally by comparing estimates at different resolutions, yielding optimal spatial adaptation up to logarithmic factors.
Our estimator follows this multiscale selection principle in the random-design regression setting of this paper.

The advantages of nonlinear estimation have also been studied in the context of neural networks.
\citet{suzuki2019adaptivity} derives approximation and estimation rates for deep ReLU networks over Besov and mixed-smooth Besov spaces, explaining how nonlinear neural estimators can adapt to heterogeneous regularity and outperform linear estimators in spatially heterogeneous regimes.
\cite{imaizumi2019deep,imaizumi2022advantage} show that neural networks can optimally estimate non-smooth functions, while conventional methods fail to achieve the optimal rate.
For Transformers, \citet{takakura2023approximation} analyze approximation and estimation of sequence-to-sequence functions with infinite-dimensional inputs, including input-dependent smoothness and adaptive feature selection.
While these neural estimation results concern networks whose parameters are fitted to a target mapping, our work shows that pretrained Transformers can perform spatially adaptive estimation at inference time.

\section{Lepski Estimation in a Random-Design Nonparametric Regression Model}\label{app:lepski}

\subsection{Lepski Estimation}

We first state the kernel conditions required for the risk analysis, which are verified for our Transformer construction in Proposition~\ref{prop:kernel}.

\begin{assumption}[Kernels]\label{ass:kernel}
    Let $k\ge1$ be an integer.
    For every $0<\rho\le1$, the map $(x,u)\mapsto \Kst_{\rho}(x,u)$ is measurable and satisfies
    \begin{align*}
        &\supp\Kst_{\rho}(x,\cdot)
        \subseteq[x-\rho,x+\rho]\cap[0,1]
        ,\qquad
        \|\Kst_{\rho}(x,\cdot)\|_{L^{\infty}([0,1])}
        \le\frac{\kappa_{\infty}}{\rho}
        ,\\
        &\int_{0}^{1}\Kst_{\rho}(x,u)du
        =1
        ,\qquad
        \int_{0}^{1}\Kst_{\rho}(x,u)(u-x)^{j}du
        =0
        \quad(j=1,\ldots,k)
        .
    \end{align*}
    The constant $\kappa_{\infty}$ is independent of $x$ and $\rho$.
\end{assumption}

Set $\kappa_{1}=2\kappa_{\infty}$ and $\kappa_{2}=\sqrt{2}\kappa_{\infty}$.
The support and supremum bounds imply
\begin{equation}\label{eq:kernel-integrals}
    \int_{0}^{1}|\Kst_{\rho}(x,u)|du
    \le\kappa_{1}
    ,\qquad
    \int_{0}^{1}\Kst_{\rho}(x,u)^{2}du
    \le\frac{\kappa_{2}^{2}}{\rho}
    .
\end{equation}

Recall the estimator $\hat{f}_{\rho}(x)$ in \eqref{eq:density-estimator}.
Define
\[
    (T_{\rho}f)(x)
    :=\int_{0}^{1}\Kst_{\rho}(x,u)f(u)du
    ,\qquad
    f_{\rho}(x)
    :=\E[\hat{f}_{\rho}(x)\mid f_0]=(T_{\rho}f_{0})(x)
    .
\]

Fix $a>1$, $C_{\min}\ge1$, and $D\ge1$, independently of $N$ and of the Besov indices.
Set
\begin{equation}\label{eq:grid}
    \rho_{\mathrm{floor}}
    =C_{\min}\frac{\log(eN)}{N}
    ,\qquad
    J_{N}
    =\max\{j\in\mathbb{Z}_{\ge0}:a^{-j}\ge\rho_{\mathrm{floor}}\}
    ,\qquad
    \mathcal{H}_{N}
    =\{\rho_{j}=a^{-j}:j=0,\ldots,J_{N}\}
    ,
\end{equation}
where $j$ ranges over integers and $N$ is large enough that $\rho_{\mathrm{floor}}\le1$.
Thus, the largest bandwidth is $1$, and we have
\begin{equation}\label{eq:underline-rho_N}
    \rho_{\mathrm{floor}}\le\underline{\rho}_{N}
    :=\rho_{J_{N}}
    <a\rho_{\mathrm{floor}}
    .
\end{equation}
For $\rho\in\mathcal{H}_{N}$, define
\[
    \phi_N(\rho)=v_N(\rho)\lambda_N(\rho)
    ,\qquad
    v_N(\rho)=(N\rho)^{-1/2}
    ,\qquad
    \lambda_N(\rho)=\max\{1,\sqrt{D\log(1/\rho)}\}
    .
\]
With a constant $A>0$, set
\[
    \psi_N(\rho,\eta)
    =A[\phi_N(\rho)+\phi_N(\eta)]
    .
\]
The location-dependent bandwidth is selected by the multiscale stability rule
\begin{align*}
    \hat{\rho}(x)
    =\max\{\rho\in\mathcal{H}_{N}:|\hat{f}_{\rho}(x)-\hat{f}_\eta(x)|\le\psi_N(\rho,\eta)\text{ for every }\eta\in\mathcal{H}_{N},\ \eta<\rho\}
    .
\end{align*}
The final estimator, following the selection principle of \citet{lepski1997optimal}, is given by
\[
    \hat{f}_{\mathrm{Lep}}(x)
    =\Clip_{B_f}(\hat{f}_{\hat{\rho}(x)}(x))
    .
\]

\subsection{Concentration and the Pointwise Oracle Inequality}

Throughout this section, we treat $f_{0}$ as fixed, and all probabilities and expectations are conditional on $f_{0}$ unless otherwise stated.

\begin{lemma}[Concentration under Gaussian noise]\label{lem:concentration}
    Suppose that Assumption~\ref{ass:kernel} holds, that $\|f_0\|_\infty\le B_f$ and that $\rho_{\mathrm{floor}}\le1$. Then there exist constants $C_{\mathrm{tail},0},C_{\mathrm{tail},1},C_{\mathrm{mom},2},C_{\mathrm{mom},4}>0$, depending only on $B_{f}$, $\sigma_{\xi}$, $\mu_{\min}$, and $\kappa_{\infty}$, such that: for every $x\in[0,1]$, $0<\eta<\rho\le1$, and $u\ge1$,
    \begin{align}
        \label{eq:single-tail}
        &\Prob\left\{|\hat{f}_{\rho}(x)-f_{\rho}(x)|>C_{\mathrm{tail},0}\sqrt{\frac{u}{N\rho}}+C_{\mathrm{tail},1}\frac{u}{N\rho}\right\}
        \le2e^{-u}
        ,\\
        \label{eq:comparison-tail}
        &\Prob\left\{|(\hat{f}_{\rho}-f_{\rho})(x)-(\hat{f}_{\eta}-f_{\eta})(x)|>C_{\mathrm{tail},0}\sqrt{\frac{u}{N\eta}}+C_{\mathrm{tail},1}\frac{u}{N\eta}\right\}
        \le2e^{-u}
        .
    \end{align}
    Moreover, for $\rho\in\mathcal{H}_{N}$, we have
    \[
        \E|\hat{f}_{\rho}(x)-f_{\rho}(x)|^{2}
        \le\frac{C_{\mathrm{mom},2}}{N\rho}
        ,\qquad
        \E|\hat{f}_{\rho}(x)-f_{\rho}(x)|^{4}
        \le\frac{C_{\mathrm{mom},4}}{(N\rho)^{2}}
        .
    \]
\end{lemma}
\begin{proof}
    If $B_{f}+\sigma_{\xi}=0$, then $f_{0}=0$ and $\xi_{i}=0$ almost surely, so the claim is trivial.
    Hence, assume $B_{f}+\sigma_{\xi}>0$.
    Since $|Y|\le B_{f}+\sigma_{\xi}|G|$ for a standard Gaussian $G$, and $\E|G|^{j}\le j!$
    for every nonnegative integer $j$, we have
    \[
        \E(|Y|^{r}\mid X)
        \le\sum_{j=0}^{r}\binom{r}{j}B_{f}^{r-j}\sigma_{\xi}^{j}j!
        \le r!\sum_{j=0}^{r}B_{f}^{r-j}\sigma_{\xi}^{j}
        \le r!(B_{f}+\sigma_{\xi})^{r}
        \qquad(r\ge2)
        .
    \]
    Fix $x$ and consider either
    \[
        w(u)=\frac{\Kst_{\rho}(x,u)}{\mu_{X}(u)},\quad h=\rho,
        \qquad\text{or}\qquad
        w(u)=\frac{\Kst_{\rho}(x,u)-\Kst_{\eta}(x,u)}{\mu_{X}(u)},\quad h=\eta
        .
    \]
    By Assumption~\ref{ass:kernel} and \eqref{eq:kernel-integrals}, both choices satisfy
    \[
        \|w\|_{L^{\infty}([0,1])}
        \le\frac{2\kappa_{\infty}}{\mu_{\min}h}
        ,\qquad
        \E w(X)^{2}
        \le\frac{4\kappa_{2}^{2}}{\mu_{\min}h}
        .
    \]
    The elementary inequality $(a+b)^{r}\le2^{r-1}(a^{r}+b^{r})$ for $a,b\ge0$, applied to the centered variable $\zeta=w(X)Y-\E[w(X)Y]$, yields
    \[
        \E|\zeta|^{r}
        \le 2^{r}\E|w(X)Y|^{r}
        \le r!(2(B_{f}+\sigma_{\xi}))^{r}\E|w(X)|^{r}
        \le r!(2(B_{f}+\sigma_{\xi}))^{r}\left(\frac{2\kappa_{\infty}}{\mu_{\min}h}\right)^{r-2}\frac{4\kappa_{2}^{2}}{\mu_{\min}h}
        =\frac{r!}{2}\frac{v_{*}}{h}\left(\frac{b_{*}}{h}\right)^{r-2}
        ,
    \]
    where we define $v_{*}=2^{5}(B_{f}+\sigma_{\xi})^{2}\kappa_{2}^{2}/\mu_{\min}$, $b_{*}=2^{2}(B_{f}+\sigma_{\xi})\kappa_{\infty}/\mu_{\min}$.
    Since $\zeta_{1},\ldots,\zeta_{N}$ are i.i.d., this implies
    \[
        \frac{1}{N}\sum_{i=1}^{N}\E|\zeta_{i}|^{r}
        \le\frac{r!}{2}\frac{v_{*}}{h}\left(\frac{b_{*}}{h}\right)^{r-2}
        ,
    \]
    so Bernstein's condition is satisfied.
    Hence we have
    \[
        \Prob\left\{\left|\frac{1}{N}\sum_{i=1}^{N}\zeta_{i}\right|\ge t\right\}
        \le2\exp\left(-\frac{Nht^{2}}{2(v_{*}+b_{*}t)}\right)
        .
    \]
    Thus we obtain
    \[
        \Prob\left\{\left|\frac{1}{N}\sum_{i=1}^{N}\zeta_{i}\right|>\sqrt{\frac{2v_{*}u}{Nh}}+\frac{2b_{*}u}{Nh}\right\}
        \le2e^{-u}
        .
    \]
    This proves both tail bounds with $C_{\mathrm{tail},0}=\sqrt{2v_{*}}$ and $C_{\mathrm{tail},1}=2b_{*}$.
    The second moment is bounded as
    \[
        \E\left|\frac{1}{N}\sum_{i=1}^{N}\zeta_{i}\right|^{2}
        =\frac{1}{N^{2}}\sum_{i=1}^{N}\E \zeta_{i}^{2}
        =\frac{1}{N}\E \zeta^{2}
        \le\frac{v_{*}}{Nh}
        .
    \]
    Similarly, we have
    \begin{align*}
        \E\left|\frac{1}{N}\sum_{i=1}^{N}\zeta_{i}\right|^{4}
        =\frac{N\E \zeta^{4}+3N(N-1)(\E \zeta^{2})^{2}}{N^{4}}
        \lesssim \big[(Nh)^{-3}+(Nh)^{-2}\big]
        \lesssim (Nh)^{-2}
        ,
    \end{align*}
    since $Nh\ge N\rho_{\mathrm{floor}}=C_{\min}\log(eN)\ge1$ on the grid.
\end{proof}

For $\rho\in\mathcal{H}_{N}$ and $f\in L^{1}([0,1])$, define the gridwise maximal bias
\begin{equation}\label{eq:gridwise-bias-envelope}
    \Delta_{\rho}f(x)
    =\max_{\eta\in\mathcal{H}_{N}:\eta\le\rho}|(T_{\eta}f)(x)-f(x)|
    .
\end{equation}
With $a,C_{\min},D$ already fixed, choose
\begin{equation}\label{eq:calibration-A}
    b_{0}=1+(1+\kappa_{1})B_{f}\sqrt{\frac{2aC_{\min}}{D}},
    \qquad
    A=2b_{0}+\sqrt{8}C_{\mathrm{tail},0}+8C_{\mathrm{tail},1}\sqrt{\frac{D}{C_{\min}}}+1
    .
\end{equation}
These constants do not depend on $(s,p,q)$.
For all sufficiently large $N$, \eqref{eq:underline-rho_N} implies $\log(1/\underline{\rho}_{N})\ge\log(eN)/2$, and hence $\phi_{N}(\underline{\rho}_{N})\ge\sqrt{D/(2aC_{\min})}$.
Consequently, under Assumption~\ref{ass:kernel}, we have $\Delta_{\underline{\rho}_{N}}f_{0}(x)\le(1+\kappa_{1})B_{f}\le b_{0}\phi_{N}(\underline{\rho}_{N})$, so the deterministic oracle bandwidth
\begin{equation}\label{eq:oracle-bandwidth}
    \rho_{f_{0}}(x)
    =\max\{\rho\in\mathcal{H}_{N}:\Delta_{\rho}f_{0}(x)\le b_{0}\phi_{N}(\rho)\}
\end{equation}
is well defined for every $x$.

The calibration also gives a uniform comparison-tail bound.
Note that for every $\eta\in\mathcal{H}_{N}$, we have
\[
    \lambda_{N}(\eta)^{2}
    \le D\log(eN)
    ,\qquad
    \frac{\lambda_{N}(\eta)}{\sqrt{N\eta}}
    \le\sqrt{\frac{D}{C_{\min}}}
    .
\]
Apply \eqref{eq:comparison-tail} with $u=8\lambda_{N}(\eta)^{2}$ to obtain
\begin{equation}\label{eq:calibrated-tail}
    \Prob\big\{|(\hat{f}_{\rho}-f_{\rho})(x)-(\hat{f}_{\eta}-f_{\eta})(x)|
    >(A-2b_{0})\phi_{N}(\eta)\big\}
    \le2\exp\{-8\lambda_{N}(\eta)^{2}\}
    \qquad(\eta<\rho)
    .
\end{equation}

\begin{theorem}[Pointwise risk oracle inequality]\label{thm:pointwise-oracle}
    Suppose Assumption~\ref{ass:kernel} holds.
    There exist constants $C,N_{0}>0$, depending only on $B_{f},\sigma_{\xi},\mu_{\min},\kappa_{\infty}$ and $a,C_{\min},D$, such that, for every $N\ge N_{0}$, every $\|f_{0}\|_{\infty}\le B_{f}$, and every $x\in[0,1]$,
    \[
        \E|\hat{f}_{\mathrm{Lep}}(x)-f_{0}(x)|^{2}
        \le C\phi_{N}(\rho_{f_{0}}(x))^{2}
        .
    \]
\end{theorem}
\begin{proof}
    Clipping cannot increase the loss, so it suffices to work with $\hat{f}_{\hat{\rho}(x)}(x)$.
    Fix $x$, and write $\rho_{f_{0}}(x)=\rho_{j_{\star}}$.
    Split the squared risk of the unclipped selected estimator as
    \[
        \mathbb{E}|\hat{f}_{\hat{\rho}}(x)-f_{0}(x)|^{2}
        =R_{+}(x)+R_{-}(x)
        ,
    \]
    where
    \[
        R_{+}(x)
        =\mathbb{E}|\hat{f}_{\hat{\rho}}(x)-f_{0}(x)|^{2}1\{\hat{\rho}\ge\rho_{j_{\star}}\}
        ,\qquad
        R_{-}(x)
        =\mathbb{E}|\hat{f}_{\hat{\rho}}(x)-f_{0}(x)|^{2}1\{\hat{\rho}<\rho_{j_{\star}}\}
        .
    \]
    On $\{\hat{\rho}\ge\rho_{j_{\star}}\}$, the selection rule and monotonicity of $\phi_{N}$ give
    \[
        |\hat{f}_{\hat{\rho}}(x)-\hat{f}_{\rho_{j_{\star}}}(x)|
        \le A[\phi_{N}(\hat{\rho})+\phi_{N}(\rho_{j_{\star}})]
        \le2A\phi_{N}(\rho_{j_{\star}})
        ,
    \]
    with equality to zero on the left-hand side when $\hat{\rho}=\rho_{j_{\star}}$.
    By the definition of $\rho_{j_{\star}}$, we have
    \[
        |f_{\rho_{j_{\star}}}(x)-f_{0}(x)|
        \le b_{0}\phi_{N}(\rho_{j_{\star}})
        .
    \]
    Thus the second-moment bound in Lemma~\ref{lem:concentration} yields
    \begin{align*}
        R_{+}(x)
        &\lesssim\mathbb{E}|\hat{f}_{\hat{\rho}}(x)-\hat{f}_{\rho_{j_{\star}}}(x)|^{2}1\{\hat{\rho}\ge\rho_{j_{\star}}\}+\mathbb{E}|\hat{f}_{\rho_{j_{\star}}}(x)-f_{\rho_{j_{\star}}}(x)|^{2}1\{\hat{\rho}\ge\rho_{j_{\star}}\}+\mathbb{E}|f_{\rho_{j_{\star}}}(x)-f_{0}(x)|^{2}1\{\hat{\rho}\ge \rho_{j_{\star}}\}\\
        &\lesssim\phi_{N}(\rho_{j_{\star}})^{2}+\mathbb{E}|\hat{f}_{\rho_{j_{\star}}}(x)-f_{\rho_{j_{\star}}}(x)|^{2}
        \lesssim\phi_{N}(\rho_{j_{\star}})^{2}
        .
    \end{align*}

    It remains to control $R_{-}(x)$.
    Suppose $\hat{\rho}=\rho_{j}<\rho_{j_{\star}}$.
    Then $\rho_{j-1}=a\rho_{j}\le\rho_{j_{\star}}$.
    By the definition of $\hat{\rho}$, there exists an $\ell\ge j$ such that
    \[
        |\hat{f}_{\rho_{j-1}}(x)-\hat{f}_{\rho_{\ell}}(x)|
        >A[\phi_{N}(\rho_{j-1})+\phi_{N}(\rho_{\ell})]
        >A\phi_{N}(\rho_{\ell})
        .
    \]
    By the definition of $\Delta_{\rho_{j_{\star}}}f_{0}$, we have
    \begin{equation}\label{eq:calibration-bias}
        |f_{\rho_{j-1}}(x)-f_{0}(x)|
        \le\Delta_{\rho_{j_{\star}}}f_{0}(x)
        \le b_{0}\phi_{N}(\rho_{j_{\star}})
        ,\qquad
        |f_{\rho_{\ell}}(x)-f_{0}(x)|
        \le\Delta_{\rho_{j_{\star}}}f_{0}(x)
        \le b_{0}\phi_{N}(\rho_{j_{\star}})
        .
    \end{equation}
    Hence we have
    \[
        |f_{\rho_{j-1}}(x)-f_{\rho_{\ell}}(x)|
        \le2b_{0}\phi_{N}(\rho_{j_{\star}})
        \le2b_{0}\phi_{N}(\rho_{\ell})
        .
    \]
    Consequently, we obtain
    \[
        |(\hat{f}_{\rho_{j-1}}-f_{\rho_{j-1}})(x)-(\hat{f}_{\rho_{\ell}}-f_{\rho_{\ell}})(x)|
        \ge|\hat{f}_{\rho_{j-1}}(x)-\hat{f}_{\rho_{\ell}}(x)|-|f_{\rho_{j-1}}(x)-f_{\rho_{\ell}}(x)|
        >(A-2b_{0})\phi_{N}(\rho_{\ell})
        .
    \]
    Thus $\{\hat{\rho}=\rho_{j}\}$ is contained in $\bigcup_{\ell=j}^{J_{N}}B_{j,\ell}$, where
    \[
        B_{j,\ell}
        =\{|(\hat{f}_{\rho_{j-1}}-f_{\rho_{j-1}})(x)-(\hat{f}_{\rho_{\ell}}-f_{\rho_{\ell}})(x)|>(A-2b_{0})\phi_{N}(\rho_{\ell})\}
        .
    \]
    By \eqref{eq:calibrated-tail}, we have $\Prob(B_{j,\ell})\le2\exp(-8\lambda_{N}(\rho_{\ell})^{2})$.
    By Lemma~\ref{lem:concentration} and \eqref{eq:calibration-bias} for $j\ge j_{\star}+1$, we have
    \[
        \E|\hat{f}_{\rho_{j}}(x)-f_{0}(x)|^{4}
        \lesssim\E|\hat{f}_{\rho_{j}}(x)-f_{\rho_{j}}(x)|^{4}+|f_{\rho_{j}}(x)-f_{0}(x)|^{4}
        \lesssim\phi_{N}(\rho_{j})^{4}+\phi_{N}(\rho_{j_{\star}})^{4}
        \lesssim\phi_{N}(\rho_{j})^{4}
        .
    \]
    Therefore, the Cauchy--Schwarz inequality  gives, without any independence assumption between the loss and $B_{j,\ell}$,
    \[
        \E(|\hat{f}_{\rho_{j}}(x)-f_{0}(x)|^{2}\ind_{B_{j,\ell}})
        \lesssim\phi_{N}(\rho_{j})^{2}\exp(-4\lambda_{N}(\rho_{\ell})^{2})
        .
    \]
    Since $\lambda_{N}(\rho_{j})^{2}\le1+Dj\log a$, $\lambda_{N}(\rho_{\ell})^{2}\ge D\ell\log a$, $D\ge1$, and $a>1$, we conclude
    \begin{align*}
        R_{-}(x)
        &=\mathbb{E}|\hat{f}_{\hat{\rho}}(x)-f_{0}(x)|^{2}1\{\hat{\rho}<\rho_{j_{\star}}\}
        =\sum_{j=j_{\star}+1}^{J_{N}}\mathbb{E}|\hat{f}_{\rho_{j}}(x)-f_{0}(x)|^{2}1\{\hat{\rho}=\rho_{j}\}\\
        &\le\sum_{j=j_{\star}+1}^{J_{N}}\sum_{\ell=j}^{J_{N}}\E(|\hat{f}_{\rho_{j}}(x)-f_{0}(x)|^{2}\ind_{B_{j,\ell}})\\
        &\lesssim\sum_{j=j_{\star}+1}^{J_{N}}\phi_{N}(\rho_{j})^{2}\sum_{\ell=j}^{J_{N}}\exp(-4\lambda_{N}(\rho_{\ell})^{2})
        \lesssim\frac{1}{N}\sum_{j=j_{\star}+1}^{J_{N}}a^{j}(1+j)\sum_{\ell=j}^{\infty}a^{-4D\ell}
        \lesssim\frac{1}{N}\sum_{j=1}^{\infty}(1+j)a^{-(4D-1)j}
        \lesssim\frac{1}{N}\\
        &\lesssim\phi_{N}(\rho_{j_{\star}})^{2}
        .
    \end{align*}
    Combining the two contributions proves the claim.
\end{proof}

\subsection{From the Pointwise Oracle Inequality to Global Besov Risk}

We choose the admissible difference order $m=k>s$ in Definition~\ref{def:besov-interval}.
If a different admissible order was fixed there, equivalence of the difference norms changes only constants depending on the two orders and $(s,p,q)$, which are included in the risk constants.
We consider the Besov spaces and uniformly bounded balls $\cB_{p,q}^{s}(M_{f},B_{f})$ of Definition~\ref{def:besov-interval}.

\begin{lemma}[Gridwise maximal bias]\label{lem:besov-maximal}
    Suppose Assumption~\ref{ass:kernel} holds with an integer $k>s>0$, and let $1\le p,q\le\infty$.
    There is a constant $C$, depending only on $s,p,q,k,\kappa_{\infty}$, such that, for every $f\in \cB_{p,q}^{s}([0,1])$ and every $\rho\in\mathcal{H}_{N}$,
    \[
        \|\Delta_{\rho}f\|_{L^{p}([0,1])}
        \le C\rho^{s}\|f\|_{\cB_{p,q}^{s}}
        .
    \]
\end{lemma}
\begin{proof}
    For $f\in L^{p}([0,1])$ and $\delta>0$, define the $K$-functional of order $k$ by
    \[
        \mathcal{K}_{k}(f,\delta^{k})_{p}
        =\inf_{g\in W^{k,p}([0,1])}(\|f-g\|_{L^{p}([0,1])}+\delta^{k}\|g^{(k)}\|_{L^{p}([0,1])})
        ,
    \]
    where $W^{k,p}([0,1])$ denotes the Sobolev space on $[0,1]$.
    The classical equivalence between the $K$-functional and the modulus of smoothness yields, for $0<\delta\le1$,
    \[
        \mathcal{K}_{k}(f,\delta^{k})_{p}
        \lesssim\omega_{k}(f,\delta)_{p}
        .
    \]
    See \cite{johnen1977equivalence}.
    If the modulus is zero, $f$ is a polynomial of degree less than $k$ and we take $g_\delta=f$.
    Otherwise, a near-minimizer suffices.
    Thus, for every $0<\delta\le1$ and every $f\in L^{p}([0,1])$, there exists $g_{\delta}\in W^{k,p}([0,1])$ such that
    \begin{equation}\label{eq:modulus}
        \|f-g_{\delta}\|_{L^{p}([0,1])}+\delta^{k}\|g_{\delta}^{(k)}\|_{L^{p}([0,1])}
        \lesssim\omega_{k}(f,\delta)_{p}
        .
    \end{equation}

    We record a consequence of the Besov norm that will be used below.
    Fix an arbitrary $f\in \cB_{p,q}^{s}([0,1])$.
    If $q=\infty$, Definition~\ref{def:besov-interval} immediately gives $\omega_{k}(f,\delta)_{p}\le\delta^{s}\|f\|_{\cB_{p,\infty}^{s}}$ for $\delta>0$.
    If $q<\infty$, monotonicity of $\delta\mapsto\omega_{k}(f,\delta)_{p}$ gives
    \begin{align*}
        |f|_{\cB_{p,q}^{s}}^{q}
        \ge\int_{\delta}^{2\delta}[v^{-s}\omega_{k}(f,v)_{p}]^{q}\frac{dv}{v}
        \ge2^{-sq}\log(2)\delta^{-sq}\omega_{k}(f,\delta)_{p}^{q}
        .
    \end{align*}
    Consequently, for every $1\le q\le\infty$, we have
    \[
        \omega_{k}(f,\delta)_{p}
        \lesssim\delta^{s}\|f\|_{\cB_{p,q}^{s}}
        \qquad(\delta>0)
        .
    \]
    Combining this with \eqref{eq:modulus}, we have
    \begin{equation}\label{eq:modulus-realization}
        \|f-g_{\delta}\|_{L^{p}([0,1])}+\delta^{k}\|g_{\delta}^{(k)}\|_{L^{p}([0,1])}
        \lesssim\delta^{s}\|f\|_{\cB_{p,q}^{s}}
        .
    \end{equation}
    Fix $\rho\in\mathcal{H}_{N}$.
    For $j\ge0$, set $\delta_{j}=2^{-j}\rho$, $g_{j}=g_{\delta_{j}}$, and $e_{j}=f-g_{j}$.
    Define
    \[
        E_{j}(x)
        =\max_{\eta\in\mathcal{H}_{N}\cap(\delta_{j}/2,\delta_{j}]}
        |(T_{\eta}f)(x)-f(x)|
        ,
    \]
    where we interpret the maximum of an empty set as zero.

    We first control the nonsmooth remainder.
    Suppose $\eta\in\mathcal{H}_{N}\cap(\delta_{j}/2,\delta_{j}]$.
    By Assumption~\ref{ass:kernel}, we have
    \begin{align*}
        |T_{\eta}e_{j}(x)|
        \le\frac{\kappa_{\infty}}{\eta}\int_{[0,1]\cap[x-\eta,x+\eta]}|e_{j}(u)|du
        \le\frac{2\kappa_{\infty}}{\delta_{j}}\int_{[0,1]\cap[x-\delta_{j},x+\delta_{j}]}|e_{j}(u)|du
        .
    \end{align*}
    Extend $e_{j}$ by zero outside $[0,1]$, and define $B_{j}(u)=\delta_{j}^{-1}1\{|u|\le\delta_{j}\}$.
    Then, uniformly over $\eta\in\mathcal{H}_{N}\cap(\delta_{j}/2,\delta_{j}]$, we have
    \[
        |T_{\eta}e_{j}(x)|
        \le2\kappa_{\infty}(B_{j}*|e_{j}|)(x)
        .
    \]
    It follows that
    \[
        \sup_{\eta\in\mathcal{H}_{N}\cap(\delta_{j}/2,\delta_{j}]}|T_{\eta}e_{j}(x)-e_{j}(x)|
        \le2\kappa_{\infty}\left(B_{j}*|e_{j}|\right)(x)+|e_{j}(x)|
        .
    \]
    Since $\|B_{j}\|_{L^{1}(\mathbb{R})}=2$, Young's convolution inequality gives
    \begin{equation}\label{eq:dyadic-block-remainder}
        \left\|\sup_{\eta\in \mathcal{H}_{N}\cap(\delta_{j}/2,\delta_{j}]}|T_{\eta}e_{j}-e_{j}|\right\|_{L^{p}([0,1])}
        \le2\kappa_{\infty}\|B_{j}*|e_{j}|\|_{L^{p}(\mathbb{R})}+\|e_{j}\|_{L^{p}([0,1])}
        \le(4\kappa_{\infty}+1)\|e_{j}\|_{L^{p}([0,1])}
        .
    \end{equation}
    The same conclusion is valid for $p=\infty$ by taking suprema instead of applying Young's inequality.

    We next control the smooth part.
    For almost every $x$, define
    \[
        P_{j,x}(u)
        =\sum_{\ell=0}^{k-1}\frac{g_{j}^{(\ell)}(x)}{\ell!}(u-x)^{\ell}
        .
    \]
    Then by Assumption~\ref{ass:kernel}, we have $(T_{\eta}P_{j,x})(x)=g_{j}(x)$.
    The integral form of the Taylor remainder gives, for $u,x\in[0,1]$,
    \[
        |g_{j}(u)-P_{j,x}(u)|
        \le\frac{|u-x|^{k-1}}{(k-1)!}\int_{[x,u]}|g_{j}^{(k)}(v)|dv
        ,
    \]
    where $[x,u]$ denotes the closed line segment joining $x$ and $u$.
    Therefore, by Assumption~\ref{ass:kernel}, for every $\eta\in\mathcal{H}_{N}\cap(\delta_{j}/2,\delta_{j}]$, we have
    \begin{align*}
        &|T_{\eta}g_{j}(x)-g_{j}(x)|
        =|[T_{\eta}(g_{j}-P_{j,x})](x)|
        \le\frac{\kappa_{\infty}}{\eta}\int_{[0,1]\cap[x-\eta,x+\eta]}|g_{j}(u)-P_{j,x}(u)|du\\
        &\lesssim\eta^{k-2}\int_{[0,1]\cap[x-\eta,x+\eta]}\int_{[x,u]}|g_{j}^{(k)}(v)|dvdu
        \lesssim\eta^{k-1}\int_{[0,1]\cap[x-\eta,x+\eta]}|g_{j}^{(k)}(v)|dv\\
        &\le\delta_{j}^{k-1}\int_{[0,1]\cap[x-\delta_{j},x+\delta_{j}]}|g_{j}^{(k)}(v)|dv
        .
    \end{align*}
    A similar argument using Young's inequality gives
    \begin{equation}\label{eq:dyadic-block-smooth}
        \left\|\sup_{\eta\in \mathcal{H}_{N}\cap(\delta_{j}/2,\delta_{j}]}|T_{\eta}g_{j}-g_{j}|\right\|_{L^{p}([0,1])}
        \lesssim\delta_{j}^{k}\|g_{j}^{(k)}\|_{L^{p}([0,1])}
        .
    \end{equation}
    Again, the same conclusion holds for $p=\infty$.

Combining \eqref{eq:dyadic-block-remainder}, \eqref{eq:dyadic-block-smooth}, and \eqref{eq:modulus-realization}, we obtain
    \begin{align*}
        \|E_{j}\|_{L^{p}([0,1])}
        &\le\left\|\sup_{\eta\in \mathcal{H}_{N}\cap(\delta_{j}/2,\delta_{j}]}|T_{\eta}e_{j}-e_{j}|\right\|_{L^{p}([0,1])}+\left\|\sup_{\eta\in \mathcal{H}_{N}\cap(\delta_{j}/2,\delta_{j}]}|T_{\eta}g_{j}-g_{j}|\right\|_{L^{p}([0,1])}\\
        &\lesssim\|e_{j}\|_{L^{p}([0,1])}+\delta_{j}^{k}\|g_{j}^{(k)}\|_{L^{p}([0,1])}
        \lesssim\omega_{k}(f,\delta_{j})_{p}
        \lesssim\delta_{j}^{s}\|f\|_{\cB_{p,q}^{s}}
        .
    \end{align*}
    Thus, if $p<\infty$, we have
    \begin{align*}
        &\|\Delta_{\rho}f\|_{L^{p}([0,1])}^{p}
        \le\sum_{j=0}^{\infty}\|E_{j}\|_{L^{p}([0,1])}^{p}
        \lesssim\|f\|_{\cB_{p,q}^{s}}^{p}\sum_{j=0}^{\infty}\delta_{j}^{sp}
        =\|f\|_{\cB_{p,q}^{s}}^{p}\rho^{sp}\sum_{j=0}^{\infty}2^{-jsp}\\
        &\lesssim \rho^{sp}\|f\|_{\cB_{p,q}^{s}}^{p}
        ,
    \end{align*}
    and if $p=\infty$, we have
    \[
        \|\Delta_{\rho}f\|_{L^{\infty}([0,1])}
        =\sup_{j\ge0}\|E_{j}\|_{L^{\infty}([0,1])}
        \lesssim\rho^{s}\|f\|_{\cB_{p,q}^{s}}
        .
    \]
    Therefore, we conclude
    \[
        \|\Delta_{\rho}f\|_{L^{p}([0,1])}
        \lesssim\rho^{s}\|f\|_{\cB_{p,q}^{s}}
        \qquad(1\le p\le\infty)
    \]
\end{proof}

\begin{theorem}[Adaptive squared-risk bound]\label{thm:global-adaptive-s}
    Let $1\le p,q\le\infty$ and $s>(1/p-1/2)_{+}$.
    Suppose Assumption~\ref{ass:kernel} holds with an integer $k>s$.
    Then there exist constants $C,N_{0}>0$, depending only on $s,p,q,M_{f},B_{f},\sigma_{\xi},\mu_{\min},\kappa_{\infty},k,a,C_{\min},D$, such that, for every $N\ge N_{0}$,
    \[
        \sup_{f_{0}\in \cB_{p,q}^{s}(M_{f},B_{f})}\E_{(\bX,\bY)\mid f_{0}}\|\hat{f}_{\mathrm{Lep}}-f_{0}\|_{L^{2}([0,1])}^{2}
        \le C\left(\frac{\log(eN)}{N}\right)^{\frac{2s}{2s+1}}
        .
    \]
    If $x\sim\mu_{X}$ is an independent query point, the same rate holds for $\E_{\bX,\bY,x\mid f_{0}}|\hat{f}_{\mathrm{Lep}}(x)-f_{0}(x)|^{2}$, uniformly over the ball, with an additional factor $\mu_{\max}$ in the constant.
    Hence it also holds after averaging over any task distribution supported on that ball.
\end{theorem}
\begin{proof}
    Fix $f_{0}\in \cB_{p,q}^{s}(M_{f},B_{f})$.
    Set $A_{j}=\{x:\rho_{f_{0}}(x)=\rho_{j}\}$.
    Let $\mu$ denote Lebesgue measure on $[0,1]$.
    Theorem~\ref{thm:pointwise-oracle} and Tonelli's theorem give
    \[
        \mathbb{E}_{(\bX,\bY)|f_{0}}\|\hat{f}_{\mathrm{Lep}}-f_{0}\|_{L^{2}([0,1])}^{2}
        \lesssim\int_{0}^{1}\phi_{N}(\rho_{f_{0}}(x))^{2}dx
        =\sum_{j=0}^{J_{N}}\mu(A_{j})\phi_{N}(\rho_{j})^{2}
        .
    \]
    For $j\ge1$, maximality of the oracle implies
    \[
        A_{j}\subseteq
        \{x:\Delta_{\rho_{j-1}}f_{0}(x)>b_{0}\phi_{N}(\rho_{j-1})\}
        .
    \]
    Note that adjacent scales satisfy $\phi_{N}(\rho_{j})^{2}\le a(1+D\log a)\phi_{N}(\rho_{j-1})^{2}$.
    Taking $u=\min\{p,2\}$, Markov's inequality therefore gives
    \[
        \mu(A_{j})
        \le\min\{1,C\phi_{N}(\rho_{j})^{-u}\|\Delta_{\rho_{j-1}}f_{0}\|_{L^{u}([0,1])}^{u}\}
    \]
    for some $C$.
    Since $\phi_{N}(\rho_{0})^{2}=N^{-1}$, it follows that
    \begin{equation}\label{eq:integrated-oracle}
            \E_{(\bX,\bY)|f_{0}}\|\hat{f}_{\mathrm{Lep}}-f_{0}\|_{L^{2}([0,1])}^{2}
            \lesssim\sum_{j=0}^{J_{N}}\mu(A_{j})\phi_{N}(\rho_{j})^{2}
            \lesssim\frac{1}{N}+\sum_{j=1}^{J_{N}}\min\{\phi_{N}(\rho_{j})^{2},\phi_{N}(\rho_{j})^{2-u}\|\Delta_{\rho_{j-1}}f_{0}\|_{L^{u}([0,1])}^{u}\}
            .
    \end{equation}

    Set $t_{N}=\log(eN)/N$ and $h_{N}=t_{N}^{1/(2s+1)}$.
    For sufficiently large $N$, we have $\underline{\rho}_{N}<h_{N}<1$.
    Set $j_{0}=\max\{j:\rho_{j}>h_{N}\}$, so that we have
    \[
        \rho_{j_{0}+1}
        \le h_{N}
        <\rho_{j_{0}}
        =a\rho_{j_{0}+1}
        \le ah_{N}
        .
    \]
    Since $\lambda_{N}(\rho)^{2}\le D\log(eN)$, we have
    \begin{equation}\label{eq:phi_N}
        \phi_{N}(\rho_{j})^{2}
        \lesssim t_{N}\rho_{j}^{-1}
        \qquad(j=0,\ldots,J_{N})
        .
    \end{equation}
    On the coarser scales, use the first term in the minimum in \eqref{eq:integrated-oracle} and \eqref{eq:phi_N} to obtain
    \begin{equation}\label{eq:coarse-scales}
        \sum_{j=1}^{j_{0}}\phi_{N}(\rho_{j})^{2}
        \lesssim t_{N}\sum_{j=1}^{j_{0}}\rho_{j}^{-1}
        \lesssim\frac{t_{N}}{h_{N}}
        =t_{N}^{\frac{2s}{2s+1}}
        .
    \end{equation}
    If $p\ge2$, the Lyapunov inequality and Lemma~\ref{lem:besov-maximal} imply $\|\Delta_{\rho}f_{0}\|_{L^{2}([0,1])}\le\|\Delta_{\rho}f_{0}\|_{L^{p}([0,1])}\lesssim M_{f}\rho^{s}$.
    Taking $u=2$ in \eqref{eq:integrated-oracle}, we have
    \[
        \sum_{j=j_{0}+1}^{J_{N}}\phi_{N}(\rho_{j})^{2-u}\|\Delta_{\rho_{j-1}}f_{0}\|_{L^{u}([0,1])}^{u}
        =\sum_{j=j_{0}+1}^{J_{N}}\|\Delta_{\rho_{j-1}}f_{0}\|_{L^{2}([0,1])}^{2}
        \lesssim\sum_{j=j_{0}+1}^{J_{N}}\rho_{j-1}^{2s}
        \lesssim h_{N}^{2s}
        =t_{N}^{\frac{2s}{2s+1}}
        .
    \]
    If $1\le p<2$, take $u=p$ and set $\alpha=sp-(2-p)/2>0$.
    Applying \eqref{eq:phi_N} and Lemma~\ref{lem:besov-maximal}, with $\rho_{j-1}=a\rho_{j}$, gives
    \begin{align*}
        \sum_{j=j_{0}+1}^{J_{N}}\phi_{N}(\rho_{j})^{2-u}\|\Delta_{\rho_{j-1}}f_{0}\|_{L^{u}([0,1])}^{u}
        &=\sum_{j=j_{0}+1}^{J_{N}}\phi_{N}(\rho_{j})^{2-p}\|\Delta_{\rho_{j-1}}f_{0}\|_{L^{p}([0,1])}^{p}
        \lesssim\sum_{j=j_{0}+1}^{J_{N}}(t_{N}\rho_{j}^{-1})^{(2-p)/2}\rho_{j-1}^{sp}\\
        &\lesssim t_{N}^{(2-p)/2}\sum_{j=j_{0}+1}^{J_{N}}\rho_{j}^{\alpha}
        \lesssim t_{N}^{(2-p)/2}h_{N}^{\alpha}
        =t_{N}^{\frac{2s}{2s+1}}
        .
    \end{align*}
    Combining these bounds with \eqref{eq:integrated-oracle} and \eqref{eq:coarse-scales}, we obtain
    \[
        \E_{(\bX,\bY)|f_{0}}\|\hat{f}_{\mathrm{Lep}}-f_{0}\|_{L^{2}([0,1])}^{2}
        \lesssim\frac{1}{N}+\sum_{j=1}^{j_{0}}\phi_{N}(\rho_{j})^{2}+\sum_{j=j_{0}+1}^{J_{N}}\phi_{N}(\rho_{j})^{2-u}\|\Delta_{\rho_{j-1}}f_{0}\|_{L^{u}([0,1])}^{u}
        \lesssim\frac{1}{N}+t_{N}^{\frac{2s}{2s+1}}
        \lesssim t_{N}^{\frac{2s}{2s+1}}
        ,
    \]
    where we used $2s/(2s+1)<1$ to absorb $N^{-1}$.

    Finally, independence of the query point yields
    \[
        \E_{\bX,\bY,x\mid f_{0}}
        |\hat{f}_{\mathrm{Lep}}(x)-f_{0}(x)|^{2}
        =\E_{\bX,\bY\mid f_{0}}
        \int_{0}^{1}|\hat{f}_{\mathrm{Lep}}(x)-f_{0}(x)|^{2}\mu_{X}(x)dx
        \le\mu_{\max}\E_{\bX,\bY\mid f_{0}}\|\hat{f}_{\mathrm{Lep}}-f_{0}\|_{L^{2}([0,1])}^{2}
        .
    \]
\end{proof}

\section{Kernels Generated by a Shallow Network}\label{sec:kernels}

Appendix~\ref{app:lepski} establishes the statistical guarantees of the Lepski estimator under abstract support, moment, and supremum bounds on the kernels.
Here we construct a family that satisfies these conditions and admits an exact shallow-ReLU representation.
Appendix~\ref{app:construction} uses the unnormalized kernel profiles in the Transformer construction to approximate the same estimator.

\subsection{Statistical Requirements and Network Representability}

\paragraph{Statistical requirements.}
For every query $x\in[0,1]$ and bandwidth $0<\rho\le1$, Assumption~\ref{ass:kernel} requires $\Kst_{\rho}(x,\cdot)$ to have local support, mass one, vanishing moments of orders $1,\ldots,k$, and a uniform $O(\rho^{-1})$ supremum bound.
Near the endpoints, the window $[x-\rho,x+\rho]$ extends beyond $[0,1]$, so a single translated and dilated profile $\rho^{-1}K((X-x)/\rho)$ cannot satisfy these conditions at every $x$ without boundary correction.

\paragraph{Network representability.}
The construction in Appendix~\ref{app:construction} additionally requires the kernel values to be generated in a token-wise feed-forward layer.
We therefore seek an unnormalized profile in the class
\begin{equation}\label{eq:class-Psi}
    \Psi(x,X)=\sum_{l}a_l\bigl(X-\alpha_lx-\beta_l\bigr)_{+}
    ,
\end{equation}
where the number of units and the parameters $a_l,\alpha_l,\beta_l\in\R$ may depend on $\rho$ and $k$, but not on $x$ or $X$.
The breakpoints in $X$ are affine functions of $x$, while the output weights are independent of the query.
Thus a fixed feed-forward layer can apply the same computation to every data token once the query is shared, as in Block~1 of Appendix~\ref{sec:ten-blocks}.
The representation of the unnormalized profile will be exact.

The desired kernel will differ from this profile by a positive factor depending only on the query and bandwidth.
We choose the factor so that, after a bandwidth-dependent rescaling, the remaining query-dependent factor is common to all candidates and can be removed after the Lepski selection step.

\subsection{From ReLU Breakpoints to Kernel Moments}

Suppose $v=X-x$.
For $F(v):=\sum_l a_l(v-y_l)_{+}$, we reduce the continuous moments of $F$ to the discrete breakpoint moments $T_m:=\sum_l a_ly_l^m$.
The conditions $T_0=T_1=0$ cancel the linear tail and ensure compact support, while the integral moment of order $i$ is determined by $T_{i+2}$.
The next lemma therefore turns kernel moment cancellation into finitely many algebraic conditions.

\begin{lemma}[Moments of a ReLU combination]\label{lem:relu-moments}
    Let $y_{1},\dots,y_{L}\in\R$ and $a_{1},\dots,a_{L}\in\R$.
    If $T_0=T_1=0$, then $\supp F\subseteq[\min_ly_l,\max_ly_l]$ and, for every integer $i\ge0$,
    \[
        \int v^{i}F(v) dv=\frac{T_{i+2}}{(i+1)(i+2)} .
    \]
\end{lemma}

\begin{proof}
    For $v>\max_ly_l$ one has $F(v)=T_0v-T_1=0$, and for $v<\min_ly_l$ one has $F(v)=0$.
    Thus we have $\supp F\subseteq[\min_ly_l,\max_ly_l]$.
    Let $R>\max_l|y_l|$.
    Since $F(\pm R)=0$, integration by parts against $G(v)=v^{i+1}/(i+1)$ gives $\int v^{i}F=-\int_{-R}^{R}GF'$.
    Since $F'=\sum_la_l\ind\{v>y_l\}$ almost everywhere, we have
    \[
        \int_{-R}^{R}GF'=\sum_la_l\int_{y_l}^{R}\frac{v^{i+1}}{i+1} dv
        =\frac{1}{(i+1)(i+2)}\sum_la_l\bigl(R^{i+2}-y_l^{i+2}\bigr),
    \]
    and the term in $R^{i+2}$ vanishes because $T_0=0$.
\end{proof}

To retain nonzero mass while cancelling kernel moments of orders $1,\ldots,k$, the index shift in Lemma~\ref{lem:relu-moments} requires us to retain $T_2$ and set $T_m=0$ for $m=0,1,3,\ldots,k+2$.
Lagrange second-derivative weights solve precisely this finite moment problem: applying them to a monomial gives $\sum_i L_i''(0)z_i^m=2\delta_{m,2}$ for $0\le m\le k+2$.

\begin{lemma}[Lagrange stencil]\label{lem:stencil}
    Let $z_0,\dots,z_{k+2}$ be distinct real numbers and let $L_0,\dots,L_{k+2}$ be the associated Lagrange basis of $\mathcal P_{k+2}$.
    Then $\sum_{i=0}^{k+2}L_i''(0) q(z_i)=q''(0)$ for every $q\in\mathcal P_{k+2}$.
    In particular, if $z_0=0$,
    \[
        \sum_{i=0}^{k+2}L_i''(0)=0
        \qquad\text{and}\qquad
        \sum_{i=1}^{k+2}L_i''(0) z_i^{m}=2 \delta_{m,2},
        \qquad 1\le m\le k+2 .
    \]
\end{lemma}

\begin{proof}
    Lagrange interpolation at $z_0,\dots,z_{k+2}$ is exact on $\mathcal P_{k+2}$, so $q=\sum_iq(z_i)L_i$; differentiating twice at $0$ gives the identity.
    Applying it to $q\equiv1$ and to $q(z)=z^{m}$, $1\le m\le k+2$, gives the two displays, the term $i=0$ dropping out in the second since $z_0=0$ and $m\ge1$.
\end{proof}

We next place one such stencil on each side of the query, combining their contributions at the shared central breakpoint.

\subsection{Kernel Construction and Verification}

In the centered coordinate $v=X-x$, the distances from the query to the domain boundaries are $x$ on the left and $1-x$ on the right.
Multiplying these distances by $\rho$ gives the interval $[-\rho x,\rho(1-x)]$.
We place one stencil at scale $-\rho x$ and the other at scale $\rho(1-x)$, sharing the breakpoint $0$, so the geometry adjusts asymmetrically as the query approaches a boundary.
The two profile-node families below allow the left and right profiles to differ; they need not coincide.

\begin{definition}[Profile nodes and output weights]\label{def:kernel-weights}
    Fix two increasing sequences of \emph{profile nodes}
    \[
        0<\vartheta_1<\cdots<\vartheta_{k+2}=1,\qquad
        0<\varphi_1<\cdots<\varphi_{k+2}=1,\qquad \vartheta_0=\varphi_0=0,
    \]
    and let $\ell_0,\dots,\ell_{k+2}$ and $\widetilde\ell_0,\dots,\widetilde\ell_{k+2}$ be the Lagrange bases of $\mathcal P_{k+2}$ associated with $\{\vartheta_i\}$ and $\{\varphi_i\}$.
    The output weights are the $2k+5$ real numbers
    \[
        a_{j}^{-}:=\ell_j''(0),\qquad a_{j}^{+}:=\widetilde\ell_j''(0)\quad(1\le j\le k+2),
        \qquad
        a_{0}:=\ell_0''(0)+\widetilde\ell_0''(0),
    \]
    and we set $C_\star:=|a_{0}|+\sum_{j=1}^{k+2}(|a_{j}^{-}|+|a_{j}^{+}|)$.
\end{definition}

They are available in closed form: for $1\le j\le k+2$,
\begin{equation}\label{eq:weights-closed}
    \ell_j''(0)=-\frac{2}{\vartheta_j}
    \Biggl(\sum_{\substack{m\ne j, m\ge1}}\frac{1}{\vartheta_m}\Biggr)
    \prod_{\substack{i\ne j, i\ge1}}\frac{\vartheta_i}{\vartheta_i-\vartheta_j},
    \qquad
    \ell_0''(0)=-\sum_{j\ge1}\ell_j''(0),
\end{equation}
and likewise for $\widetilde\ell$.
No linear system has to be solved, and no moment of a truncated profile has to be computed; the weights depend only on $k$ and on the profile nodes, never on $x$, $\rho$ or $N$.

\begin{definition}[The network and the kernel]\label{def:kernel-network}
    With the weights of Definition~\ref{def:kernel-weights}, let $\Psi_{\rho}:[0,1]\times\R\to\R$ be the one-hidden-layer ReLU network with $2k+5$ units defined by
    \begin{equation}\label{eq:Psi}
        \Psi_{\rho}(x,X)
        =\sum_{j=1}^{k+2}a_{j}^{-}\bigl(X-(1-\rho\vartheta_j)x\bigr)_{+}+a_{0}(X-x)_{+}+\sum_{j=1}^{k+2}a_{j}^{+}\bigl(X-(1-\rho\varphi_j)x-\rho\varphi_j\bigr)_{+}.
    \end{equation}
    Set
    \[
        \Kst_{\rho}(x,X):=\frac{\Psi_{\rho}(x,X)}{c_{\rho}(x)}
        ,\qquad
        c_{\rho}(x):=\rho^{2}q_\partial(x)
        ,\qquad
        q_\partial(x):=x^{2}+(1-x)^{2}
        .
    \]
\end{definition}

In centered coordinates, the three groups of units in \eqref{eq:Psi} have breakpoints $y_j^-=-\rho x\vartheta_j$, $y^0=0$, and $y_j^+=\rho(1-x)\varphi_j$: these are exactly the two scaled stencils and their shared center.
Lemma~\ref{lem:stencil} combines their discrete moments into $T_m=2\delta_{m,2}c_{\rho}(x)$ for $0\le m\le k+2$.
Lemma~\ref{lem:relu-moments} then gives a total mass of $c_{\rho}(x)$ and vanishing moments of orders $1,\ldots,k$, so division by $c_{\rho}(x)$ normalizes the kernel.

Each preactivation in \eqref{eq:Psi} is affine in $(x,X)$ with constant coefficients, so $\Psi_{\rho}$ belongs to the class in \eqref{eq:class-Psi}.
Its positive normalization factor satisfies $\rho^{2}/2\le c_{\rho}(x)\le\rho^2$.

The following proposition verifies the support, moments, and norm bounds required in Appendix~\ref{app:lepski}, and supplies the magnitude bounds used in the Transformer construction of Appendix~\ref{app:construction}.

\begin{proposition}[The kernels]\label{prop:kernel}
    For every $k\ge1$, every $\rho\in(0,1]$ and every $x\in[0,1]$, the kernel of Definition~\ref{def:kernel-network} satisfies:
    \begin{enumerate}[label=(\roman*),leftmargin=*]
        \item $\supp\Kst_{\rho}(x,\cdot)\subseteq\bigl[x-\rho x,\ x+\rho(1-x)\bigr]$, where the enclosing interval has length exactly $\rho$ and is contained in $[x-\rho,x+\rho]\cap[0,1]$;
        \item $\int\Kst_{\rho}(x,X) dX=1$ and $\int(X-x)^{i}\Kst_{\rho}(x,X) dX=0$ for $1\le i\le k$;
        \item $\bigl\|\Psi_{\rho}(x,\cdot)\bigr\|_\infty\le\rho C_\star$, hence $\bigl\|\rho \Kst_{\rho}(x,\cdot)\bigr\|_\infty\le2C_\star$ and $\int\bigl|\Kst_{\rho}(x,X)\bigr| dX\le2C_\star$.
    \end{enumerate}
    All bounds are uniform in $x$ and $\rho$, and $C_\star$ depends only on $k$ and on the profile nodes.
    In particular, Assumption~\ref{ass:kernel} is satisfied.
\end{proposition}

\begin{proof}
    Work in the centered variable $v=X-x$ and write $\Psi_{\rho}(x,x+v)=\sum_la_l(v-y_l)_{+}$.
    The breakpoints are
    \[
        y^-_j=-\rho x\vartheta_j\ \ (1\le j\le k+2),\qquad y^0=0,\qquad
        y^+_j=\rho(1-x)\varphi_j\ \ (1\le j\le k+2),
    \]
    so they all lie in $[-\rho x,\ \rho(1-x)]$, the two extremes being attained at $j=k+2$ since $\vartheta_{k+2}=\varphi_{k+2}=1$.

    With $T_m=\sum_la_ly_l^{m}$ as in Lemma~\ref{lem:relu-moments} and Lemma~\ref{lem:stencil} applied to each of the two node sets,
    \[
        T_0=\sum_{i=0}^{k+2}\ell_i''(0)+\sum_{i=0}^{k+2}\widetilde\ell_i''(0)=0,
        \qquad
        T_m=(-\rho x)^{m}  \sum_{j\ge1} \ell_j''(0)\vartheta_j^{m}
        +\bigl(\rho(1-x)\bigr)^{m}  \sum_{j\ge1} \widetilde\ell_j''(0)\varphi_j^{m}
        =2 \delta_{m,2} c_{\rho}(x)
    \]
    for $1\le m\le k+2$, the central unit contributing only to $T_0$.
    In particular, $T_{1}=0$, so Lemma~\ref{lem:relu-moments} gives
    \[
        \supp\Psi_{\rho}(x,x+\cdot)
        \subseteq[-\rho x,\rho(1-x)]
        .
    \]
    Equivalently,
    \[
        \supp\Kst_{\rho}(x,\cdot)
        \subseteq\bigl[x-\rho x,\ x+\rho(1-x)\bigr],
    \]
    which proves (i).
    The moment formula gives
    \[
        \int\Psi_{\rho}(x,x+v) dv=\frac{T_2}{2}=c_{\rho}(x),
        \qquad
        \int v^{i}\Psi_{\rho}(x,x+v) dv=\frac{T_{i+2}}{(i+1)(i+2)}=0,
        \quad 1\le i\le k,
    \]
    since $3\le i+2\le k+2$.
    Dividing by $c_{\rho}(x)$ gives (ii).
    This is where the two extra nodes are needed: cancelling the moments of orders $1$ through $k$ of $\Kst_{\rho}$ amounts to cancelling $T_m$ up to $m=k+2$.

    For $v$ in the support, since $|v-y_l|\le\rho$ for every $l$, we have $|\Psi_{\rho}(x,x+v)|\le\rho\sum_l|a_l|=\rho C_\star$, and $\Psi_{\rho}$ vanishes outside the interval $[-\rho x,\rho(1-x)]$.
    Dividing by $c_{\rho}(x)\ge\rho^{2}/2$ gives $\|\Kst_{\rho}(x,\cdot)\|_\infty\le2C_\star/\rho$, and integrating over an interval of length $\rho$ gives $\int|\Kst_{\rho}|\le2C_\star$.
    This proves (iii).
\end{proof}

\begin{remark}[Interior and boundary]\label{rem:kernel-interior}
    The shape generally varies with $x$ even away from the endpoints.
    The three groups of units play distinct roles.
    The left breakpoints $-\rho x\vartheta_j$ are pinned to the left endpoint of the domain, the right ones $\rho(1-x)\varphi_j$ to the right endpoint, and the central unit to the query point itself.
    At $x=1/2$ with $\vartheta=\varphi$ the two groups are symmetric and $\Kst_{\rho}(x,\cdot)$ is symmetric about $1/2$; as $x$ approaches an endpoint the interval containing the support becomes asymmetric and the profile becomes asymmetric toward the side where data are available.
    A single family therefore serves the interior and both boundaries, and the asymmetry is carried by the input weights alone.
\end{remark}

\section{Transformer Construction}\label{app:construction}

This section constructs a single, fixed Transformer that maps a context and a query to an approximation of Lepski's rule.
The network does not fit a regression function separately for each prompt.
Instead, its forward pass computes the candidate kernel estimates, compares them across bandwidths, and selects a bandwidth at the query location.
Appendix~\ref{app:lepski} bounds the statistical risk of Lepski's rule.
Here we specify the attention and feed-forward matrices in Definition~\ref{def:tf} and bound the resulting approximation error.

\paragraph{Reference estimator and approximation guarantee.}
For the bandwidth grid defined in \eqref{eq:grid} and \eqref{eq:underline-rho_N}, we write $\Mrho=J_N+1$ and $\varrho_r=\rho_{J_N+1-r}$ for $r\in[\Mrho]$, so that we have
\[
    \underline\rho_N
    =\varrho_1
    <\cdots
    <\varrho_{\Mrho}
    =1
    .
\]
Thus $\ell<r$ means that $\varrho_{\ell}$ is a finer bandwidth than $\varrho_r$.
For a prompt $Z=(\bX,\bY,x)$, the candidate estimates computed from the original responses $Y_i$ and their comparison thresholds are
\[
    \hat{f}_r(x)=\frac1N\sum_{i=1}^N\frac{\Kst_{\varrho_r}(x,X_i)}{\mu_X(X_i)}Y_i,
    \qquad
    c_{r,\ell}
    :=\psi_N(\varrho_r,\varrho_{\ell})
    =A\{\phi_N(\varrho_r)+\phi_N(\varrho_{\ell})\}
    .
\]
Lepski's index $\hat r=\hat r(x)$ is the largest $r$ for which $|\hat{f}_r(x)-\hat{f}_{\ell}(x)|\le c_{r,\ell}$ for every $\ell<r$.
The approximation target is $\hat{f}_{\mathrm{Lep}}(x)=\Clip_{B_f}(\hat{f}_{\hat r}(x))$.

\paragraph{Construction.}
The kernels of Definition~\ref{def:kernel-network} satisfy
\[
 \Psi_\rho(x,u)=\rho^2q_\partial(x)\Kst_\rho(x,u),
 \qquad q_\partial(x)=x^2+(1-x)^2\in[1/2,1].
\]
The function $\Psi_\rho$ is represented exactly by a ReLU network with one hidden layer.
To obtain $\Kst_\rho$, we must also multiply by $\rho^{-2}$ and $q_\partial(x)^{-1}$.
We therefore first compute scaled candidates
\[
    \bar f_r=q_\partial(x)\hat{f}_r
    .
\]
Because $q_\partial(x)>0$ is common to all bandwidths, $|\hat{f}_r-\hat{f}_{\ell}|\le c_{r,\ell}$ if and only if $|\bar f_r-\bar f_{\ell}|\le q_\partial(x)c_{r,\ell}$.
Thus we can perform the comparisons using the scaled candidates and thresholds, and multiply the selected value by $q_\partial(x)^{-1}$ once at the end.

\subsection{Elementary Operations Available in One Feed-Forward Layer}\label{sec:construction-primitives}

A Transformer block applies attention, a residual feed-forward update $h\mapsto h+W_{2}\relu(W_{1}h)$, and then coordinatewise clipping.
In $W_2\relu(W_1h)$, each row of $W_1$ specifies the input to one ReLU unit, and each column of $W_2$ specifies that unit's contribution to the token coordinates.
Several functions of the same token $h$ can therefore be computed in parallel by using different hidden units.
However, a function that uses another function's output must be evaluated in a later layer.

Each token contains a distinguished coordinate $c_{\mathrm{const}}$ that is fixed to one throughout the construction.
An affine function of the other coordinates is therefore a linear function of $h$: its constant term is an entry in column $c_{\mathrm{const}}$ of $W_1$.
The constant coordinate and the token-type indicators defined below remain unchanged throughout the construction.

\begin{lemma}[Exact affine updates]\label{lem:affine-update}
    Suppose $\ell_{j}(h)=a_{j}^{\top}h$, $j\in[J]$ are affine functions on the hyperplane $\{h\in\mathbb{R}^{d_{e}}:c_{\mathrm{const}}(h)=1\}$.
    Then there exists a feed-forward layer of width $d_{\mathrm{ff}}=2J$ with $\|W_{1}\|_{\infty}\le\max_{j}\|a_{j}\|_{\infty}$ and $\|W_{2}\|_{\infty}\le1$ that satisfies
    \[
        c_{j}(h+W_2\relu(W_1h))
        =c_{j}(h)+\ell_{j}(h),\qquad j\in[J],
    \]
    for coordinates $c_{1},\ldots,c_{J}$, while leaving all other coordinates unchanged.
\end{lemma}
\begin{proof}
    On the hyperplane $\{h\in\mathbb{R}^{d_{e}}:c_{\mathrm{const}}(h)=1\}$, an affine function $\ell(h)=a^{\top}h$ can be added exactly to any prescribed coordinate by using
    \[
        \relu(a^{\top}h)-\relu(-a^{\top}h)
        =a^{\top}h
        .
    \]
    Consequently, $J$ affine additions $\ell_{j}(h)=a_{j}^{\top}h$, $j\in[J]$, to prescribed coordinates $c_{j}$ can be performed in parallel by using the pair of rows $a_{j}^{\top},-a_{j}^{\top}$ in $W_{1}$ and entries $+1,-1$ in the corresponding columns of row $c_j$ of $W_2$.
    This uses width $d_{\mathrm{ff}}=2J$ and satisfies $\|W_{1}\|_{\infty}\le\max_{j}\|a_{j}\|_{\infty}$ and $\|W_{2}\|_{\infty}\le1$.
\end{proof}

\begin{lemma}\label{lem:overwrite}
    Let $F:\R^{d_{e}}\to\R$ be a function that can be computed exactly by a one-hidden-layer ReLU network of width $d_{\mathrm{ff}}$.
    Then there exists a feed-forward layer of width $d_{\mathrm{ff}}+2$ that replaces the value of a coordinate $c$ of token $h$ by $F(h)$, while leaving all other coordinates unchanged.
\end{lemma}
\begin{proof}
    To replace coordinate $h_{c}$ by $F(h)$, the feed-forward layer adds $F(h)-h_{c}$ to that coordinate, so that the residual update gives $h_{c}+\left(F(h)-h_{c}\right)=F(h)$.
    The linear term $-h_{c}=-\relu(h_{c})+\relu(-h_{c})$ can be represented exactly using two ReLU units.
\end{proof}

Later, we sometimes apply such an overwrite only to a specified token type, such as a data token, a bandwidth token, or the auxiliary null token introduced in Appendix~\ref{app:tokenization}.
In that case, both $F(h)$ and $-h_{c}$ must contribute zero on the other token types.
Lemma~\ref{lem:gating} implements this restriction by modifying the rows of $W_1$.

\begin{lemma}[Multiplication by binary coordinates]\label{lem:binary-product}
    Let $C>0$ and let $q\ge1$ be an integer.
    There is a one-hidden-layer ReLU network $\Phi_C^{\mathrm{gate}}=W_2\relu(W_1(\cdot)):\R^{1+q}\to\R^q$ of width $2q+2$, with $\|W_{1}\|_{\infty}\le1\vee C$ and $\|W_{2}\|_{\infty}\le1$, such that for any $|z|\le C$ and $t\in\{0,1\}^q$,
    \[
        \Phi_C^{\mathrm{gate}}(z,t)_{m}
        =zt_m,\qquad m\in[q]
        .
    \]
\end{lemma}
\begin{proof}
    For $C>0$, $|z|\le C$, and $t\in\{0,1\}$, define
    \begin{equation}\label{eq:gate}
        \operatorname{Gate}_{C}(z,t)
        :=\relu(z)-\relu(z-Ct)-\relu(-z)+\relu(-z-Ct)
        .
    \end{equation}
    Then we have
    \[
        \operatorname{Gate}_{C}(z,t)
        =zt
        .
    \]
    Hence, for $t=(t_{1},\ldots,t_{q})\in\{0,1\}^{q}$, the vector $(zt_{1},\ldots,zt_{q})$ can be computed exactly by a one-hidden-layer ReLU network of width $2q+2$: the two units $\relu(z)$ and $\relu(-z)$ are shared across coordinates, and two additional shifted units are used for each $t_{m}$.
    Each row of $W_1$ has entries among $0,\pm1,-C$, while each entry of $W_2$ is $0$ or $\pm1$.
    This gives the stated bounds on $\|W_1\|_\infty$ and $\|W_2\|_\infty$.
\end{proof}

The same feed-forward layer acts on every token, but some updates below should act only on one or more token types.
Let $\tau(h)\in\{0,1\}$ be the corresponding binary type indicator, with $\tau(h)=1$ on the tokens to be updated and $\tau(h)=0$ on the others; the indicators used in the construction are defined in Appendix~\ref{app:tokenization}.

\begin{lemma}[Updates selected by a binary indicator]\label{lem:gating}
    Suppose $|[W_1h]_j|\le C$ for every input token and every hidden unit.
    Let $\tau(h)\in\{0,1\}$ for every input token, and suppose a fixed vector $a_\tau\in\R^{d_e}$ satisfies $1-\tau(h)=a_\tau^\top h$ on all such tokens.
    Define $W_1^{(\tau)}$ by
    \begin{equation}\label{eq:type-gating}
        [W_1^{(\tau)}h]_j
        =[W_1h]_j-2C\{1-\tau(h)\}
        .
    \end{equation}
    Then $W_2\relu(W_1^{(\tau)}h)$ applies the original update exactly to the selected token types, i.e. tokens with $\tau(h)=1$, and leaves all other tokens unchanged through the residual connection.
    This modification does not change the hidden width or $W_2$, and $\|W_1^{(\tau)}\|_\infty\le\|W_1\|_\infty+2C\|a_\tau\|_\infty$.
\end{lemma}
\begin{proof}
    Replacing each hidden preactivation by $W_1^{(\tau)}h$ leaves the feed-forward update unchanged when $\tau(h)=1$ and makes it zero when $\tau(h)=0$.
    Indeed, in the latter case $[W_1^{(\tau)}h]_j\le-C<0$ for every $j$; thus $\relu(W_1^{(\tau)}h)=0$.
    Subtracting $2Ca_\tau^\top$ from each row of $W_1$ gives the stated bound on $\|W_1^{(\tau)}\|_\infty$.
\end{proof}

\begin{lemma}[Multiplication]\label{lem:mult}
    Let $B_{1},B_{2}>0$ and $\varepsilon>0$, and set $n=\lceil\sqrt{2B_{1}B_{2}/\varepsilon}\rceil$.
    There exist matrices $W_{1}\in\R^{2n\times3}$ and $W_{2}\in\R^{1\times2n}$ such that
    \[
        \Phi_{\times}(y,z)
        :=W_{2}\relu\left(W_{1}(y,z,1)^{\top}\right)
        ,\qquad (y,z)\in\R^{2},
    \]
    has width $2n$ and satisfies
    \[
        \|W_{1}\|_{\infty}
        \le B_{1}^{-1}\vee B_{2}^{-1}\vee2
        ,\qquad
        \|W_{2}\|_{\infty}
        \le B_{1}B_{2}
        .
    \]
    Moreover,
    \[
        \sup_{\substack{|y|\le B_{1},|z|\le B_{2}}}
        |\Phi_{\times}(y,z)-yz|
        \le\varepsilon
        ,\qquad
        \sup_{\substack{|y|\le B_{1},|z|\le B_{2}}}|\Phi_{\times}(y,z)|
        \le B_{1}B_{2}+\varepsilon
        .
    \]
    If a Transformer token contains coordinates $y,z$ and the fixed coordinate $c_{\mathrm{const}}(h)=1$, the same map is represented in its feed-forward addition by placing the three columns of $W_{1}$ at these input coordinates and the row of $W_{2}$ at the desired output coordinate, with all other entries set to zero.
\end{lemma}
\begin{proof}
    Let $q_n$ be the piecewise affine interpolant of $u^2$:
    \[
        q_{n}(u)
        =u_{j}^{2}+\frac{u_{j+1}^{2}-u_{j}^{2}}{u_{j+1}-u_{j}}
        (u-u_{j})
        ,\qquad u\in[u_{j},u_{j+1}]
        ,\quad u_{j}=-2+\frac{4j}{n}
        ,\quad j=0,\ldots,n-1.
    \]
    Since the mesh width is $4/n$, the interpolation error satisfies
    \[
        \sup_{|u|\le2}|q_{n}(u)-u^{2}|
        \le\frac{4}{n^{2}}.
    \]
    On $[-2,2]$, the interpolant admits the ReLU representation
    \[
        q_n(u)=4+\sum_{j=0}^{n-1}\sigma_j\relu(u-u_j),
        \quad \sigma_0=-4+4/n,\quad \sigma_j=8/n\quad(j\ge1).
    \]
    Define
    \[
        \Phi_\times(y,z)
        =\frac{B_1B_2}{4}\left\{q_n\left(\frac{y}{B_1}+\frac{z}{B_2}\right)-q_n\left(\frac{y}{B_1}-\frac{z}{B_2}\right)\right\}
        .
    \]
    If $|y|\le B_{1}$ and $|z|\le B_{2}$, both arguments of $q_{n}$ belong to $[-2,2]$.
    Using $(a+b)^{2}-(a-b)^{2}=4ab$ and the interpolation bound above, we obtain
    \[
        |\Phi_{\times}(y,z)-yz|
        \le\frac{2B_{1}B_{2}}{n^{2}}
        \le\varepsilon.
    \]
    Since $|yz|\le B_{1}B_{2}$, this also gives
    \[
        |\Phi_{\times}(y,z)|
        \le B_{1}B_{2}+\varepsilon.
    \]

    It remains to verify the stated network size and coefficient bounds.
    Substituting the ReLU representation of $q_n$ into $\Phi_{\times}$, the constant terms cancel, and we obtain $n$ ReLU units for each of the two arguments $y/B_1+z/B_2$ and $y/B_1-z/B_2$.
    Hence, the width is $2n$.

    Each row of $W_{1}$ has entries $\pm B_{1}^{-1}$ and $\pm B_{2}^{-1}$ in the $y$ and $z$ columns, respectively, and entry $-u_j$ in the fixed constant-coordinate column.
    Since $|u_j|\le2$, we have
    \[
        \|W_{1}\|_{\infty}
        \le B_{1}^{-1}\vee B_{2}^{-1}\vee2
        .
    \]
    The corresponding coefficients in $W_2$ have absolute values $B_1B_2|\sigma_j|/4$.
    For $n\ge2$, we have $|\sigma_j|\le4$, while $\sigma_0=0$ for $n=1$.
    Hence we have $\|W_2\|_\infty\le B_1B_2$.
\end{proof}

In every application of Lemma~\ref{lem:mult} below, the affine shifts in its hidden units are implemented using the fixed token coordinate $c_{\mathrm{const}}=1$.

The following standard construction combines the error bound for piecewise linear interpolation of $C^{2}$ functions with the exact representation of univariate continuous piecewise linear functions by shallow ReLU networks; see, e.g., \citep{arora2018understanding}.
We record the explicit coefficient bounds needed below.

\begin{lemma}[Piecewise affine approximation of a smooth function]\label{lem:interp}
    Let $g\in C^{2}([0,1])$ and $\varepsilon>0$.
    Set $n=\max\{1,\lceil\sqrt{\|g''\|_{\infty}/(8\varepsilon)}\rceil\}$ and $u_{i}=i/n$ for $i=0,\ldots,n$, and let $\Phi_{g}$ be the piecewise affine interpolant satisfying $\Phi_{g}(u_{i})=g(u_{i})$.
    Then
    \[
        \|\Phi_{g}-g\|_{\infty}\le\varepsilon
        ,\qquad
        \min_{u\in[0,1]}g(u)\le\Phi_{g}(u)\le\max_{u\in[0,1]}g(u)
        .
    \]
    Suppose that a token $h$ contains the scalar coordinate $u\in[0,1]$ and the fixed constant coordinate $c_{\mathrm{const}}(h)=1$.
    Then $\Phi_{g}(u)$ can be represented in $W_{2}\relu(W_{1}h)$ with a hidden layer of width $n+1$.
    The matrices can be chosen so that $\|W_{1}\|_{\infty}\le1$ and $\|W_{2}\|_{\infty}\le\|g\|_{\infty}\vee\|g'\|_{\infty}\vee2\|g''\|_{\infty}$.
\end{lemma}
\begin{proof}
    For $i\in[n]$ and $u\in[u_{i-1},u_{i}]$, let $t=n(u-u_{i-1})\in[0,1]$.
    Then we have
    \[
        \Phi_{g}(u)
        =(1-t)g(u_{i-1})+tg(u_{i})
        .
    \]
    Thus $\Phi_{g}(u)$ lies in the interval $[\min_{u\in[u_{i-1},u_{i}]}g(u),\max_{u\in[u_{i-1},u_{i}]}g(u)]$.
    Moreover, the linear interpolation error satisfies
    \[
        |\Phi_{g}(u)-g(u)|
        \le\frac{\|g''\|_{\infty}}{8n^{2}}
        \le\varepsilon
        .
    \]
    Taking the supremum over all subintervals proves the two approximation properties in the statement.

    It remains to represent this interpolant by a ReLU layer.
    For $i\in[n]$, define its slope on $[u_{i-1},u_{i}]$ by $s_{i}=n\{g(u_{i})-g(u_{i-1})\}$.
    Then, for $u\in[0,1]$, we have
    \[
        \Phi_{g}(u)
        =g(0)+s_{1}\relu(u)+\sum_{i=1}^{n-1}(s_{i+1}-s_{i})\relu(u-u_{i})
        .
    \]
    Indeed, the right-hand side starts at $g(0)$ with slope $s_{1}$, and the term $(s_{i+1}-s_{i})\relu(u-u_{i})$ changes the slope from $s_{i}$ to $s_{i+1}$ after $u_{i}$.
    To realize this formula, use the $n$ hidden units
    \[
        \relu(u-u_{i}c_{\mathrm{const}}(h))
        =\relu(u-u_{i})
        ,\qquad i=0,\ldots,n-1
        ,
    \]
    and one constant unit $\relu(c_{\mathrm{const}}(h))=1$.
    For the unit indexed by $i$, the corresponding row of $W_{1}$ has entry $1$ in the $u$ coordinate, entry $-u_{i}$ in the $c_{\mathrm{const}}$ coordinate, and zeros elsewhere; the constant unit has only the entry $1$ in the $c_{\mathrm{const}}$ coordinate.
    Since $0\le u_{i}\le1$, we have $\|W_{1}\|_{\infty}\le1$.

    Order the hidden units as the constant unit followed by the units with $i=0,\ldots,n-1$.
    In the prescribed row of $W_{2}$, take the corresponding entries to be
    \[
        g(0),\quad s_{1},\quad s_{2}-s_{1},\quad\ldots,\quad s_{n}-s_{n-1}
        .
    \]
    By the mean value theorem, $s_{i}=g'(\xi_{i})$ for some $\xi_{i}\in(u_{i-1},u_{i})$.
    Therefore $|s_{1}|\le\|g'\|_{\infty}$ and, for $i=1,\ldots,n-1$,
    \[
        |s_{i+1}-s_{i}|
        \le\frac{2\|g''\|_{\infty}}{n}
        \le2\|g''\|_{\infty}
        .
    \]
    Together with $|g(0)|\le\|g\|_{\infty}$, this gives the stated bound on $\|W_{2}\|_{\infty}$.
    The construction uses $n$ units of the form $\relu(u-u_{i})$ and one constant unit, so its hidden width is $n+1$.
\end{proof}

\subsection{Token Coordinates and Initial Embedding}\label{app:tokenization}

There are three token types: $N$ data tokens, $\Mrho$ bandwidth tokens, and one auxiliary token $h_\emptyset$, also called the null token.
Data token $h_i$ initially contains the covariate $X_i$, the clipped response, and the query $x$.
Bandwidth token $b_r$ stores the candidate estimate and comparison results for bandwidth $\varrho_r$.
The auxiliary token contains no additional observation.
In Block~4, some attention heads assign it a large weight to suppress contributions from data tokens; in Blocks~9--10, it stores the final prediction.
The sequence length and embedding dimension are
\begin{equation}\label{eq:S}
    S=N+\Mrho+1,\qquad
    d_e=2\Mrho+6.
\end{equation}

Write a token in the order
\[
 h=(c_1,c_2,c_3,\mathrm{I},\mathrm{II};\tau_{\mathrm d},\tau_\emptyset,1)
 \in\R^{d_{e}}.
\]
The scalar coordinates $c_1,c_2,c_3$ are followed by two groups of $\Mrho$ coordinates, denoted by $\mathrm{I}$ and $\mathrm{II}$, with indices $\mathrm{I}_{m}=3+m$ and $\mathrm{II}_{m}=3+\Mrho+m$.
The last three coordinates have indices $2\Mrho+4,2\Mrho+5,2\Mrho+6$ and store the two type indicators and the constant $c_{\mathrm{const}}$, respectively.
For each coordinate $c$, let $e_{d_{e},c}=(0,\ldots,0,1,0,\ldots,0)\in\R^{d_e}$ denote the vector whose entry at coordinate $c$ is one and whose other entries are zero.
Similarly, for $r\in[\Mrho]$, let $e_{\Mrho,r}\in\R^{\Mrho}$ denote the vector whose $r$-th entry is one and whose other entries are zero.

\begin{definition}[Embedding]\label{def:embedding}
    For a response bound $B_Y$ chosen in Appendix~\ref{sec:density-boundary-factor}, put $Y_i'=\Clip_{B_Y}(Y_i)$ and define
    \[
        h_i^{(0)}
        =(x,X_{i},Y_{i}',0_{\Mrho},0_{\Mrho},1,0,1),
        \qquad
        b_{r}^{(0)}
        =(r,0,0,0_{\Mrho},e_{\Mrho,r},0,0,1),
        \qquad
        h_\emptyset^{(0)}
        =(0,0,0,0_{\Mrho},0_{\Mrho},0,1,1)
        .
    \]
    The parameter-free embedding is
    \begin{equation}\label{eq:embed}
    \Emb_{d_e}(Z)
    :=H^{(0)}
    :=[h_1^{(0)},\ldots,h_N^{(0)},b_1^{(0)},\ldots,b_{\Mrho}^{(0)},h_\emptyset^{(0)}]
    \in\R^{d_e\times S}
    \end{equation}
    with $S=N+\Mrho+1$ and $d_e=2\Mrho+6$.
\end{definition}

The three token-type indicators are given by
\[
 (\tau_{\mathrm d},\tau_\emptyset)=
 \begin{cases}
 (1,0),&\text{data},\\
 (0,0),&\text{bandwidth},\\
 (0,1),&\text{null},
 \end{cases}
 \qquad
 \tau_{\mathrm{bw}}=1-\tau_{\mathrm d}-\tau_\emptyset.
\]

\subsection{Density Correction and the Common Boundary Factor}\label{sec:density-boundary-factor}

\paragraph{Fixed quantities and scope.}
For the construction below, assume $B_f>0$, $\sigma_\xi>0$, and $\mu_X\in C^2([0,1])$ with $0<\mu_{\min}\le\mu_X\le\mu_{\max}$.
Fix the kernel order $k$ in Definition~\ref{def:kernel-network} and the nodes in Definition~\ref{def:kernel-weights}.
Also fix the constants $a>1$, $C_{\min}\ge1$, and $D\ge1$ that determine the bandwidth grid $\mathcal{H}_{N}$ in \eqref{eq:grid} and comparison thresholds, with $A$ calibrated as in \eqref{eq:calibration-A}.
Finally, fix bounds on $\|\mu_X'\|_\infty$ and $\|\mu_X''\|_\infty$.
Constants denoted by $C$ or $N_0$ may depend on these fixed quantities, as well as on $B_f,\sigma_\xi,\mu_{\min},\mu_{\max}$, but not on the prompt, $N$, $T$, or the particular regression function.

Choose
\[
 B_Y=B_f+\sigma_\xi\sqrt{6\log(eN)},\qquad B=B_f,
\]
and increase $N_0$ so that $2\le\Mrho\le N-1$ holds.

\begin{lemma}[Three scalar interpolants]\label{lem:density-boundary}
    Define
    \[
        q_\mu(u)=\mu_X(u)^{-1},\qquad
        q_\partial(u)=u^2+(1-u)^2,\qquad
        j_\partial(u)=q_\partial(u)^{-1},
        \qquad u\in[0,1].
    \]
    For any $\varepsilon_\mu,\varepsilon_\partial,\varepsilon_j>0$, there exist one-hidden-layer ReLU networks $Q_\mu,Q_\partial,J_\partial$ satisfying
    \[
        \|Q_\mu-q_\mu\|_\infty\le\varepsilon_\mu,\qquad
        \|Q_\partial-q_\partial\|_\infty\le\varepsilon_\partial,\qquad
        \|J_\partial-j_\partial\|_\infty\le\varepsilon_j.
    \]
    Moreover, we have $Q_\mu([0,1])\subseteq[\mu_{\max}^{-1},\mu_{\min}^{-1}]$, $Q_\partial([0,1])\subseteq[1/2,1]$, and $J_\partial([0,1])\subseteq[1,2]$.
    Their hidden widths $d_\mu,d_\partial,d_j$ can be chosen so that $d_\mu\le 2+\sqrt{H_\mu/(8\varepsilon_\mu)}$, $d_\partial\le2+\sqrt{1/(2\varepsilon_\partial)}$, and $d_j\le2+\sqrt{10/\varepsilon_j}$, where
    \[
        H_\mu
        :=\frac{2\|\mu_X'\|_\infty^2}{\mu_{\min}^3}
        +\frac{\|\mu_X''\|_\infty}{\mu_{\min}^2}.
    \]
    The entries of the matrices of the ReLU networks are bounded by
    \[
        1\vee\mu_{\min}^{-1}\vee\frac{\|\mu_X'\|_\infty}{\mu_{\min}^2}\vee2H_\mu
        ,\qquad
        1\vee2\vee2\cdot4
        =8
        ,\qquad
        2\vee8\vee2\cdot80
        =160
        ,
    \]
    respectively.
\end{lemma}

\begin{proof}
    We apply Lemma~\ref{lem:interp} to each of the three functions.
    First, since $\mu_X\ge\mu_{\min}>0$, we have
    \[
        q_\mu''(u)
        =\frac{2\mu_X'(u)^2}{\mu_X(u)^3}
        -\frac{\mu_X''(u)}{\mu_X(u)^2},
    \]
    and hence $\|q_\mu''\|_\infty\le H_\mu$.
    Lemma~\ref{lem:interp} therefore gives a network $Q_\mu$ with the stated approximation error and $d_\mu\le 2+\sqrt{H_\mu/(8\varepsilon_\mu)}$.
    Next, since $q_\partial(u)=2u^2-2u+1$, we have $q_\partial''(u)=4$.
    Thus Lemma~\ref{lem:interp} gives $d_\partial\le 2+\sqrt{4/(8\varepsilon_\partial)}=2+\sqrt{1/(2\varepsilon_\partial)}$.
    Finally, we have $q_\partial(u)\in[1/2,1]$ on $[0,1]$, and
    \[
        j_\partial''(u)
        =\frac{2q_\partial'(u)^2}{q_\partial(u)^3}
        -\frac{q_\partial''(u)}{q_\partial(u)^2}.
    \]
    Since $|q_\partial'(u)|\le2$ and $q_\partial''(u)=4$, we have $\|j_\partial''\|_\infty\le80$.
    Thus Lemma~\ref{lem:interp} yields $d_j\le 2+\sqrt{80/(8\varepsilon_j)}=2+\sqrt{10/\varepsilon_j}$.
    The range bounds and coefficient bounds are immediate from Lemma~\ref{lem:interp}.
\end{proof}

\paragraph{Clipped candidate estimates.}
The reference candidate $\hat{f}_r(x)$ uses the inverse-density weight $q_\mu(X_i)=\mu_X(X_i)^{-1}$.
Since the Transformer receives the clipped responses $Y_i'=\Clip_{B_Y}(Y_i)$, define
\begin{equation}\label{eq:bar-candidates}
    U_i'=Y_i'q_\mu(X_i),
    \qquad
    \bar f_r'
    =\frac{1}{N\varrho_r^{2}}
    \sum_{i=1}^{N}\Psi_{\varrho_r}(x,X_i)U_i',
\end{equation}
and recall that
\[
    \bar f_r
    =q_\partial(x)\hat{f}_r(x)
    =\frac{1}{N\varrho_r^{2}}
    \sum_{i=1}^{N}\Psi_{\varrho_r}(x,X_i)Y_iq_\mu(X_i).
\]
Blocks~1--4 approximate $\bar f_r'$.
On $\mathcal{C}=\{\max_{i}|Y_i|\le B_Y\}$, the clipping is inactive, so $\bar f_r'=\bar f_r$ holds for every $r$.

\subsection{The Ten Blocks and Their Intermediate States}\label{sec:ten-blocks}

We specify the computation in each block and then bound all intermediate values in Appendix~\ref{sec:calibration}.
Notation such as $e_{d_{e},c_{\mathrm d}}$, $e_{d_{e},c_\emptyset}$, and $e_{d_{e},c_{\mathrm{const}}}$ refers to the coordinates carrying $\tau_{\mathrm d}$, $\tau_\emptyset$, and the constant.
All unlisted heads have $V_m=0$.
Every ReLU unit in a feed-forward layer takes its input from the token vector produced by the preceding attention layer.
When an update is restricted to one token type, Lemma~\ref{lem:gating} is applied to these subtraction terms as well.

\subsubsection{Block 1: Broadcast the Query and Evaluate the Required Functions}

Recall that $\mathrm{I}=(\mathrm{I}_{1},\ldots,\mathrm{I}_{\Mrho})$ and $\mathrm{II}=(\mathrm{II}_{1},\ldots,\mathrm{II}_{\Mrho})$ are the two $\Mrho$-dimensional groups of working coordinates in each token.
At initialization, the query $x$ appears in coordinate $c_1$ of the data tokens only.
We first copy $x$ to coordinate $\mathrm{I}_{1}$ of every token, so that it can also be used by the bandwidth and auxiliary tokens.

Use one attention head with
\[
    Q
    =K=0,\qquad
    V
    =\frac{S}{N}e_{d_{e},\mathrm{I}_{1}}
    \left(e_{d_{e},c_1}-\sum_{m=1}^{\Mrho}m e_{d_{e},\mathrm{II}_{m}}\right)^{\top}.
\]
For a data token, the linear form in parentheses equals $x$, since its group $\mathrm{II}$ is zero.
For bandwidth token $b_r$, it equals $r-r=0$, since its $c_1$-coordinate is $r$ and group $\mathrm{II}$ is $e_{\Mrho,r}$.
It is also zero on the auxiliary token.
Therefore, the sum of the value vectors over all tokens is $(S/N)Nxe_{d_{e},\mathrm{I}_{1}}$.
Since $Q=K=0$, the attention weights are uniform and equal to $1/S$, so the attention layer writes exactly $x$ into coordinate $\mathrm{I}_{1}$ of every token.

The feed-forward layer then performs the remaining computations token-wise.
For each data token $h_i$, it computes $\Psi_{\varrho_r}(x,X_i)$ for all $r\in[\Mrho]$ using the exact ReLU representation of $\Psi_{\varrho_r}$ in \eqref{eq:Psi}, and writes $\Psi_{\mathcal{H}_{N}}(x,X_i):=(\Psi_{\varrho_1}(x,X_i),\ldots,\Psi_{\varrho_{M_\rho}}(x,X_i))$ into group $\mathrm{I}$.
It also evaluates $Q_\mu(X_i)$ and stores it in coordinate $\mathrm{II}_{1}$.
For each bandwidth token, it evaluates $Q_\partial(x)$ from the temporary copy of $x$ in $\mathrm{I}_{1}$ and stores it in $c_3$.
Similarly, on the auxiliary token it stores $J_\partial(x)$ in $c_3$.
Lemma~\ref{lem:gating} restricts these updates to the corresponding token types.

Finally, the temporary copy of $x$ in $\mathrm{I}_{1}$ is overwritten by $\Psi_{\varrho_1}(x,X_i)$ on data tokens and by zero on the other tokens.
Thus, after Block~1, we have
\begin{align*}
    &h_i^{(1)}
    =(x,X_i,Y_i',\Psi_{\mathcal{H}_{N}}(x,X_i),Q_\mu(X_i)e_{\Mrho,1},1,0,1),\\
    &b_r^{(1)}
    =(r,0,Q_\partial(x),0_{\Mrho},e_{\Mrho,r},0,0,1),\\
    &h_\emptyset^{(1)}
    =(0,0,J_\partial(x),0_{\Mrho},0_{\Mrho},0,1,1).
\end{align*}

\begin{proposition}\label{prop:FF1}
    The feed-forward layer in Block~1 can be implemented with a one-hidden-layer ReLU network with hidden width at most $(2k+4)\Mrho+d_\mu+d_\partial+d_j+3$.
\end{proposition}
\begin{proof}
    We construct the feed-forward layer by combining the ReLU units that compute the kernel profiles, the three scalar networks $Q_\mu,Q_\partial,J_\partial$, and the units that remove the temporary copy of $x$ from coordinate $\mathrm{I}_{1}$.
    All of these computations use the token produced by the attention layer of Block~1, so they can be carried out in parallel in a single feed-forward layer.

    We first compute the kernel profiles on the data tokens $h_{i}$.
    Recall from \eqref{eq:Psi} that, for each bandwidth $\rho$,
    \[
        \Psi_{\rho}(x,X_{i})
        =\sum_{j=1}^{k+2}a_{j}^{-}\relu\left(X_{i}-(1-\rho\vartheta_j)x\right)+a_{0}\relu(X_{i}-x)+\sum_{j=1}^{k+2}a_{j}^{+}\relu\left(X_{i}-(1-\rho\varphi_j)x-\rho\varphi_j\right).
    \]
    For $\rho=\varrho_r$, the corresponding ReLU units take their inputs from coordinates $c_1$ and $c_2$ and write their linear combination into coordinate $\mathrm{I}_{r}$.
    The left and right sums require $2k+4$ units for each $r\in[\Mrho]$.
    The central unit $\relu(c_2(h_{i})-c_1(h_{i}))$ is independent of the bandwidth and can therefore be shared across all $\Mrho$ outputs.
    Hence all values $\Psi_{\mathcal H_N}(x,X_i)$ can be computed using $(2k+4)\Mrho+1$ hidden units.
    These kernel units do not need an additional token-type gate.
    Indeed, on bandwidth token $b_r$ we have $c_1(b_r)=r\ge1$ and $c_2(b_r)=0$.
    Since $0<\varrho_m,\vartheta_j,\varphi_j\le1$, each of the three types of preactivations above is nonpositive.
    On the auxiliary token $h_{\emptyset}$, we have $c_1(h_{\emptyset})=c_2(h_{\emptyset})=0$, and the same conclusion holds.
    Thus all kernel ReLU outputs vanish on the non-data tokens.

    Next consider the scalar networks.
    Immediately after attention, we have $c_{2}(h_{i})=X_{i}$ on data tokens and $c_{2}(b_{r})=c_{2}(h_{\emptyset})=0$ on other tokens, while $\mathrm{I}_{1}(h_{i})=\mathrm{I}_{1}(b_{r})=\mathrm{I}_{1}(h_{\emptyset})=x$ on every token.
    We therefore evaluate $Q_\mu$ from coordinate $c_2$ and write its output to coordinate $\mathrm{II}_{1}$ on data tokens, evaluate $Q_\partial$ from coordinate $\mathrm{I}_{1}$ and write its output to coordinate $c_3$ on bandwidth tokens, and evaluate $J_\partial$ from coordinate $\mathrm{I}_{1}$ and write its output to coordinate $c_3$ on the auxiliary token.
    Lemma~\ref{lem:gating} restricts these three updates to the required token types without increasing their hidden widths.
    They therefore require $d_\mu+d_\partial+d_j$ additional hidden units.

    Finally, we remove the temporary copy of $x$ from coordinate $\mathrm{I}_{1}$.
    By Lemma~\ref{lem:overwrite}, this can be done with two additional hidden units.
    Summing the required hidden units gives $(2k+4)\Mrho+1+(d_\mu+d_\partial+d_j)+2$, which is the claimed bound.
\end{proof}

The construction used in the proof of Proposition~\ref{prop:FF1} also gives the required parameter bounds.
For the kernel-profile units, all entries of $W_1$ have magnitude at most one, while the entries of $W_2$ are among the fixed coefficients $a_j^{-},a_j^{+},a_0$.
The scalar networks $Q_\mu,Q_\partial,J_\partial$ have uniformly bounded weights $\mu_{\min}^{-1}\vee\|\mu_X'\|_\infty/\mu_{\min}^2\vee 2H_\mu \vee 160$ by Lemma~\ref{lem:density-boundary}, and restricting them to the required token types by Lemma~\ref{lem:gating} preserves a constant bound in Block~1.
The two units used to subtract $\mathrm{I}_1$ have weights in $\{-1,0,1\}$.
Hence the feed-forward weights in Block~1 are bounded by a constant independent of $N$.
For the attention head, we have
\[
    \|Q\|_\infty=\|K\|_\infty=0,
    \qquad
    \|V\|_\infty\le\frac{S\Mrho}{N}.
\]

\subsubsection{Block 2: Apply the Inverse-Density Weight to Each Response}

No information needs to be exchanged between tokens in this block.
We therefore set $Q_m=K_m=V_m=0$ for $m\in[M]$, so that the attention layer leaves every token unchanged through its residual connection.

After Block~1, coordinate $c_3$ of data token $h_i$ contains $Y_i'$, while coordinate $\mathrm{II}_{1}$ contains $Q_\mu(X_i)$.
We multiply these two quantities to approximate the density-corrected response $U_i'=Y_i'q_\mu(X_i)$.
Since $|Y_i'|\le B_Y$ and $|Q_\mu(X_i)|\le\mu_{\min}^{-1}$, we apply Lemma~\ref{lem:mult} with $B_1=B_Y$, $B_2=\mu_{\min}^{-1}$, and accuracy $\varepsilon_{\times,\mu}$ to obtain the multiplication network
\[
    \widetilde U_i
    :=\Phi_\times(Y_i',Q_\mu(X_i))
\]
with hidden width $2n_\mu$, where $n_\mu:=\lceil(2B_Y/(\mu_{\min}\varepsilon_{\times,\mu}))^{1/2}\rceil$.
The feed-forward layer replaces coordinate $c_3$ of each data token by $\widetilde U_i$, and coordinate $\mathrm{II}_{1}$ of each data token by $0$.
By Lemma~\ref{lem:overwrite}, replacing these coordinates requires four additional ReLU units.
Both updates are restricted to data tokens by Lemma~\ref{lem:gating}, so the bandwidth and auxiliary tokens are unchanged.
Consequently, the states after Block~2 are
\begin{align*}
    h_i^{(2)}
    &=(x,X_i,\widetilde U_i,\Psi_{\mathcal H_N}(x,X_i),0_{\Mrho},1,0,1),\\
    b_r^{(2)}
    &=(r,0,Q_\partial(x),0_{\Mrho},e_{\Mrho,r},0,0,1),\\
    h_\emptyset^{(2)}
    &=(0,0,J_\partial(x),0_{\Mrho},0_{\Mrho},0,1,1),
\end{align*}
and Block~2 has feed-forward width at most $2n_\mu+4$.

We also record a bound on the weights.
Before applying the token-type restriction, Lemma~\ref{lem:mult} gives
\[
    \|W_1\|_\infty
    \le
    B_Y^{-1}\vee\mu_{\min}\vee2,
    \qquad
    \|W_2\|_\infty
    \le
    \frac{B_Y}{\mu_{\min}}
\]
for the multiplication units, while the units used to subtract the old coordinate values have weights of magnitude at most one.
These bounds may depend on $N$ through $B_Y$.
The changes to $W_1$ introduced by the token-type restriction, and the resulting common parameter bound, are evaluated in Appendix~\ref{sec:calibration}.

Finally, using $\|Q_\mu-q_\mu\|_\infty\le\varepsilon_\mu$ and applying Lemmas~\ref{lem:mult} and~\ref{lem:density-boundary}, we obtain
\begin{align}
    \label{eq:U-error}
    &|\widetilde U_i-U_i'|
    \le|\Phi_\times(Y_i',Q_\mu(X_i))-Y_i'Q_\mu(X_i)|+|Y_i'||Q_\mu(X_i)-q_\mu(X_i)|
    \le\varepsilon_{\times,\mu}+B_Y\varepsilon_\mu
    =:E_U,\\
    \label{eq:U-bound}
    &|\widetilde U_i|
    \le
    \frac{B_Y}{\mu_{\min}}+\varepsilon_{\times,\mu}
    =:U_*.
\end{align}

\subsubsection{Block 3: Multiply by the Signed Kernel Profiles}

As in Block~2, this block does not require communication between different tokens.
We therefore again set $Q_m=K_m=V_m=0$ for $m\in[M]$ so that the attention layer leaves all token values unchanged.

After Block~2, coordinate $\mathrm{I}_{r}$ of data token $h_i$ contains $\Psi_{\varrho_r}(x,X_i)$, coordinate $c_3$ contains $\widetilde U_i$, and all coordinates in group $\mathrm{II}$ are zero.
For each $r\in[\Mrho]$, Lemma~\ref{lem:mult} gives a network
\[
    T_{i,r}
    :=\Phi_\times(\Psi_{\varrho_r}(x,X_i),\widetilde U_i),
\]
with input bounds $C_\star\varrho_r$ and $U_*$.
The profile bound $|\Psi_{\varrho_r}(x,X_i)|\le C_\star\varrho_r$ follows from Proposition~\ref{prop:kernel}, with $C_\star=|a_{0}|+\sum_{j=1}^{k+2}(|a_{j}^{-}|+|a_{j}^{+}|)$.
We use the accuracy
\[
    \varepsilon_{\times,K,r}:=\varrho_r^2\varepsilon_0/4 ,
\]
to account for the division by $\varrho_r^2$ in Block~4.
The network has width $2n_{K,r}$ with
\[
    n_{K,r}
    =\left\lceil\left(\frac{2C_\star\varrho_r U_*}
      {\varepsilon_{\times,K,r}}\right)^{1/2}\right\rceil
    =\left\lceil\left(\frac{8C_\star U_*}
      {\varrho_r\varepsilon_0}\right)^{1/2}\right\rceil .
\]
The output $T_{i,r}$ is written into coordinate $\mathrm{II}_{r}$ of data token $h_i$.
Lemma~\ref{lem:gating} restricts all these updates to data tokens.
Thus, writing $T_i:=(T_{i,1},\ldots,T_{i,\Mrho})$, the states after Block~3 are
\begin{align*}
    h_i^{(3)}
    &=(x,X_i,\widetilde U_i,\Psi_{\mathcal H_N}(x,X_i),T_i,1,0,1),\\
    b_r^{(3)}
    &=(r,0,Q_\partial(x),0_{\Mrho},e_{\Mrho,r},0,0,1),\\
    h_\emptyset^{(3)}
    &=(0,0,J_\partial(x),0_{\Mrho},0_{\Mrho},0,1,1).
\end{align*}

The bandwidth grid is geometric, $\varrho_r=\varrho_1a^{r-1}$ with $a>1$, so $\sum_{r=1}^{\Mrho}\varrho_r^{-1/2}\le\varrho_1^{-1/2}/(1-a^{-1/2})$ and the total feed-forward width in Block~3 is at most
\[
    2\sum_{r=1}^{\Mrho}n_{K,r}
    \le\frac{2}{1-a^{-1/2}}
      \left(\frac{8C_\star U_*}{\varrho_1\varepsilon_0}\right)^{1/2}
      +2\Mrho
    =O\!\left(N^{3/2}(\log eN)^{7/4}\right),
\]
using $\varrho_1\ge\rho_{\mathrm{floor}}=C_{\min}\log(eN)/N$, $\varepsilon_0=N^{-2}(\log eN)^{-4}$, $U_*=O((\log eN)^{1/2})$ and $\Mrho=O(\log N)$.

Before applying the token-type restriction, Lemma~\ref{lem:mult} gives, for each $r$,
\[
    \|W_1\|_\infty
    \le
    (C_\star\varrho_r)^{-1}\vee U_*^{-1}\vee2,
    \qquad
    \|W_2\|_\infty
    \le
    C_\star\varrho_r U_* .
\]
These bounds may depend on $N$ through $U_{*}$ and through $\varrho_1^{-1}=O(N/\log(eN))$ at the finest bandwidth.
The changes to $W_1$ introduced by the token-type restriction, and the resulting common parameter bound, are evaluated in Appendix~\ref{sec:calibration}.

We next bound the approximation error.
Using $|\Psi_{\varrho_r}(x,X_i)|\le C_\star\varrho_r$, \eqref{eq:U-error} and Lemma~\ref{lem:mult}, we have
\begin{align}
    \label{eq:kernel-product-error}
    &|T_{i,r}-\Psi_{\varrho_r}(x,X_i)U_i'|
    \le|T_{i,r}-\Psi_{\varrho_r}(x,X_i)\widetilde U_i|+|\Psi_{\varrho_r}(x,X_i)||\widetilde U_i-U_i'|
    \le\varepsilon_{\times,K,r}+C_\star\varrho_r E_U
    ,\\
    \label{eq:kernel-product-bound}
    &|T_{i,r}|
    \le C_\star\varrho_r U_*+\varepsilon_{\times,K,r}
    \le C_\star U_*+\varepsilon_0/4
    =:T_*.
\end{align}
Block~4 divides the aggregated products by $\varrho_r^2$, so the two terms of \eqref{eq:kernel-product-error} are amplified by $\varrho_r^{-2}$.
By the choice of $\varepsilon_{\times,K,r}$,
\[
    \varrho_r^{-2}\varepsilon_{\times,K,r}=\varepsilon_0/4
    \qquad\text{for every }r\in[\Mrho],
\]
while the second term contributes $C_\star\varrho_r^{-1}E_U$, which is largest at $r=1$.
Both appear in \eqref{eq:bar-error}.

\subsubsection{Block 4: Average over the Data Tokens for Each Bandwidth}

Block~4 is the first block that combines information across the $N$ data tokens.
After Block~3, coordinate $\mathrm{II}_{r}$ of data token $h_{i}$ contains $T_{i,r}$, which approximates $\Psi_{\varrho_{r}}(x,X_{i})U_{i}'$.
Recall that the target candidate based on the clipped responses is
\[
    \bar f_{r}'
    =\frac{1}{N\varrho_{r}^{2}}\sum_{i=1}^{N}\Psi_{\varrho_{r}}(x,X_{i})U_{i}'
    .
\]
Thus, for each $r\in[\Mrho]$, Block~4 first computes the average $\bar{T}_{r}:=N^{-1}\sum_{i=1}^{N}T_{i,r}$ in bandwidth token $b_{r}$ and then multiplies it by $\varrho_{r}^{-2}$.
The attention layer performs the averaging, and the feed-forward layer performs the bandwidth-dependent rescaling.

Let $\Gamma_{\mathrm{att}}=2(T_{*}+1)$ and $w_{\mathrm{band}}=e_{d_{e},c_{\mathrm{const}}}-e_{d_{e},c_{\mathrm d}}-e_{d_{e},c_{\emptyset}}$.
The linear form $w_{\mathrm{band}}^{\top}h$ equals one on a bandwidth token and zero on a data or auxiliary token.
For $\beta>0$ and each $m\in[\Mrho]$, use one attention head with
\begin{align*}
    Q_{m}
    &=\sqrt{\beta d_{e}}[e_{d_{e},c_1}e_{d_{e},\mathrm{II}_{m}}^{\top}+e_{d_{e},c_2}(e_{d_{e},c_{\mathrm{const}}}-e_{d_{e},\mathrm{II}_{m}}+\Gamma_{\mathrm{att}}e_{d_{e},c_{\mathrm d}})^{\top}],\\
    K_{m}
    &=\sqrt{\beta}[e_{d_{e},c_1}e_{d_{e},c_{\mathrm d}}^{\top}+e_{d_{e},c_2}(e_{d_{e},c_{\emptyset}}-e_{d_{e},c_{\mathrm d}})^{\top}],\\
    V_{m}
    &=C_{\beta}e_{d_{e},c_{2}}(e_{d_{e},\mathrm{II}_{m}}-\Mrho^{-1}w_{\mathrm{band}})^{\top}
    .
\end{align*}

To make the role of these matrices explicit, we compute their action on the three token types.
Using the token states after Block~3, we have
\begin{align*}
    &Q_{m}h_{i}^{(3)}
    =\sqrt{\beta d_{e}}[T_{i,m}e_{d_{e},c_1}+(1-T_{i,m}+\Gamma_{\mathrm{att}})e_{d_{e},c_2}],\qquad
    Q_{m}b_{r}^{(3)}
    =\sqrt{\beta d_{e}}[\delta_{r=m}e_{d_{e},c_1}+(1-\delta_{r=m})e_{d_{e},c_2}],\\
    &Q_{m}h_{\emptyset}^{(3)}
    =\sqrt{\beta d_{e}}e_{d_{e},c_2},\qquad
    K_{m}h_{i}^{(3)}
    =\sqrt{\beta}(e_{d_{e},c_1}-e_{d_{e},c_2}),
    \qquad
    K_{m}b_{r}^{(3)}
    =0,\qquad
    K_{m}h_{\emptyset}^{(3)}
    =\sqrt{\beta}e_{d_{e},c_2},\\
    &V_{m}h_{i}^{(3)}
    =C_{\beta}T_{i,m}e_{d_{e},c_{2}},
    \qquad
    V_{m}b_{r}^{(3)}
    =C_{\beta}(\delta_{r=m}-M_{\rho}^{-1})e_{d_{e},c_{2}},\qquad
    V_{m}h_{\emptyset}^{(3)}
    =0.
\end{align*}
Thus, the attention operation in this block changes only coordinate $c_{2}$.

\begin{proposition}[Attention approximation of the bandwidth-wise averages]\label{prop:ATT}
    Suppose $N\ge M_{\rho}+1$.
    Define $D^{+}:=Ne^{\beta}+M_{\rho}+1$, $D^{-}:=Ne^{-\beta}+M_{\rho}+e^{\beta}$, and $\eta_{\beta}:=D^{+}e^{-2\beta}/D^{-}$.
    Set $C_{\beta}=D^{+}/(Ne^{\beta})$ in $V_{m}$.
    For bandwidth tokens, we have
    \[
        \operatorname{Attn}_{\theta_{\mathrm{att}}}(H^{(3)})_{b_{r}}
        =b_{r}^{(3)}+z_{r}e_{d_{e},c_{2}},\qquad
        z_{r}
        =\bar{T}_{r}+\eta_{\beta}\sum_{m\ne r}\bar{T}_{m}
        .
    \]
    Thus $z_{r}$ equals the desired average $\bar{T}_{r}$ up to contributions from the other heads, whose magnitudes are controlled by $\eta_{\beta}$.
    Furthermore, the attention error satisfies
    \begin{equation}\label{eq:attention-average-error}
        e_{\mathrm{att},r}
        :=|z_{r}-\bar{T}_{r}|
        \le(\Mrho-1)\eta_{\beta}T_{*},
        \qquad
        \eta_{\beta}\le2Ne^{-2\beta}.
    \end{equation}
    For data and auxiliary tokens, we may write
    \[
        \operatorname{Attn}_{\theta_{\mathrm{att}}}(H^{(3)})_{h_{i}}
        =
        h_{i}^{(3)}+p_{i}e_{d_{e},c_{2}},\qquad
        \operatorname{Attn}_{\theta_{\mathrm{att}}}(H^{(3)})_{h_{\emptyset}}
        =
        h_{\emptyset}^{(3)}+p_{\emptyset}e_{d_{e},c_{2}},
    \]
    with $|p_{i}|\le2M_{\rho}Ne^{-3\beta}T_{\ast}$ and $|p_{\emptyset}|\le2M_{\rho}Ne^{-2\beta}T_{\ast}$.
\end{proposition}
\begin{proof}
    We first compute the attention scores.
    For two tokens $u,v$, write $s_{m}(u,v):=(Q_{m}u)^{\top}(K_{m}v)/\sqrt{d_{e}}$.
    Then the $m$-th score matrix $\mathbf{S}_{m}(H^{(3)})$ is determined by
    \begin{align*}
        s_{m}(b_{r}^{(3)},h_{i}^{(3)})
        &=\beta(2\delta_{r=m}-1),
        &s_{m}(b_{r}^{(3)},b_{s}^{(3)})
        &=0,
        &s_{m}(b_{r}^{(3)},h_{\emptyset}^{(3)})
        &=\beta(1-\delta_{r=m}),
        \\
        s_{m}(h_{i}^{(3)},h_{j}^{(3)})
        &=\beta(2T_{i,m}-1-\Gamma_{\mathrm{att}}),
        &s_{m}(h_{i}^{(3)},b_{s}^{(3)})
        &=0,
        &s_{m}(h_{i}^{(3)},h_{\emptyset}^{(3)})
        &=\beta(1-T_{i,m}+\Gamma_{\mathrm{att}}),
        \\
        s_{m}(h_{\emptyset}^{(3)},h_{j}^{(3)})
        &=-\beta,
        &s_{m}(h_{\emptyset}^{(3)},b_{s}^{(3)})
        &=0,
        &s_{m}(h_{\emptyset}^{(3)},h_{\emptyset}^{(3)})
        &=\beta.
    \end{align*}
    In particular, when the query is the bandwidth token $b_{r}^{(3)}$, head $m=r$ assigns score $\beta$ to every data token and score $0$ to all bandwidth tokens and the auxiliary token.
    For $m\ne r$, the same query assigns score $-\beta$ to every data token, score $0$ to the bandwidth tokens, and score $\beta$ to the auxiliary token.
    Hence, head $r$ collects the data-token values associated with bandwidth $\varrho_{r}$, whereas the contributions of the other heads are exponentially suppressed as $\beta$ increases.

    For the bandwidth-token query $b_{r}^{(3)}$, the softmax denominator of head $m=r$ is $D^{+}$, whereas that of any head $m\ne r$ is $D^{-}$.
    Moreover, since $\sum_{s=1}^{M_{\rho}}V_{m}b_{s}^{(3)}=0$, the bandwidth-token values cancel exactly in every head.
    The contribution of head $m$ to bandwidth token $b_{r}^{(3)}$ is therefore
    \begin{align*}
        &\sum_{i=1}^{N}[\mathbf{A}_{m}(H^{(3)})]_{N+r,i}V_{m}h_{i}^{(3)}
        +\sum_{s=1}^{\Mrho}[\mathbf{A}_{m}(H^{(3)})]_{N+r,N+s}V_{m}b_{s}^{(3)}
        +[\mathbf{A}_{m}(H^{(3)})]_{N+r,N+\Mrho+1}V_{m}h_{\emptyset}^{(3)}\\
        &=\frac{\sum_{i=1}^{N}\exp(\beta(2\delta_{r=m}-1))C_{\beta}T_{i,m}e_{d_{e},c_{2}}+\sum_{s=1}^{\Mrho}\exp(0)V_{m}b_{s}^{(3)}}{\delta_{r=m}D^{+}+(1-\delta_{r=m})D^{-}}
        \\
        &=
        \begin{cases}
            \bar{T}_{r}e_{d_{e},c_{2}},
            &m=r,
            \\
            \eta_{\beta}\bar{T}_{m}e_{d_{e},c_{2}},
            &m\ne r.
        \end{cases}
    \end{align*}
    Since coordinate $c_{2}$ of $b_{r}^{(3)}$ is zero before this attention layer, summing over all heads gives
    \[
        \operatorname{Attn}_{\theta_{\mathrm{att}}}(H^{(3)})_{b_{r}}
        =b_{r}^{(3)}+z_{r}e_{d_{e},c_{2}}
        .
    \]
    When $N\ge\Mrho+1$, we have $C_{\beta}\le2$ and $D^{-}\ge e^{\beta}$.
    Thus we have $\eta_{\beta}\le D^{+}e^{-3\beta}\le2Ne^{-2\beta}$.
    Since $|\bar{T}_{m}|\le T_{*}$, this proves \eqref{eq:attention-average-error}.

    It remains to show that the attention layer makes only a negligible update to the data and auxiliary tokens.
    Fix a data-token query $h_i^{(3)}$ and head $m$.
    The scores assigned to a data key and to the auxiliary key are $s_{\mathrm{data}}=\beta(2T_{i,m}-1-\Gamma_{\mathrm{att}})$ and $s_{\mathrm{aux}}=\beta(1-T_{i,m}+\Gamma_{\mathrm{att}})$, respectively.
    Hence we have
    \[
        s_{\mathrm{data}}-s_{\mathrm{aux}}
        =\beta(3T_{i,m}-2-2\Gamma_{\mathrm{att}})
        \le-3\beta,
    \]
    where we used $T_{i,m}\le T_{*}$ and $\Gamma_{\mathrm{att}}=2(T_{*}+1)$.
    Since the softmax denominator contains $e^{s_{\mathrm{aux}}}$, the attention weight of each data key is at most $e^{s_{\mathrm{data}}-s_{\mathrm{aux}}}\le e^{-3\beta}$.
    The bandwidth-token values again sum to zero.
    Thus, summing over $N$ data tokens, using $C_{\beta}\le2$ and $|T_{i,m}|\le T_{*}$, and then summing over the $\Mrho$ heads, gives $|p_{i}|\le2M_{\rho}Ne^{-3\beta}T_{\ast}$.
    For the auxiliary-token query, since the score difference between a data key and the auxiliary key is $-2\beta$, a similar argument gives $|p_{\emptyset}|\le2M_{\rho}Ne^{-2\beta}T_{\ast}$.
\end{proof}

We next multiply the average stored in bandwidth token $b_{r}$ by $\varrho_{r}^{-2}$.
By \eqref{eq:attention-average-error}, we have
\begin{equation}\label{eq:z-bound}
    |z_{r}|
    \le\left(1+(\Mrho-1)\eta_{\beta}\right)T_{*}
    =:C_{z}
    .
\end{equation}
Note that now the bandwidth tokens are $b_r=(r,z_{r},Q_\partial(x),0_{\Mrho},e_{\Mrho,r},0,0,1)$ after attention.
Hence \eqref{eq:gate} in Lemma~\ref{lem:binary-product} gives $\operatorname{Gate}_{C_{z}}(c_{2}(b_{r}),\mathrm{II}_{m}(b_{r}))=z_{r}\delta_{m=r}$ on $b_{r}$.
The feed-forward layer adds $\sum_{m=1}^{\Mrho}(\varrho_{m}^{-2}-1)\operatorname{Gate}_{C_{z}}(c_{2}(b_{r}),\mathrm{II}_{m}(b_{r}))=(\varrho_{r}^{-2}-1)z_{r}$ to coordinate $c_{2}$, and Lemma~\ref{lem:gating} restricts this update to the bandwidth tokens.
Therefore, on coordinate $c_{2}$ of $b_{r}$ the residual connection gives
\[
    z_{r}+(\varrho_{r}^{-2}-1)z_{r}
    =\varrho_{r}^{-2}z_{r}
    =:\check{f}_{r}
    .
\]
The attention layer adds $p_{\emptyset}$ to coordinate $c_{2}$ of the auxiliary token.
Two additional ReLU units subtract this value on the auxiliary token only, so that its $c_{2}$-coordinate is again zero after Block~4.
Thus the states after Block~4 are
\begin{align*}
    h_{i}^{(4)}
    &=(x,X_{i}+p_{i},\widetilde U_{i},\Psi_{\mathcal H_{N}}(x,X_{i}),T_{i},1,0,1),\\
    b_{r}^{(4)}
    &=(r,\check{f}_{r},Q_{\partial}(x),0_{\Mrho},e_{\Mrho,r},0,0,1),\\
    h_{\emptyset}^{(4)}
    &=(0,0,J_{\partial}(x),0_{\Mrho},0_{\Mrho},0,1,1).
\end{align*}
By Lemma~\ref{lem:binary-product}, the bandwidth-dependent rescaling uses width $2\Mrho+2$, and clearing the auxiliary coordinate uses two more units.
Thus the feed-forward width in Block~4 is at most $2\Mrho+4$.

We also record the size of the weights.
The two ReLU units $\relu(c_{2}(b_{r}))$ and $\relu(-c_{2}(b_{r}))$ in \eqref{eq:gate} are shared across the $\Mrho$ bandwidths.
After multiplication by $\varrho_{m}^{-2}-1$, the corresponding entries of $W_{2}$ are $\pm\sum_{m=1}^{\Mrho}(\varrho_{m}^{-2}-1)$.
Since the bandwidths form a geometric grid,
\[
    \sum_{m=1}^{\Mrho}\varrho_{m}^{-2}
    =\varrho_{1}^{-2}\sum_{m=0}^{\Mrho-1}a^{-2m}
    \le\frac{\varrho_{1}^{-2}}{1-a^{-2}}
    .
\]
Hence these entries of $W_{2}$ are bounded by $C\varrho_{1}^{-2}$, where $C$ depends only on the fixed grid ratio $a$.
The attention matrices satisfy
\[
    \|Q_{m}\|_{\infty}
    \le\sqrt{\beta d_{e}}\Gamma_{\mathrm{att}}
    =2\sqrt{\beta d_{e}}(T_{*}+1)
    ,\qquad
    \|K_{m}\|_{\infty}
    \le\sqrt{\beta}
    ,\qquad
    \|V_{m}\|_{\infty}
    \le C_{\beta}
    .
\]
\begin{proposition}[Accuracy of the candidate estimates after Block~4]\label{prop:err-est}
    For every prompt whose responses are clipped at $B_{Y}$ in the embedding, Blocks~1--4 satisfy
    \begin{equation}\label{eq:bar-error}
        \max_{r}|\check{f}_{r}-\bar f_{r}'|
        \le
        \frac{\varepsilon_{0}}{4}
        +\varrho_{1}^{-2}\max_{r}e_{\mathrm{att},r}
        +C_{\star}\varrho_{1}^{-1}E_{U}
        =:E_{\mathrm{bar}}.
    \end{equation}

    On $\mathcal{C}=\{\max_{i}|Y_{i}|\le B_{Y}\}$, the same bound holds with $\bar f_{r}$ in place of $\bar f_{r}'$.
\end{proposition}
\begin{proof}
    For each $r$, averaging \eqref{eq:kernel-product-error} over the data tokens gives
    \[
        |\bar{T}_{r}-\varrho_{r}^{2}\bar{f}_{r}'|
        =\left|\bar{T}_{r}-\frac{1}{N}\sum_{i=1}^{N}\Psi_{\varrho_{r}}(x,X_{i})U_{i}'\right|
        \le \varepsilon_{\times,K,r}+C_{\star}\varrho_{r}E_{U}
        .
    \]
    Combining this with $|z_{r}-\bar{T}_{r}|=e_{\mathrm{att},r}$ and $\check{f}_{r}=\varrho_{r}^{-2}z_{r}$ yields
    \begin{align*}
        |\check{f}_{r}-\bar{f}_{r}'|
        &=\varrho_{r}^{-2}|z_{r}-\varrho_{r}^{2}\bar{f}_{r}'|
        \le\varrho_{r}^{-2}(|z_{r}-\bar{T}_{r}|+|\bar{T}_{r}-\varrho_{r}^{2}\bar{f}_{r}'|)\\
        &\le\varrho_{r}^{-2}\varepsilon_{\times,K,r}+\varrho_{r}^{-2}e_{\mathrm{att},r}+C_{\star}\varrho_{r}^{-1}E_{U}.
    \end{align*}
    The first term equals $\varepsilon_{0}/4$ for every $r$ by the choice of $\varepsilon_{\times,K,r}$, and $\varrho_{r}\ge\varrho_{1}$ bounds the other two.
    Taking the maximum over $r$ proves \eqref{eq:bar-error}.
    On $\mathcal{C}$, since the clipping is inactive, we have $U_{i}'=Y_{i}q_{\mu}(X_{i})$ and therefore $\bar f_{r}'=\bar f_{r}$ for every $r$.
\end{proof}

\subsubsection{Block 5: Place Each Candidate in the Coordinate Indexed by Its Bandwidth}

After Block~4, bandwidth token $b_{r}^{(4)}$ stores $\check{f}_{r}$ in coordinate $c_{2}$ and the vector $e_{\Mrho,r}$ in group $\mathrm{II}$.
In Block~5, we replace this vector by $\check{f}_{r}e_{\Mrho,r}$, so that the $r$-th bandwidth token contributes $\check{f}_{r}$ only to the $r$-th coordinate of group $\mathrm{II}$.

No information needs to be exchanged between tokens in this block.
We therefore set $Q_m=K_m=V_m=0$ for $m\in[M]$, so the attention layer leaves every token unchanged through its residual connection.
For a bandwidth token, the current value of coordinate $\mathrm{II}_{m}$ is $\delta_{r=m}$.
Because the feed-forward layer has a residual connection, changing this entry to $\check{f}_{r}\delta_{r=m}$ amounts to adding $(\check{f}_{r}-1)\delta_{r=m}$ to it.
Lemma~\ref{lem:binary-product} computes this update exactly as
\[
    \operatorname{Gate}_{B_{\mathrm{bar}}+1}(c_{2}(b_{r})-1,\mathrm{II}_{m}(b_{r}))
    =(\check{f}_{r}-1)\delta_{r=m}
    ,
\]
where $B_{\mathrm{bar}}$ is the deterministic bound on $|\check{f}_{r}|$ chosen in Appendix~\ref{sec:calibration}.
Applying this update for all $m\in[\Mrho]$ therefore changes group $\mathrm{II}$ of bandwidth token $b_r$ from $e_{\Mrho,r}$ to $\check{f}_{r}e_{\Mrho,r}$.
Lemma~\ref{lem:gating} restricts these updates to the bandwidth tokens.

The data-token quantities used to construct the candidates are no longer needed after Block~4.
In the same feed-forward layer, we therefore set all working coordinates $(c_{1},c_{2},c_{3},\mathrm{I},\mathrm{II})$ of every data token to zero.
Thus the states after Block~5 are
\begin{align*}
    h_{i}^{(5)}
    &=(0,0,0,0_{\Mrho},0_{\Mrho},1,0,1),\\
    b_{r}^{(5)}
    &=(r,\check{f}_{r},Q_{\partial}(x),0_{\Mrho},\check{f}_{r}e_{\Mrho,r},0,0,1),\\
    h_{\emptyset}^{(5)}
    &=(0,0,J_{\partial}(x),0_{\Mrho},0_{\Mrho},0,1,1).
\end{align*}

The multiplication by the binary entries of $e_{\Mrho,r}$ uses width $2\Mrho+2$ by Lemma~\ref{lem:binary-product}.
By Lemma~\ref{lem:affine-update}, setting the $2\Mrho+3$ working coordinates of a data token to zero uses two ReLU units per coordinate, hence width $4\Mrho+6$.
Therefore the feed-forward width in Block~5 is at most $6\Mrho+8$.
Before the token-type restriction, the entries of $W_{1}$ used in the binary products have magnitude at most $B_{\mathrm{bar}}+1$, the corresponding entries of $W_{2}$ have magnitude at most one, and the units that set data-token coordinates to zero use only entries in $\{-1,0,1\}$.
The additional change to $W_{1}$ caused by Lemma~\ref{lem:gating} is accounted for in Appendix~\ref{sec:calibration}.

\subsubsection{Block 6: Broadcast All Candidates and Form the Lepski Comparison Margins}

Block~6 has two roles.
First, every bandwidth token $b_r$ must have access to all candidate values $\check{f}_{1},\ldots,\check{f}_{\Mrho}$ in order to compare $\check{f}_{r}$ with the candidates at finer bandwidths.
Second, for each valid pair $\ell<r$, the block must form the scaled Lepski comparison margin $|\check{f}_{r}-\check{f}_{\ell}|-Q_{\partial}(x)c_{r,\ell}$.

We first copy the complete candidate vector to every token.
Use one attention head with
\[
    Q
    =K=0,
    \qquad
    V
    =S\sum_{m=1}^{\Mrho}e_{d_{e},\mathrm{I}_{m}}e_{d_{e},\mathrm{II}_{m}}^{\top}.
\]
After Block~5, only bandwidth tokens have nonzero entries in group $\mathrm{II}$.
Thus we have $Vh_{i}^{(5)}=Vh_{\emptyset}^{(5)}=0$ while $Vb_{r}^{(5)}=S\check{f}_{r}e_{d_{e},\mathrm{I}_{r}}$.
Because $Q=K=0$, every attention weight equals $1/S$.
Hence the attention update is exactly $F:=(\check{f}_{1},\ldots,\check{f}_{\Mrho})$ in group $\mathrm{I}$ of every token.
In particular, immediately after attention, bandwidth token $b_r$ contains its own candidate $\check{f}_{r}$ in $c_{2}$ and all candidates $F_{\ell}=\check{f}_{\ell}$ in group $\mathrm{I}$.

We compute the comparison thresholds.
Define $a_{m}:=A\phi_{N}(\varrho_{m})$ so that $c_{r,\ell}=a_{r}+a_{\ell}$ holds.
Note that the bandwidth tokens are $b_{r}=(r,\check{f}_{r},Q_{\partial}(x),F,\check{f}_{r}e_{\Mrho,r},0,0,1)$ after the attention layer.
For bandwidth token $b_{r}$, the term $a_{\ell}Q_{\partial}(x)$ is an affine function of the coordinate $Q_{\partial}(x)$ because $\ell$ is fixed when we write the $\ell$-th comparison coordinate.
However, the term $a_{r}Q_{\partial}(x)$ is more complicated because the coefficient $a_r$ depends on the bandwidth-token index $r$.
We recover this coefficient from the integer stored in coordinate $c_{1}$.

For $m\in[\Mrho]$, define
\begin{equation}\label{eq:integer-gate}
    G_{m}(c_{3}(b_{r}),c_{1}(b_{r}))
    =\relu(Q_{\partial}(x)+r-m)-\relu(r-m)-\relu(Q_{\partial}(x)+r-m-1)+\relu(r-m-1).
\end{equation}
For integer $r\in[\Mrho]$ and $0\le Q_{\partial}(x)\le1$, a direct case distinction gives $ G_{m}(c_{3}(b_{r}),c_{1}(b_{r}))=Q_{\partial}(x)\delta_{r=m}$.
Therefore we have
\[
    \sum_{m=1}^{\Mrho}a_{m}G_{m}(c_{3}(b_{r}),c_{1}(b_{r}))
    =a_{r}Q_{\partial}(x).
\]

We also need to distinguish the valid comparisons $\ell<r$ from the unused pairs $\ell\ge r$.
For each $\ell\in[\Mrho-1]$, define
\begin{equation}\label{eq:mask}
    \mathrm{mask}_{\ell}(r)
    =\relu(r-\ell)-\relu(r-\ell-1)
    =\ind\{\ell<r\}.
\end{equation}
Let $C_{\mathrm{off}}:=2B_{\mathrm{bar}}+1$.
For each bandwidth token $b_r$ and each $\ell\in[\Mrho-1]$, overwrite coordinate $\mathrm{II}_{\ell}$ by
\begin{align}
    \label{eq:margin}
    \check{D}_{r,\ell}
    &:=|c_{2}(b_{r})-\mathrm{I}_{\ell}(b_{r})|-\sum_{m=1}^{\Mrho}a_{m}G_{m}(c_{3}(b_{r}),c_{1}(b_{r}))-a_{\ell}c_{3}(b_{r})-C_{\mathrm{off}}(1-\mathrm{mask}_{\ell}(c_{1}(b_{r})))\\
    \notag
    &=|\check{f}_{r}-\check{f}_{\ell}|-Q_{\partial}(x)c_{r,\ell}-C_{\mathrm{off}}(1-\ind\{\ell<r\}).
\end{align}
When $\ell<r$, we have $\mathrm{mask}_{\ell}(r)=1$, so
\[
    \check{D}_{r,\ell}
    =|\check{f}_{r}-\check{f}_{\ell}|-Q_{\partial}(x) c_{r,\ell}.
\]
When $\ell\ge r$, the comparison is not part of Lepski's rule.
In this case $\mathrm{mask}_{\ell}(r)=0$, and since $|\check{f}_{r}-\check{f}_{\ell}|\le2B_{\mathrm{bar}}$ and $Q_{\partial}(x) c_{r,\ell}\ge0$, we have
\[
    \check{D}_{r,\ell}
    \le2B_{\mathrm{bar}}-C_{\mathrm{off}}
    =-1.
\]
Thus unused comparisons are forced to be negative.
We set $\mathrm{II}_{\Mrho}$ to zero because no valid pair can have $\ell=\Mrho$, and we clear group $\mathrm{I}$ after the comparisons have been computed.
All quantities in \eqref{eq:margin} are functions of the token immediately after attention, so the feed-forward layer can use $F$ and clear group $\mathrm{I}$ in the same block.
Lemma~\ref{lem:gating} restricts the updates of group $\mathrm{II}$ to bandwidth tokens.

Thus the states after Block~6 are
\begin{align*}
    h_{i}^{(6)}
    &=(0,0,0,0_{\Mrho},0_{\Mrho},1,0,1),\\
    b_{r}^{(6)}
    &=(r,\check{f}_{r},Q_{\partial}(x),0_{\Mrho},(\check{D}_{r,1},\ldots,\check{D}_{r,\Mrho-1},0),0,0,1),\\
    h_{\emptyset}^{(6)}
    &=(0,0,J_{\partial}(x),0_{\Mrho},0_{\Mrho},0,1,1).
\end{align*}
Each absolute value in \eqref{eq:margin} uses two ReLU units, each $G_m$ uses four units shared across all $\ell$, and each $\mathrm{mask}_{\ell}$ uses two units.
The remaining additions, subtractions, coordinate overwrites, and the reset of group $\mathrm{I}$ are affine and are implemented using Lemma~\ref{lem:affine-update}.
Therefore a sufficient total feed-forward width is $12\Mrho+4$.

For the attention head, we have
\[
    \|Q\|_{\infty}
    =\|K\|_{\infty}=0,
    \qquad
    \|V\|_{\infty}
    =S.
\]
Before applying the token-type restriction, all entries of $W_{1}$ and $W_{2}$ needed in this block are bounded as
\[
    \|W_{1}\|_{\infty}
    \lesssim1+\Mrho+B_{\mathrm{bar}}+\max_{m}a_{m}
    ,\qquad
    \|W_{2}\|_{\infty}
    \lesssim1+B_{\mathrm{bar}}+\max_{m}a_{m}
    .
\]
The additional change to $W_1$ caused by Lemma~\ref{lem:gating} is accounted for in Appendix~\ref{sec:calibration}.

\subsubsection{Block 7: Approximate Lepski's Comparison Condition Indicators}

After Block~6, bandwidth token $b_r$ contains, for each $\ell<r$, the comparison margin $\check{D}_{r,\ell}=|\check{f}_{r}-\check{f}_{\ell}|-Q_{\partial}(x)c_{r,\ell}$.
Thus Lepski's comparison condition fails when $\check{D}_{r,\ell}>0$.
For $\ell\ge r$, the corresponding coordinate was set in Block~6 so that $\check{D}_{r,\ell}\le-1$; these pairs are not part of Lepski's rule.
Block~7 converts these margins into approximations of Lepski's comparison condition indicators.

We use $Q_m=K_m=V_m=0$ for $m\in[M]$.
For $\ell\in[\Mrho-1]$, define the piecewise-linear function
\begin{equation}\label{eq:ramp}
    \varphi_{\tau}(z)
    :=\tau^{-1}\{\relu(z)-\relu(z-\tau)\}
    =
    \begin{cases}
        0,&z\le0,\\
        z/\tau,&0<z<\tau,\\
        1,&z\ge\tau,
    \end{cases}
\end{equation}
and overwrite coordinate $\mathrm{II}_{\ell}$ of bandwidth token $b_r$ by
\[
    \widetilde{D}_{r,\ell}:=\varphi_{\tau}(\check{D}_{r,\ell}).
\]
Hence $\widetilde{D}_{r,\ell}$ is a continuous ReLU approximation of the indicator $\ind\{\check{D}_{r,\ell}>0\}$.
It agrees with this indicator whenever $\check{D}_{r,\ell}\notin(0,\tau)$.
In particular, when $\ell\ge r$, we have $\check{D}_{r,\ell}\le-1$ and thus $\widetilde{D}_{r,\ell}=0$.
Coordinate $\mathrm{II}_{\Mrho}$ remains zero.

The token states after Block~7 are therefore
\begin{align*}
    h_i^{(7)}
    &=(0,0,0,0_{\Mrho},0_{\Mrho},1,0,1),\\
    b_r^{(7)}
    &=(r,\check{f}_r,Q_{\partial}(x),0_{\Mrho},(\widetilde{D}_{r,1},\ldots,\widetilde{D}_{r,\Mrho-1},0),0,0,1),\\
    h_{\emptyset}^{(7)}
    &=(0,0,J_{\partial}(x),0_{\Mrho},0_{\Mrho},0,1,1).
\end{align*}
For each $\ell$, two ReLU units compute $\varphi_\tau(\check{D}_{r,\ell})$ and two additional units subtract the old value $\check{D}_{r,\ell}$ from coordinate $\mathrm{II}_{\ell}$.
Lemma~\ref{lem:gating} restricts these overwrites to bandwidth tokens, giving feed-forward width $4(\Mrho-1)$.
Before this token-type restriction, the entries of $W_1$ are bounded by $1\vee\tau$, while those of $W_2$ are bounded by $1\vee\tau^{-1}$.
The additional change to $W_1$ from Lemma~\ref{lem:gating} is handled in Appendix~\ref{sec:calibration}.

The only approximation introduced in this block occurs when a comparison margin $\check{D}_{r,\ell}$ lies in $(0,\tau)$.
Section~\ref{sec:selection-proof} controls the probability of this event and shows that, away from such near-threshold comparisons, Block~7 reproduces the exact Lepski accept/reject decisions.

\subsubsection{Block 8: Assign a Score to Each Bandwidth}

Block~8 converts the collection of comparison indicators for bandwidth $\varrho_r$ into a single scalar score.
If the quantities $\widetilde{D}_{r,\ell}$ were exact indicators $\ind\{\check{D}_{r,\ell}>0\}$, bandwidth $r$ would be accepted by Lepski's rule when $\sum_{\ell<r}\widetilde{D}_{r,\ell}=0$.
This motivates defining, on each bandwidth token,
\[
    \widetilde v_r
    :=\sum_{\ell=1}^{\Mrho-1}\widetilde{D}_{r,\ell}
    =\sum_{\ell<r}\widetilde{D}_{r,\ell},
    \qquad
    \chi_r
    :=r-(\Mrho+1)\widetilde v_r.
\]
In the definition of $\chi_r$, the first term $r$ records the bandwidth order, while the second term penalizes detected violations.
If the comparison quantities $\widetilde{D}_{r,\ell}$ are exact indicators and at least one $\widetilde{D}_{r,\ell}$ is nonzero, then $\widetilde v_r\ge1$, and consequently, $\chi_r\le r-(M_\rho+1)\le-1$.

Again we use $Q_m=K_m=V_m=0$ for $m\in[M]$.
The feed-forward layer overwrites coordinate $c_1$ of bandwidth token $b_r$ by $\chi_r$, and clears its coordinate $c_3$ and group $\mathrm{II}$.
The value $Q_\partial(x)$ in coordinate $c_3$ is no longer needed, whereas the value $J_\partial(x)$ stored in the auxiliary token must be kept for Block~10.
Thus the tokens after Block~8 are
\begin{align*}
    h_i^{(8)}
    &=(0,0,0,0_{\Mrho},0_{\Mrho},1,0,1),\\
    b_r^{(8)}
    &=(\chi_r,\check{f}_r,0,0_{\Mrho},0_{\Mrho},0,0,1),\\
    h_\emptyset^{(8)}
    &=(0,0,J_\partial(x),0_{\Mrho},0_{\Mrho},0,1,1).
\end{align*}
All updates in this block are affine functions of the current bandwidth token.
Using Lemma~\ref{lem:affine-update} and restricting the updates to bandwidth tokens gives feed-forward width at most $2\Mrho+4$.
Before the token-type restriction, the feed-forward weights are bounded as
\[
    \|W_{1}\|_{\infty}\lesssim M_{\rho}+1,
    \qquad
    \|W_{2}\|_{\infty}\le1
    .
\]
The corresponding increase from Lemma~\ref{lem:gating} is accounted for in Appendix~\ref{sec:calibration}.

Since $0\le\widetilde v_r\le\Mrho-1$, every score satisfies $-\Mrho^2\le\chi_r\le\Mrho$.

\subsubsection{Block 9: Select the Candidate by Softmax Attention}

After Block~8, each bandwidth token contains exactly the two quantities needed for selection: its score $\chi_r$ in coordinate $c_1$ and its candidate value $\check{f}_r$ in coordinate $c_2$.
Block~9 uses one softmax-attention head to place an approximation of the candidate with the largest score into the auxiliary token.

For $\gamma,C_{\mathrm{mask}}>0$, we use
\[
    Q
    =\sqrt{d_e}e_{d_e,c_1}e_{d_e,c_\emptyset}^{\top},\qquad
    K
    =e_{d_e,c_1}\left(\gamma e_{d_e,c_1}-C_{\mathrm{mask}}e_{d_e,c_{\mathrm d}}-C_{\mathrm{mask}}e_{d_e,c_\emptyset}\right)^{\top},\qquad
    V
    =e_{d_e,c_2}e_{d_e,c_2}^{\top}.
\]
Then we have
\begin{align*}
    Qh_{i}^{(8)}
    &=0,
    &Qb_{r}^{(8)}
    &=0,
    &Qh_{\emptyset}^{(8)}
    &=\sqrt{d_e}e_{d_e,c_1},\\
    Kh_{i}^{(8)}
    &=-C_{\mathrm{mask}}e_{d_e,c_1},
    &Kb_{r}^{(8)}
    &=\gamma\chi_r e_{d_e,c_1},
    &Kh_{\emptyset}^{(8)}
    &=-C_{\mathrm{mask}}e_{d_e,c_1},\\
    Vh_{i}^{(8)}
    &=0,
    &Vb_{r}^{(8)}
    &=\check{f}_r e_{d_e,c_2},
    &Vh_{\emptyset}^{(8)}
    &=0.
\end{align*}
The corresponding pre-softmax attention scores $s(u,v)=(Qu)^\top(Kv)/\sqrt{d_e}$ are
\begin{align*}
    s(h_{i}^{(8)},h_{j}^{(8)})
    &=0,
    &s(h_{i}^{(8)},b_{s}^{(8)})
    &=0,
    &s(h_{i}^{(8)},h_{\emptyset}^{(8)})
    &=0,
    \\
    s(b_{r}^{(8)},h_{i}^{(8)})
    &=0,
    &s(b_{r}^{(8)},b_{s}^{(8)})
    &=0,
    &s(b_{r}^{(8)},h_{\emptyset}^{(8)})
    &=0,
    \\
    s(h_{\emptyset}^{(8)},h_{j}^{(8)})
    &=-C_{\mathrm{mask}},
    &s(h_{\emptyset}^{(8)},b_{s}^{(8)})
    &=\gamma\chi_s,
    &s(h_{\emptyset}^{(8)},h_{\emptyset}^{(8)})
    &=-C_{\mathrm{mask}}.
\end{align*}
Consequently, the attention layer writes
\begin{equation}\label{eq:soft-selection}
    z_{\mathrm{sel}}
    =\frac{\sum_{r=1}^{\Mrho}e^{\gamma\chi_r}\check{f}_r}
    {\sum_{r=1}^{\Mrho}e^{\gamma\chi_r}+(N+1)e^{-C_{\mathrm{mask}}}}
\end{equation}
into coordinate $c_2$ of the auxiliary token.
Thus the bandwidth candidates are weighted according to their scores, while the $N+1$ non-bandwidth tokens receive the fixed small weight $e^{-C_{\mathrm{mask}}}$ and contribute zero to the numerator.
Note that the attention matrices do not use coordinate $c_3$; hence the stored value $J_\partial(x)$ is preserved.
Since the attention weights are nonnegative and sum to at most one over the bandwidth tokens, we have
\begin{equation}\label{eq:z_sel-bound}
    |z_{\mathrm{sel}}|
    \le B_{\mathrm{bar}}
    .
\end{equation}

For every data or bandwidth token, the attention layer adds $S^{-1}\sum_r\check{f}_r$ to coordinate $c_2$.
These values are irrelevant for the final prediction.
The feed-forward layer therefore sets coordinates $c_1$ and $c_2$ to zero on all data tokens and bandwidth tokens, using Lemma~\ref{lem:gating} with indicator $1-\tau_\emptyset$.
$4$ ReLU units suffice for these two subtractions.
The states after Block~9 are
\begin{align*}
    h_i^{(9)}
    &=(0,0,0,0_{\Mrho},0_{\Mrho},1,0,1),\\
    b_r^{(9)}
    &=(0,0,0,0_{\Mrho},0_{\Mrho},0,0,1),\\
    h_\emptyset^{(9)}
    &=(0,z_{\mathrm{sel}},J_\partial(x),0_{\Mrho},0_{\Mrho},0,1,1).
\end{align*}
The attention matrices satisfy
\[
    \|Q\|_\infty=\sqrt{d_e},
    \qquad
    \|K\|_\infty\le\gamma\vee C_{\mathrm{mask}},
    \qquad
    \|V\|_\infty=1.
\]
The feed-forward weights are bounded by $1$ before the token-type restriction; the modification from Lemma~\ref{lem:gating} is again included in Appendix~\ref{sec:calibration}.

We next quantify the softmax approximation.
Suppose that $r^*$ uniquely maximizes $\chi_r$, and define
\[
    \Delta_*
    :=\chi_{r^*}-\max_{r\ne r^*}\chi_r
    >0.
\]
The denominator in \eqref{eq:soft-selection} is bounded below by $e^{\gamma\chi_{r^{*}}}$ since the bandwidth token $r^{*}$ is included in the sum.
Thus, subtracting $\check{f}_{r^{*}}$ from \eqref{eq:soft-selection} gives
\begin{align}
    \notag
    |z_{\mathrm{sel}}-\check{f}_{r^{*}}|
    &=\left|\frac{\sum_{r\ne r^{*}}e^{\gamma\chi_{r}}\left(\check{f}_{r}-\check{f}_{r^{*}}\right)-(N+1)e^{-C_{\mathrm{mask}}}\check{f}_{r^{*}}}{\sum_{r=1}^{\Mrho}e^{\gamma\chi_{r}}+(N+1)e^{-C_{\mathrm{mask}}}}\right|\\
    \notag
    &\le e^{-\gamma\chi_{r^{*}}}\left(\left|\sum_{r\ne r^{*}}e^{\gamma\chi_{r}}\left(\check{f}_{r}-\check{f}_{r^{*}}\right)\right|+(N+1)e^{-C_{\mathrm{mask}}}|\check{f}_{r^{*}}|\right)\\
    \notag
    &\le2B_{\mathrm{bar}}\sum_{r\ne r^{*}}e^{\gamma\left(\chi_{r}-\chi_{r^{*}}\right)}+e^{-\gamma\chi_{r^{*}}}(N+1)e^{-C_{\mathrm{mask}}}B_{\mathrm{bar}}\\
    \label{eq:soft-error}
    &\le2B_{\mathrm{bar}}(\Mrho-1)e^{-\gamma\Delta_{*}}+B_{\mathrm{bar}}(N+1)e^{-C_{\mathrm{mask}}-\gamma\chi_{r^{*}}}
\end{align}
The first term is the contribution of the nonmaximizing bandwidth tokens and decays with the score gap $\Delta_{*}$, whereas the second term is the contribution of the masked data and auxiliary tokens.

When Block~7 reproduces the exact comparison indicators, the score construction in Block~8 shows that $r^*$ is the Lepski-selected index and $\Delta_*\ge1$.
Thus increasing $\gamma$ makes the attention concentrate on the selected bandwidth, while increasing $C_{\mathrm{mask}}$ suppresses the data and auxiliary tokens.

\subsubsection{Block 10: Remove the Common Factor and Read the Output}

The reference values approximated by the candidates in Blocks~4--9 are $q_\partial(x)\hat{f}_r(x)$.
Thus, ideally, the selected value before this block approximates $q_{\partial}(x)\hat{f}_{\hat r}(x)$, rather than $\hat{f}_{\hat r}(x)$ itself.
Block 10 removes this factor by multiplying the selected value by $J_{\partial}(x)\approx q_{\partial}(x)^{-1}$.

Use $Q_m=K_m=V_m=0$ for $m\in[M]$.
Recall $h_\emptyset^{(9)}=(0,z_{\mathrm{sel}},J_\partial(x),0_{\Mrho},0_{\Mrho},0,1,1)$, where $J_\partial(x)\in[1,2]$ approximates $q_\partial(x)^{-1}$.
Apply Lemma~\ref{lem:mult} with input bounds $B_{\mathrm{bar}}$ and $2$, using accuracy $\varepsilon_{\times,o}$ to compute
\[
    z_o:=\Phi_\times(z_{\mathrm{sel}},J_\partial(x))
    ,\qquad
    |z_o|
    \le2B_{\mathrm{bar}}+\varepsilon_{\times,o}
    .
\]
The feed-forward layer writes $z_o$ into coordinate $c_1$ of the auxiliary token and clears coordinates $c_2$ and $c_3$.
Lemma~\ref{lem:gating} restricts both updates to the auxiliary token.
Thus we obtain
\begin{align*}
    h_i^{(10)}
    &=(0,0,0,0_{\Mrho},0_{\Mrho},1,0,1),\\
    b_r^{(10)}
    &=(0,0,0,0_{\Mrho},0_{\Mrho},0,0,1),\\
    h_\emptyset^{(10)}
    &=(z_o,0,0,0_{\Mrho},0_{\Mrho},0,1,1).
\end{align*}
The required feed-forward width, including the units that subtract the old values of coordinates $c_2$ and $c_3$, is at most $2\lceil(4B_{\mathrm{bar}}/\varepsilon_{\times,o})^{1/2}\rceil+4$.
Before the token-type restriction, Lemma~\ref{lem:mult} gives $\|W_1\|_\infty\le B_{\mathrm{bar}}^{-1}\vee2$ and $\|W_2\|_\infty\le2B_{\mathrm{bar}}\vee1$; the additional change to $W_1$ is included in Appendix~\ref{sec:calibration}.

The fixed read map in \eqref{eq:read} now returns
\begin{equation}\label{eq:tf-output}
    \widetilde{f}_{\mathrm{TF}}(Z)
    =\Read_{B_f}(H^{(10)})
    =\Clip_{B_f}(z_o).
\end{equation}
By Lemma~\ref{lem:mult}, $|z_o-z_{\mathrm{sel}}J_\partial(x)|\le\varepsilon_{\times,o}$.
By $|J_\partial(x)-q_\partial(x)^{-1}|\le\varepsilon_j$ and \eqref{eq:z_sel-bound}, we obtain
\begin{equation}\label{eq:output-error}
    |z_o-q_\partial(x)^{-1}z_{\mathrm{sel}}|
    \le\varepsilon_{\times,o}+B_{\mathrm{bar}}\varepsilon_j.
\end{equation}

Finally, since $q_\partial(x)^{-1}\le2$, removing the common factor enlarges the candidate-computation and soft-selection errors accumulated before this block by at most a factor of two.
The next subsection chooses all approximation accuracies so that these errors, together with \eqref{eq:output-error}, are negligible relative to the statistical risk of the reference Lepski estimator.

\subsection{Approximation Accuracies, Bounds on Token Coordinates, and Network Size}\label{sec:calibration}

We now choose the approximation accuracies used in Appendix~\ref{sec:ten-blocks} and verify that the resulting computations are implemented by ten blocks of the form in Definition~\ref{def:tf}.
Throughout this subsection, we use the fixed quantities specified in Appendix~\ref{sec:density-boundary-factor}.
In particular,
\[
    \varrho_1
    \asymp\frac{\log(eN)}{N}
    ,\qquad
    \Mrho
    =O(\log(eN))
    ,\qquad
    B_Y
    =B_f+\sigma_\xi\sqrt{6\log(eN)}
    \asymp\sqrt{\log(eN)}
    .
\]
Here, we used the fixed assumption $\sigma_\xi>0$ to obtain $B_Y\asymp\sqrt{\log(eN)}$.
All bounds below hold for every prompt after the responses have been clipped in the embedding, and they do not require a probabilistic restriction on the design points.

\paragraph{Choice of approximation accuracies.}
Recall from \eqref{eq:bar-error} that
\[
    E_{\mathrm{bar}}
    =\frac{\varepsilon_0}{4}+\varrho_1^{-2}\max_r e_{\mathrm{att},r}+C_\star\varrho_1^{-1}E_U
    .
\]
We choose the accuracies so that each of these three terms is at most $\varepsilon_0/4$.
Set
\begin{equation}\label{eq:calibration-eps}
    \begin{aligned}
        \varepsilon_0&=N^{-2}(\log(eN))^{-4},&
        \tau&=\varepsilon_0,&
        \delta&=3\varepsilon_0,\\
        u_{\mathrm{tol}}&=\frac{\varrho_1\varepsilon_0}{4C_\star},&
        \varepsilon_\mu&=\frac{u_{\mathrm{tol}}}{2(1\vee B_Y)},&
        \varepsilon_{\times,\mu}&=\frac{u_{\mathrm{tol}}}{2},\\
        {\varepsilon_{\times,K,r}}&{=\frac{\varrho_r^2\varepsilon_0}{4}},&
        c_{\max}&=\max_{r,\ell\in[\Mrho]}c_{r,\ell},&
        \varepsilon_\partial&=\frac{\varepsilon_0}{4(1+c_{\max})},\\
        B_{\mathrm{bar}}&=1+\frac{C_\star B_Y}{\mu_{\min}\varrho_1},&
        \varepsilon_j&=\frac{\varepsilon_0}{4B_{\mathrm{bar}}},& 
        \varepsilon_{\times,o}&=\frac{\varepsilon_0}{4},\\
        \beta&=4\log(eN),&\gamma&=4\log(eN),&C_{\mathrm{mask}}&=4\log(eN).
    \end{aligned}
\end{equation}
Here $\tau$ is the interval length in \eqref{eq:ramp}, and $\delta$ will be used in Appendix~\ref{sec:selection-proof}.
Since $\lambda_N(\rho)^2\le D\log(eN)$ and $N\rho\ge C_{\min}\log(eN)$ on the grid $\mathcal{H}_{N}$, we have
\[
    \phi_N(\rho)
    =(N\rho)^{-1/2}\lambda_N(\rho)
    \le\sqrt{D/C_{\min}}
    ,\qquad
    c_{\max}
    =\max_{r,\ell\in[\Mrho]}A\{\phi_N(\varrho_r)+\phi_N(\varrho_{\ell})\}
    \le2A\sqrt{D/C_{\min}}.
\]
We increase $N_0$ when necessary so that all approximation accuracies in \eqref{eq:calibration-eps} and $u_{\mathrm{tol}}$ are at most one.

\begin{lemma}[Candidate error and bounds on token coordinates]\label{lem:eps-est}
For every $N\ge N_0$, the construction satisfies
\[
    \max_r e_{\mathrm{att},r}\le\frac{\varrho_1^2\varepsilon_0}{4},
    \qquad E_{\mathrm{bar}}\le\frac{3\varepsilon_0}{4},
    \qquad \max_r|\check{f}_r|\le B_{\mathrm{bar}}.
\]
There is a constant $C_R$, depending only on the fixed quantities in Appendix~\ref{sec:density-boundary-factor}, such that choosing
\begin{equation}\label{eq:calibration}
    R_{\mathrm{act}}=C_R\left(1+\Mrho^2+\frac{1+B_Y}{\varrho_1}\right)
\end{equation}
leaves the output of every block unchanged by its final coordinatewise clipping.
This choice satisfies $R_{\mathrm{act}}\ge\max\{1,B_Y,\Mrho\}$ and $R_{\mathrm{act}}=O(N)$.
\end{lemma}
\begin{proof}
    By \eqref{eq:U-error} and \eqref{eq:calibration-eps}, we have
    \[
        E_U=\varepsilon_{\times,\mu}+B_Y\varepsilon_\mu
        \le\frac{u_{\mathrm{tol}}}{2}+\frac{u_{\mathrm{tol}}}{2}
        =u_{\mathrm{tol}}.
    \]
    Since \eqref{eq:U-bound} and \eqref{eq:kernel-product-bound} imply $U_*=O(1+B_Y)$ and $T_*=O(1+B_Y)$, the attention bound \eqref{eq:attention-average-error} gives
    \[
        \max_r e_{\mathrm{att},r}
        \le2\Mrho Ne^{-2\beta}T_{*}
        =2\Mrho N(eN)^{-8}T_*
        =O(N^{-7}(\log(eN))^{3/2}).
    \]
    Since $\varrho_1^2\varepsilon_0\asymp N^{-4}(\log(eN))^{-2}$, this is at most $\varrho_1^2\varepsilon_0/4$ for sufficiently large $N$.
    Substitution into \eqref{eq:bar-error} yields
    \[
        E_{\mathrm{bar}}
        {=\frac{\varepsilon_0}{4}+\varrho_{1}^{-2}\max_{r}e_{\mathrm{att},r}+C_{\star}\varrho_{1}^{-1}E_{U}}
        \le\frac{\varepsilon_0}{4}+\frac{\varepsilon_0}{4}+C_\star\varrho_1^{-1}u_{\mathrm{tol}}
        =\frac{3\varepsilon_0}{4}.
    \]
    Recall from Proposition~\ref{prop:kernel} that $|\Psi_{\varrho_r}(x,X_i)|\le C_\star\varrho_r$.
    Combining this with \eqref{eq:bar-candidates} gives
    \[
        |\bar f_r'|
        \le\frac{1}{N\varrho_r^2}\sum_{i=1}^N C_\star\varrho_r|U_i'|
        \le\frac{C_\star B_Y}{\mu_{\min}\varrho_r}
        \le B_{\mathrm{bar}}-1.
    \]
    Thus we have
    \[
        \max_{r}|\check{f}_r|
        \le\max_{r}|\bar f_r'|+E_{\mathrm{bar}}
        \le B_{\mathrm{bar}}
        .
    \]

    To check clipping, we first evaluate the token updates $H^{(\ell)}\mapsto H^{(\ell+1)}$ in Appendix~\ref{sec:ten-blocks} with their stated restrictions.
    The embedding $H^{(0)}=\Emb_{d_e}(Z)$ is bounded as
    \[
        \|H^{(0)}\|_{\infty}
        \le\max\{1,B_Y,\Mrho\}
        .
    \]
    In Blocks~1--3, the new coordinates contain $\Psi_{\varrho_r}$, $Q_\mu$, $Q_\partial$, $J_\partial$, $\widetilde U_i$, and $T_{i,r}$.
    Their magnitudes are bounded by $C_\star$, $\mu_{\min}^{-1}$, $1$, $2$, $U_*$, $T_*$, respectively.
    Thus we have
    \[
        \max_{\ell=1,2,3}\|H^{(\ell)}\|_{\infty}
        \le\max\{B_Y,\Mrho,C_\star,\mu_{\min}^{-1},2,U_*,T_*\}
        .
    \]
    In Block~4, Proposition~\ref{prop:ATT} gives $|p_i|\le1$ for large $N$.
    Hence we have
    \[
        \|H^{(4)}\|_{\infty}
        \le\max\left\{\Mrho,C_\star,2,U_*,T_*,\max_{r}|\check{f}_r|\right\}
        \le\max\{\Mrho,C_\star,2,U_*,T_*,B_{\mathrm{bar}}\}
        .
    \]
    Blocks~5--6 compute $\check D_{r,\ell}$.
    Since $Q_\partial(x)\in[1/2,1]$ and $C_{\mathrm{off}}=2B_{\mathrm{bar}}+1$, we have
    \[
        |\check D_{r,\ell}|
        \le2B_{\mathrm{bar}}+c_{\max}+C_{\mathrm{off}}
        =4B_{\mathrm{bar}}+c_{\max}+1
        ,
    \]
    and consequently,
    \[
        \max_{\ell=5,6}\|H^{(\ell)}\|_{\infty}
        \le\max\left\{\Mrho,2,B_{\mathrm{bar}},\max_{r,\ell}|\check D_{r,\ell}|\right\}
        \le\max\{\Mrho,2,4B_{\mathrm{bar}}+c_{\max}+1\}
        .
    \]
    Block~7 replaces $\check D_{r,\ell}$ by values in $[0,1]$.
    The scores $\chi_r$ in Block~8 satisfy $-\Mrho^2\le\chi_r\le\Mrho$.
    In Block~9, we have $|z_{\mathrm{sel}}|\le B_{\mathrm{bar}}$ by \eqref{eq:z_sel-bound}.
    Finally, Block~10 gives $|z_o|\le2B_{\mathrm{bar}}+\varepsilon_{\times,o}$.
    Therefore we have
    \[
        \max_{\ell=7,8,9,10}\|H^{(\ell)}\|_{\infty}
        \le\max\{2,\Mrho^2,2B_{\mathrm{bar}}+\varepsilon_{\times,o}\}
        .
    \]
    Consequently, a sufficiently large fixed $C_R$ gives
    \begin{align*}
        \max_{\ell=0,\ldots,10}\|H^{(\ell)}\|_{\infty}
        &\le\max\{C_\star,\mu_{\min}^{-1},2,\Mrho^2,B_Y,U_*,T_*,4B_{\mathrm{bar}}+c_{\max}+1,2B_{\mathrm{bar}}+\varepsilon_{\times,o}\}\\
        &\le C_R\left(1+\Mrho^2+\frac{1+B_Y}{\varrho_1}\right)
        =R_{\mathrm{act}}
        .
    \end{align*}

    In Block~4, Proposition~\ref{prop:ATT} gives $|p_{\emptyset}|\le1$ for sufficiently large $N$.
    Thus all outputs of the attention layers in Blocks 1--10 are bounded by $R_{\mathrm{act}}$.
    Therefore, in each block, $R_{\mathrm{act}}$ gives a finite bound on every input to a ReLU unit before applying Lemma~\ref{lem:gating}.
    Choose the constants in that lemma accordingly.
    Induction over the ten blocks then verifies that the actual updates equal those just computed and that their final clipping is inactive.
    Clipping is applied to the token coordinates, not to the hidden ReLU outputs or the attention scores, so these latter quantities need not be bounded by $R_{\mathrm{act}}$.

    Finally, we have $R_{\mathrm{act}}=O((\log(eN))^2+N(\log(eN))^{-1/2})=O(N)$.
\end{proof}

\paragraph{Feed-forward widths.}

\begin{table}[tbp]
    \centering
    \caption{Attention operation and sufficient feed-forward widths in each block.
    Here ``Identity'' attention means that all value matrices are zero, so the attention layer leaves the tokens unchanged through its residual connection.
    We write $d_\times(B_1,B_2,\varepsilon)=2\lceil(2B_1B_2/\varepsilon)^{1/2}\rceil$.}
    \label{tab:ff-width}
    \begin{tabular}{@{}c l l@{}}
        \toprule
        Block & Attention operation & Feed-forward width upper bound \\
        \midrule
        1 & Copy $x$ to every token & $(2k+4)\Mrho+d_\mu+d_\partial+d_j+3$ \\
        2 & Identity & $d_\times(B_Y,\mu_{\min}^{-1},\varepsilon_{\times,\mu})+4$ \\
        3 & Identity & $\sum_{r=1}^{\Mrho}d_\times(C_\star\varrho_r,U_*,\varepsilon_{\times,K,r})$ \\
        4 & Average over data tokens & $2\Mrho+4$ \\
        5 & Identity & $6\Mrho+8$ \\
        6 & Copy $F$ to every token & $12\Mrho+4$ \\
        7 & Identity & $4(\Mrho-1)$ \\
        8 & Identity & $2\Mrho+4$ \\
        9 & Select by softmax & $4$ \\
        10 & Identity & $d_\times(B_{\mathrm{bar}},2,\varepsilon_{\times,o})+4$ \\
        \bottomrule
    \end{tabular}
\end{table}

Table~\ref{tab:ff-width} summarizes the sufficient widths computed in Appendix~\ref{sec:ten-blocks}.
For the scalar networks and the multiplication networks, \eqref{eq:calibration-eps} gives
\begin{align*}
    u_{\mathrm{tol}}&\asymp N^{-3}(\log(eN))^{-3},&
    \varepsilon_\mu&\asymp N^{-3}(\log(eN))^{-7/2},&
    \varepsilon_j&\asymp N^{-3}(\log(eN))^{-7/2},\\
    {\varrho_1\varepsilon_0}&{\asymp N^{-3}(\log(eN))^{-3}},&
    \varepsilon_\partial&\asymp N^{-2}(\log(eN))^{-4},&
    \varepsilon_{\times,o}&\asymp N^{-2}(\log(eN))^{-4}.
\end{align*}
Thus the sufficient feed-forward widths for Blocks~1, 2, 3 and~10 are all $O(N^{3/2}(\log(eN))^{7/4})$.
The remaining blocks use $O(M_\rho)$ units each.
Combining these bounds, a common feed-forward width of $O(N^{3/2}(\log(eN))^2)$ is sufficient for all ten blocks.
Layers requiring fewer hidden units are padded with additional units whose corresponding columns of $W_2$ are zero.

\paragraph{Entries of the feed-forward matrices.}
The blockwise constructions in Appendix~\ref{sec:ten-blocks} give entrywise bounds for the feed-forward matrices before restricting updates to particular token types.
Collecting these bounds, every unrestricted feed-forward subnetwork satisfies
\begin{align*}
    \|W_1\|_\infty
    &\lesssim1+B_Y^{-1}+U_*^{-1}{+\varrho_1^{-1}}+C_{z}+\Mrho+B_{\mathrm{bar}}+\max_{m\in[\Mrho]}a_{m}+\tau+B_{\mathrm{bar}}^{-1}
    \lesssim1+\Mrho+B_{\mathrm{bar}}\\
    &\lesssim N(\log(eN))^{-1/2}
    ,\\
    \|W_2\|_\infty
    &\lesssim1+B_Y+U_*+\varrho_{1}^{-2}+B_{\mathrm{bar}}+\max_{m\in[\Mrho]}a_{m}+\tau^{-1}
    \lesssim1+\varrho_{1}^{-2}+B_{\mathrm{bar}}+\tau^{-1}\\
    &\lesssim N^{2}(\log(eN))^{4}
    ,
\end{align*}
where we used $1\lesssim B_{Y}\lesssim U_*\lesssim1+B_Y$, $\varrho_1^{-1}\lesssim B_{\mathrm{bar}}$, $C_{z}=(1+(\Mrho-1)\eta_{\beta})T_{*}\lesssim T_{*}\lesssim1+B_Y\lesssim1+B_{\mathrm{bar}}$, $\max_{m\in[\Mrho]}a_m=A\max_{m\in[\Mrho]}\phi_{N}(\varrho_{m})\lesssim1$, $B_{\mathrm{bar}}^{-1}\lesssim1$, and $\tau=\varepsilon_{0}\lesssim1$.

Now we account for the token-type restrictions introduced by Lemma~\ref{lem:gating}.
If $h$ is a token immediately after attention, the preceding discussion and Lemma~\ref{lem:eps-est} give $\|h\|_\infty\le R_{\mathrm{act}}\lesssim N$, and hence
\[
    |[W_1h]_j|
    \lesssim d_eN(\log(eN))^{-1/2}R_{\mathrm{act}}
    \lesssim N^{2}(\log(eN))^{1/2}
\]
for every hidden unit $j$.
Since every type indicator used in the construction satisfies $1-\tau(h)=a_\tau^\top h$ with $\|a_\tau\|_\infty=1$, Lemma~\ref{lem:gating} yields
\begin{align*}
    &\|W_1^{(\tau)}\|_\infty
    \lesssim N(\log(eN))^{-1/2}+N^{2}(\log(eN))^{1/2}
    \lesssim N^{2}(\log(eN))^{1/2}
    ,\\
    &\|W_2\|_\infty
    \lesssim N^{2}(\log(eN))^{4}.
\end{align*}
Thus the token-type restrictions preserve polynomial bounds on all feed-forward matrix entries.

\paragraph{Attention matrices and total size.}
The explicit matrices in Blocks~1,~4,~6, and~9 satisfy the common entry bound
\begin{align*}
    \|Q\|_\infty\vee\|K\|_\infty\vee\|V\|_\infty
    &\lesssim S\Mrho/N+(1+B_Y)\sqrt{\beta d_e}+S+\sqrt{d_e}+\gamma+C_{\mathrm{mask}}+1\\
    &\lesssim1+(\log(eN))^{3/2}+N
    ,
\end{align*}
and the remaining attention heads can have $Q_m=K_m=V_m=0$.

Therefore, every entry of every attention and feed-forward matrix is $O(N^6)$ for large $N$.
Choosing a common width and parameter bound large enough for the constructed layers, we obtain
\begin{equation}\label{eq:size-final}
    \begin{aligned}
        &L=10,\qquad
        M=\Mrho=O(\log(eN)),\qquad
        d_e=2\Mrho+6,\qquad
        S=N+\Mrho+1,\qquad
        {d_{\mathrm{ff}}=O(N^{3/2}(\log(eN))^2)},\\
        &B_\theta=O(N^6),\qquad
        \log(B_\theta\vee R_{\mathrm{act}})=O(\log N),\qquad
        P=L(3M d_e^2+2d_ed_{\mathrm{ff}})=O(N^{3/2}(\log(eN))^3).
    \end{aligned}
\end{equation}
Here $d_{\mathrm{ff}}$ is chosen to be at least the largest width in the table.
The parameter count includes all matrices in all ten blocks.

\subsection{Agreement with Lepski's Comparisons and Expected Approximation Error}\label{sec:selection-proof}

The reference candidates $\hat{f}_r$ use the original responses, whereas the network receives $Y_i'=\Clip_{B_Y}(Y_i)$.
Recall the event $\mathcal{C}=\{\max_i|Y_i|\le B_Y\}$, on which these responses coincide and $\bar f_r'=q_\partial(x)\hat{f}_r$.
We first control the probability of its complement and then compare the bandwidth decisions on $\mathcal{C}$.

\begin{lemma}[Probability that input clipping changes a response]\label{lem:clipping-event}
    Uniformly over $\|f_0\|_\infty\le B_f$, we have
    \[
        \Prob(\mathcal{C}^c\mid f_0)
        =\Prob(\max_i|Y_i|>B_Y\mid f_0)
        \le2N(eN)^{-3}\le2N^{-2}.
    \]
\end{lemma}
\begin{proof}
    Since $|f_0(X_i)|\le B_f$ and $B_Y=B_f+\sigma_\xi\sqrt{6\log(eN)}$, the event $|Y_i|>B_Y$ implies $|\xi_i|>\sigma_\xi\sqrt{6\log(eN)}$.
The Gaussian tail bound gives probability at most $2\exp(-3\log(eN))=2(eN)^{-3}$ for each $i$.
Taking a union bound over the $N$ responses proves the claim.
\end{proof}

\paragraph{Agreement of the comparison indicators.}
For every $\ell<r$, define
\begin{equation}\label{eq:good-margin}
    \hat D_{r,\ell}=|\hat{f}_r(x)-\hat{f}_{\ell}(x)|-c_{r,\ell},\qquad
    \bar{D}_{r,\ell}=q_\partial(x)\hat D_{r,\ell},\qquad
    \mathcal{G}_{r,\ell}=\{|\bar{D}_{r,\ell}|>\delta\},\qquad
    \mathcal{G}=\bigcap_{\ell<r}\mathcal{G}_{r,\ell}.
\end{equation}
Thus $\mathcal{G}$ requires every exact comparison to be separated from its threshold.
Recall that $\bar f_r(x)=q_\partial(x)\hat{f}_r(x)$.
On $\mathcal{C}$, the reverse triangle inequality, Lemma~\ref{lem:density-boundary}, Proposition~\ref{prop:err-est}, and Lemma~\ref{lem:eps-est} give
\[
    |\check D_{r,\ell}-\bar{D}_{r,\ell}|
    \le |\check{f}_r(x)-\bar f_r(x)|+|\check{f}_{\ell}(x)-\bar f_{\ell}(x)|+c_{r,\ell}|Q_\partial(x)-q_\partial(x)|
    \le2E_{\mathrm{bar}}+c_{\max}\varepsilon_\partial
    \le\frac74\varepsilon_0<\delta-\tau.
\]
Consequently, on $\mathcal{C}\cap\mathcal{G}$, we have
\[
    \begin{cases}
        \bar{D}_{r,\ell}>\delta
        \ \Longrightarrow\ \check D_{r,\ell}>\tau
        \ \Longrightarrow\ \widetilde D_{r,\ell}=1,\\
        \bar{D}_{r,\ell}<-\delta
        \ \Longrightarrow\ \check D_{r,\ell}<0
        \ \Longrightarrow\ \widetilde D_{r,\ell}=0.
    \end{cases}
\]
Since $q_\partial(x)>0$, this proves
\[
    \widetilde D_{r,\ell}
    =\ind\{|\hat{f}_r(x)-\hat{f}_{\ell}(x)|>c_{r,\ell}\}
    \qquad\text{on}\qquad
    \mathcal{C}\cap\mathcal{G}
    .
\]
For $r\le \ell\le\Mrho-1$, Block~6 makes the corresponding quantity negative, so its indicator remains zero; coordinate $\mathrm{II}_{\Mrho}$ also remains zero.
Since $\widetilde v_r=\sum_{\ell<r}\widetilde{D}_{r,\ell}$, it follows that
\[
    \widetilde v_r
    =\sum_{\ell<r}\ind\{|\hat{f}_r(x)-\hat{f}_{\ell}(x)|>c_{r,\ell}\}
    \qquad\text{on}\qquad
    \mathcal{C}\cap\mathcal{G}
    .
\]

On $\mathcal{C}\cap\mathcal{G}$, an accepted bandwidth has score $\chi_r=r$, whereas a rejected bandwidth has score at most $r-(\Mrho+1)\le-1$.
The smallest bandwidth is always accepted.
Therefore the largest accepted index $\hat r$ is the unique maximizer of the scores, with
\begin{equation}\label{eq:selected-score}
    \chi_{\hat r}=\hat r\ge1,\qquad
    \chi_{\hat r}-\max_{r\ne\hat r}\chi_r\ge1,
    \qquad\text{on}\qquad
    \mathcal{C}\cap\mathcal{G}
    .
\end{equation}

\paragraph{Probability of a comparison close to its threshold.}
Conditional on $(f_0,\bX,x)$, the difference $\hat{f}_r(x)-\hat{f}_{\ell}(x)$ is Gaussian.
Its conditional variance may vanish, so we consider small variances separately before applying a Gaussian density bound.
On $\mathcal{C}$, the Cauchy--Schwarz inequality rules out comparisons near their thresholds when the conditional variance is sufficiently small.

\begin{lemma}[Probability of comparisons close to their thresholds]\label{lem:margin-probability}
    Suppose $\sigma_\xi>0$.
    Then, uniformly over $\|f_0\|_\infty\le B_f$, we have
    \[
        \Prob(\mathcal{G}^c\cap\mathcal{C}\mid f_0)
        \lesssim N^{-1}(\log(eN))^{-3/2}
        .
    \]
\end{lemma}
\begin{proof}
    Define $c_{\min}=\min_{\ell<r}c_{r,\ell}$.
    Every grid bandwidth satisfies $\rho\le1$ and $\lambda_N(\rho)\ge1$, which implies $\phi_N(\rho)\ge N^{-1/2}$.
    Thus we have
    \[
        c_{\min}\ge2A/\sqrt N
        .
    \]
    Since $\delta=3N^{-2}(\log(eN))^{-4}$, this further implies $\delta\le c_{\min}/6$ for sufficiently large $N$.

    Fix $\ell<r$ and write
    \[
        w_{i,r}=\frac{\Kst_{\varrho_r}(x,X_i)}{N\mu_X(X_i)},\qquad
        v_{r,\ell}^2=\sigma_\xi^2\sum_{i=1}^N(w_{i,r}-w_{i,\ell})^2,
        \qquad
        v_0=\frac{\sigma_\xi c_{\min}}{2B_Y\sqrt N}.
    \]
    The weights and $v_{r,\ell}$ depend only on $(\bX,x)$.
    Define the event $\mathcal{U}_{r,\ell}=\{v_{r,\ell}\le v_0\}$.
    On $\mathcal{U}_{r,\ell}\cap\mathcal{C}$, we have
    \[
        |\hat{f}_r(x)-\hat{f}_{\ell}(x)|
        \le\left(\sum_i(w_{i,r}-w_{i,\ell})^2\right)^{1/2}
        \left(\sum_iY_i^2\right)^{1/2}
        \le\frac{v_{r,\ell}}{\sigma_\xi}B_Y\sqrt N
        \le\frac{c_{\min}}2.
    \]
    This implies $\hat D_{r,\ell}\le-c_{\min}/2$ and $\bar{D}_{r,\ell}\le-c_{\min}/4<-\delta$, using $q_\partial(x)\ge1/2$.
    Therefore we have
    \[
        \mathcal{G}_{r,\ell}^c\cap\mathcal{U}_{r,\ell}\cap\mathcal{C}
        =\emptyset
        .
    \]
    This argument also covers the degenerate case $v_{r,\ell}=0$.

    Now we consider $\mathcal{U}_{r,\ell}^{c}$, and condition on $(f_0,\bX,x)$.
    On $\mathcal{U}_{r,\ell}^{c}$, the random variable
    \[
        \hat{f}_r(x)-\hat{f}_{\ell}(x)
        =\sum_i(w_{i,r}-w_{i,\ell})f_0(X_i)+\sum_i(w_{i,r}-w_{i,\ell})\xi_i
    \]
    has a Gaussian density bounded by $(\sqrt{2\pi}v_{r,\ell})^{-1}\le(\sqrt{2\pi}v_0)^{-1}$.
    On $\mathcal{G}_{r,\ell}^c\cap\mathcal{U}_{r,\ell}^{c}$, by the definition of $\bar{D}_{r,\ell}$, we have
    \[
        \bigl||\hat{f}_r(x)-\hat{f}_{\ell}(x)|-c_{r,\ell}\bigr|
        =\frac{|\bar{D}_{r,\ell}|}{q_\partial(x)}
        \le\frac{\delta}{q_\partial(x)}\le2\delta.
    \]
    Hence $\hat{f}_r(x)-\hat{f}_{\ell}(x)$ belongs to the union of the two intervals whose total length is at most $8\delta$:
    \[
        \hat{f}_r(x)-\hat{f}_{\ell}(x)
        \in[c_{r,\ell}-2\delta,c_{r,\ell}+2\delta]\cup[-c_{r,\ell}-2\delta,-c_{r,\ell}+2\delta]
        .
    \]
    It follows that
    \begin{align*}
        \Prob(\mathcal{G}_{r,\ell}^c\cap\mathcal{U}_{r,\ell}^{c}\cap\mathcal{C}\mid f_0,\bX,x)
        \le\Prob(\mathcal{G}_{r,\ell}^c\cap\mathcal{U}_{r,\ell}^{c}\mid f_0,\bX,x)
        \le\frac{8\delta}{\sqrt{2\pi}v_0}.
    \end{align*}
    Thus, integrating over $(\bX,x)$, we have
    \begin{align*}
        \Prob(\mathcal{G}_{r,\ell}^c\cap\mathcal{C}\mid f_0)
        =\Prob(\mathcal{G}_{r,\ell}^c\cap\mathcal{U}_{r,\ell}^{c}\cap\mathcal{C}\mid f_0)
        \le\frac{8\delta}{\sqrt{2\pi}v_0}.
    \end{align*}
    Since $\mathcal{G}=\bigcap_{\ell<r}\mathcal{G}_{r,\ell}$, summing over at most $\Mrho^2/2$ pairs further gives
    \[
        \Prob(\mathcal{G}^c\cap\mathcal{C}\mid f_0)
        \le\frac{\Mrho^2}{2}\frac{8\delta}{\sqrt{2\pi}v_0}
        =\frac{8\Mrho^2\delta B_Y\sqrt N}{\sqrt{2\pi}\sigma_\xi c_{\min}}
        \lesssim\Mrho^2\delta B_YN
        \lesssim N^{-1}(\log(eN))^{-3/2}
        .
    \]
\end{proof}

\subsection{Conclusion of the Transformer Construction}

\begin{theorem}[Approximation of the clipped Lepski estimator]\label{thm:consistency}
    Let $\widetilde{f}_{\mathrm{TF}}$ denote the Transformer constructed in Appendix~\ref{sec:ten-blocks}, with \eqref{eq:calibration-eps}, \eqref{eq:calibration}, and the dimensions and parameter bounds in \eqref{eq:size-final}.
    Then for every $N\ge N_0$, we have
    \[
        \sup_{\|f_0\|_\infty\le B_f}\E_{\bX,\bY,x\mid f_0}|\widetilde{f}_{\mathrm{TF}}(Z)-\hat{f}_{\mathrm{Lep}}(x)|^2
        \lesssim N^{-1}
        .
    \]
    Thus for any task distribution $\Pi$ on $\{\|f_0\|_\infty\le B_f\}$, we have
    \[
        \E_{f_0,\bX,\bY,x}|\widetilde{f}_{\mathrm{TF}}(Z)-\hat{f}_{\mathrm{Lep}}(x)|^2
        \lesssim N^{-1}
        .
    \]
    Moreover, there exist constants $K_{\mathrm{ff}},K_{\theta},K_{\mathrm{act}}>0$, depending only on the fixed quantities in Appendix~\ref{sec:density-boundary-factor}, such that, for any $d_{\mathrm{ff}}$, $B_{\theta}$, and $R_{\mathrm{act}}$ satisfying $d_{\mathrm{ff}}\ge K_{\mathrm{ff}}N^{3/2}(\log(eN))^{2}$, $B_{\theta}\ge K_{\theta}N^{6}$, and $R_{\mathrm{act}}\ge K_{\mathrm{act}}N$, the constructed Transformer $\widetilde{f}_{\mathrm{TF}}$ admits a representation in $\mathcal{F}(2M_{\rho}+6,d_{\mathrm{ff}},10,M_{\rho},B_{\theta},R_{\mathrm{act}},B_{f})$.
    In particular, $\widetilde{f}_{\mathrm{TF}}\in\mathcal{F}_{N}$ for the class specified in Theorem~\ref{thm:main}, provided that $c_{\mathrm{ff}},c_{\theta},c_{\mathrm{act}}$ are sufficiently large.
\end{theorem}
\begin{proof}
    We first verify that $\widetilde{f}_{\mathrm{TF}}\in\mathcal{F}(2M_{\rho}+6,d_{\mathrm{ff}},10,M_{\rho},B_{\theta},R_{\mathrm{act}},B_{f})$.
    By the bounds in Appendix~\ref{sec:calibration}, the construction uses at most $K_{\mathrm{ff}}N^{3/2}(\log(eN))^{2}$ hidden units per feed-forward layer, and its parameter norm is bounded by $K_{\theta}N^{6}$, for fixed positive constants $K_{\mathrm{ff}}$ and $K_{\theta}$.
    Moreover, since $M_{\rho}=O(\log(eN))$, $\varrho_{1}\ge C_{\min}\log(eN)/N$, and $B_{Y}=O(\sqrt{\log(eN)})$, the clipping radius specified in \eqref{eq:calibration} is bounded above by $K_{\mathrm{act}}N$ for some fixed $K_{\mathrm{act}}>0$.
    Therefore, for any $d_{\mathrm{ff}}$, $B_{\theta}$, and $R_{\mathrm{act}}$ satisfying the lower bounds in the statement, the constructed predictor belongs to $\mathcal{F}(2M_{\rho}+6,d_{\mathrm{ff}},10,M_{\rho},B_{\theta},R_{\mathrm{act}},B_{f})$.
    Indeed, unused hidden units can be padded with zero output weights, and increasing the clipping radius does not change the constructed computation because the clipping is inactive.

    On $\mathcal{C}\cap\mathcal{G}$, \eqref{eq:soft-error}, \eqref{eq:calibration-eps}, and \eqref{eq:selected-score} imply
    \begin{align*}
        |z_{\mathrm{sel}}-\check{f}_{\hat r}(x)|
        &\le2B_{\mathrm{bar}}(\Mrho-1)\exp(-\gamma(\chi_{\hat r}-\max_{r\ne\hat r}\chi_r))+B_{\mathrm{bar}}(N+1)\exp(-C_{\mathrm{mask}}-\gamma\chi_{\hat r})\\
        &\le2B_{\mathrm{bar}}(\Mrho-1)(eN)^{-4}+B_{\mathrm{bar}}(N+1)(eN)^{-8}
        =:E_{\mathrm{sel}}.
    \end{align*}
    On the same event, we also have $\hat{f}_{\hat r}(x)=q_\partial(x)^{-1}\bar f_{\hat r}(x)$, and by Proposition~\ref{prop:err-est}, $|\check{f}_{\hat r}(x)-\bar f_{\hat r}(x)|\le E_{\mathrm{bar}}$.
    Combining these with \eqref{eq:output-error} and $q_\partial(x)^{-1}\le2$ gives
    \begin{align*}
        |z_o-\hat{f}_{\hat r}(x)|
        &\le|z_o-q_\partial(x)^{-1}z_{\mathrm{sel}}|+q_\partial(x)^{-1}|z_{\mathrm{sel}}-\check{f}_{\hat r}(x)|+q_\partial(x)^{-1}|\check{f}_{\hat r}(x)-\bar f_{\hat r}(x)|\\
        &\le\varepsilon_{\times,o}+B_{\mathrm{bar}}\varepsilon_j+2E_{\mathrm{sel}}+2E_{\mathrm{bar}}.
    \end{align*}
    Since $\Clip_{B_f}$ is 1-Lipschitz, on $\mathcal{C}\cap\mathcal{G}$, the same upper bound applies after clipping both outputs:
    \begin{equation}\label{eq:bound-on-good-event}
        |\widetilde{f}_{\mathrm{TF}}(Z)-\hat{f}_{\mathrm{Lep}}(x)|
        \le\varepsilon_{\times,o}+B_{\mathrm{bar}}\varepsilon_j+2E_{\mathrm{bar}}+2E_{\mathrm{sel}}
        \le2\varepsilon_0+2E_{\mathrm{sel}}=:e_{\mathrm{good}}
        ,
    \end{equation}
    where we used Lemma~\ref{lem:eps-est}.
    Since $B_{\mathrm{bar}}=O(N(\log(eN))^{-1/2})$, we have $E_{\mathrm{sel}}=O(N^{-3}(\log(eN))^{1/2})$, and consequently, $e_{\mathrm{good}}^2=o(N^{-1})$.

    For every prompt, both $\widetilde{f}_{\mathrm{TF}}(Z)$ and $\hat{f}_{\mathrm{Lep}}(x)$ lie in $[-B_f,B_f]$, and their squared difference is therefore at most $4B_f^2$.
    Using $(\mathcal{C}\cap\mathcal{G})^c=\mathcal{C}^c\cup(\mathcal{C}\cap\mathcal{G}^c)$, we obtain
    \begin{align*}
        &\E\bigl[|\widetilde{f}_{\mathrm{TF}}(Z)-\hat{f}_{\mathrm{Lep}}(x)|^2\mid f_0\bigr]\\
        &=\E\bigl[|\widetilde{f}_{\mathrm{TF}}(Z)-\hat{f}_{\mathrm{Lep}}(x)|^2\ind_{\mathcal{C}\cap\mathcal{G}}\mid f_0\bigr]+\E\bigl[|\widetilde{f}_{\mathrm{TF}}(Z)-\hat{f}_{\mathrm{Lep}}(x)|^2(1-\ind_{\mathcal{C}\cap\mathcal{G}})\mid f_0\bigr]\\
        &\le e_{\mathrm{good}}^2+4B_f^2\Prob((\mathcal{C}\cap\mathcal{G})^{c}\mid f_0)
        \le e_{\mathrm{good}}^2+4B_f^2\{\Prob(\mathcal{C}^c\mid f_0)+\Prob(\mathcal{C}\cap\mathcal{G}^c\mid f_0)\}\\
        &\lesssim e_{\mathrm{good}}^2+\frac{1}{N^2}+\frac{1}{N(\log(eN))^{3/2}}
        \lesssim\frac{1}{N},
    \end{align*}
    by Lemmas~\ref{lem:clipping-event} and~\ref{lem:margin-probability}.
\end{proof}

\section{Proof of Proposition~\ref{prop:covering}}
\label{app:covering}

The proof follows the layerwise stability and parameter-discretization strategy of \citet[Appendix~C]{ching2026efficient}.
Their results concern single-head linear attention, whereas we use multi-head scaled softmax attention and clip after each complete attention--feed-forward block.
We include the architecture-dependent details for completeness: the bounds below track both input and parameter perturbations in the entrywise supremum norm, including the enlarged input range of the feed-forward layer after attention.

Throughout we use the elementary bound
\begin{equation}\label{eq:product-bound}
  \|AB\|_\infty\le p \|A\|_\infty\|B\|_\infty,
  \qquad A\in\R^{a\times p},\quad B\in\R^{p\times b},
\end{equation}
which follows from $|[AB]_{ij}|\le\sum_{k=1}^{p}|A_{ik}||B_{kj}|$, and we write $S$ for the number of tokens, as in \eqref{eq:S}.

\subsection{Stability of One Layer}

\begin{lemma}[Stability of the softmax]\label{lem:softmax-stability}
For every $a,b\in\R^{n}$, we have $\ \|\sigma(a)-\sigma(b)\|_\infty\le\|a-b\|_\infty/2$.
\end{lemma}

\begin{proof}
The map $\sigma$ is differentiable with Jacobian $\partial\sigma_i/\partial z_j=\sigma_i(z)\bigl(\delta_{ij}-\sigma_j(z)\bigr)$.
Writing $p:=\sigma(z)$, the $i$-th row has absolute sum
\[
  \sum_{j=1}^{n}\bigl|p_i(\delta_{ij}-p_j)\bigr|
  =p_i(1-p_i)+p_i\sum_{j\ne i}p_j
  =2p_i(1-p_i)\ \le\ \frac12 .
\]
Hence we have $\|D\sigma(z)\|_{\infty\to\infty}\le1/2$ for every $z$, and the claim follows from the mean value inequality along the segment $[a,b]$.
\end{proof}

\begin{lemma}[Stability of the attention weights]\label{lem:attention-weights-stability}
Let $H,H'\in\R^{\de\times S}$ with $\|H\|_\infty\le R_{\mathrm{act}}$ and $\|H'\|_\infty\le R_{\mathrm{act}}$, and let $Q_m,K_m,Q_m',K_m'\in\R^{\de\times\de}$ satisfy
\[
  \|Q_m\|_\infty\vee\|Q_m'\|_\infty\vee\|K_m\|_\infty\vee\|K_m'\|_\infty\le B_\theta,
  \qquad
  \|Q_m-Q_m'\|_\infty\vee\|K_m-K_m'\|_\infty\le\eta .
\]
Then, with $A_m(H)$ the attention matrix \eqref{eq:attn-weights} of head $m$, we have
\[
  \bigl\|A_m(H)-A_m'(H')\bigr\|_\infty
  \ \le\ \de^{5/2}B_\theta^{2}R_{\mathrm{act}} \|H-H'\|_\infty
  \ +\ \de^{5/2}B_\theta R_{\mathrm{act}}^{2} \eta ,
\]
where $A_m'$ is built from $(Q_m',K_m')$.
\end{lemma}

\begin{proof}
We first bound the difference of the score matrices \eqref{eq:attn-weights}, splitting it into an input and a parameter perturbation:
\[
  \mathbf S_m(H)-\mathbf S_m'(H')
  =\bigl(\mathbf S_m(H)-\mathbf S_m(H')\bigr)
  +\bigl(\mathbf S_m(H')-\mathbf S_m'(H')\bigr).
\]

\emph{Input.} Since $(Q_mH)^{ \top}(K_mH)-(Q_mH')^{ \top}(K_mH') =H^{ \top}Q_m^{ \top}K_m(H-H')+(H-H')^{ \top}Q_m^{ \top}K_mH'$ and $\|Q_m^{ \top}K_m\|_\infty\le\de B_\theta^{2}$ by \eqref{eq:product-bound}, two further applications of \eqref{eq:product-bound} give
\[
  \bigl\|(Q_mH)^{ \top}(K_mH)-(Q_mH')^{ \top}(K_mH')\bigr\|_\infty
  \le2 \de^{3}B_\theta^{2}R_{\mathrm{act}} \|H-H'\|_\infty ,
\]
hence we have $\|\mathbf S_m(H)-\mathbf S_m(H')\|_\infty\le2\de^{5/2}B_\theta^{2}R_{\mathrm{act}}\|H-H'\|_\infty$ after division by $\sqrt{\de}$.

\emph{Parameters.} Here $(Q_mH')^{ \top}(K_mH')-(Q_m'H')^{ \top}(K_m'H') =(H')^{ \top}\bigl(Q_m^{ \top}K_m-(Q_m')^{ \top}K_m'\bigr)H'$, and
\[
  Q_m^{ \top}K_m-(Q_m')^{ \top}K_m'
  =Q_m^{ \top}(K_m-K_m')+(Q_m-Q_m')^{ \top}K_m' ,
\]
whose norm is at most $2\de B_\theta\eta$.
Two applications of \eqref{eq:product-bound} give $\|\mathbf S_m(H')-\mathbf S_m'(H')\|_\infty\le2\de^{5/2}B_\theta R_{\mathrm{act}}^{2}\eta$.

Adding the two bounds and applying Lemma~\ref{lem:softmax-stability} to each row yields the claim, since the factor $1/2$ in the lemma cancels the factor $2$ in both bounds.
\end{proof}

\begin{lemma}[Stability of an attention layer]\label{lem:attention-layer-stability}
Suppose that the hypotheses of Lemma~\ref{lem:attention-weights-stability} hold for every $m\in[M]$ and that $\|V_m\|_\infty\vee\|V_m'\|_\infty\le B_\theta$ and $\|V_m-V_m'\|_\infty\le\eta$.
Then
\[
  \bigl\|\Attn_{\theta_{\mathrm{att}}}(H)-\Attn_{\theta'_{\mathrm{att}}}(H')\bigr\|_\infty
  \le\Bigl[1+M\bigl(\de B_\theta+S\de^{7/2}B_\theta^{3}R_{\mathrm{act}}^{2}\bigr)\Bigr]\|H-H'\|_\infty
  +M\bigl(S\de^{7/2}B_\theta^{2}R_{\mathrm{act}}^{3}+\de R_{\mathrm{act}}\bigr)\eta .
\]
\end{lemma}

\begin{proof}
By \eqref{eq:attn-layer}, the difference is $H-H'$ plus the sum over $m$ of
\[
  (V_mH)A_m(H)^{ \top}-(V_m'H')A_m'(H')^{ \top}
  =(V_mH)\bigl(A_m(H)-A_m'(H')\bigr)^{ \top}
  +\bigl(V_mH-V_m'H'\bigr)A_m'(H')^{ \top} .
\]

For the first term, $\|V_mH\|_\infty\le\de B_\theta R_{\mathrm{act}}$ by \eqref{eq:product-bound}, and the inner dimension of the product is $S$.
Thus by \eqref{eq:product-bound} and Lemma~\ref{lem:attention-weights-stability} it is bounded by
\[
  S \de B_\theta R_{\mathrm{act}}\bigl(\de^{5/2}B_\theta^{2}R_{\mathrm{act}}\|H-H'\|_\infty+\de^{5/2}B_\theta R_{\mathrm{act}}^{2}\eta\bigr)
  =S\de^{7/2}B_\theta^{3}R_{\mathrm{act}}^{2}\|H-H'\|_\infty+S\de^{7/2}B_\theta^{2}R_{\mathrm{act}}^{3}\eta .
\]

For the second term, since the entries in each row of $A_m'(H')$ are nonnegative and sum to one, for every $B\in\R^{\de\times S}$ one has $[BA_m'(H')^{ \top}]_{ij}=\sum_kB_{ik}[A_m'(H')]_{jk}$ and therefore $\|BA_m'(H')^{ \top}\|_\infty\le\|B\|_\infty$.
Applying this to $V_mH-V_m'H'=V_m(H-H')+(V_m-V_m')H'$ and using \eqref{eq:product-bound}, we obtain
\[
  \bigl\|\bigl(V_mH-V_m'H'\bigr)A_m'(H')^{ \top}\bigr\|_\infty
  \le\de B_\theta\|H-H'\|_\infty+\de R_{\mathrm{act}} \eta .
\]
Summing over the $M$ heads and adding the residual term $\|H-H'\|_\infty$ gives the claim.
\end{proof}

\begin{lemma}[Stability of a feed-forward layer]\label{lem:ffn-stability}
Let $H,H'\in\R^{\de\times S}$ with $\|H\|_\infty\le B_H$ and $\|H'\|_\infty\le B_H$, and let $\|W_1\|_\infty\vee\|W_1'\|_\infty\vee\|W_2\|_\infty\vee\|W_2'\|_\infty\le B_\theta$ with $\|W_1-W_1'\|_\infty\vee\|W_2-W_2'\|_\infty\le\eta$.
Then
\[
  \bigl\|\FFN_{W_1,W_2}(H)-\FFN_{W_1',W_2'}(H')\bigr\|_\infty
  \le\bigl(1+\de\dff B_\theta^{2}\bigr)\|H-H'\|_\infty
  +2\de\dff B_\theta B_H \eta .
\]
\end{lemma}

\begin{proof}
By \eqref{eq:ff-layer}, the difference is $H-H'$ plus
\[
  W_2\relu(W_1H)-W_2'\relu(W_1'H')
  =(W_2-W_2')\relu(W_1H)+W_2'\bigl[\relu(W_1H)-\relu(W_1'H')\bigr].
\]
Since $\|\relu(W_1H)\|_\infty\le\|W_1H\|_\infty\le\de B_\theta B_H$, the first term is at most $\de\dff B_\theta B_H \eta$ by \eqref{eq:product-bound}.
Since $\relu$ is $1$-Lipschitz entrywise and $W_1H-W_1'H'=W_1(H-H')+(W_1-W_1')H'$, we have
\[
  \bigl\|\relu(W_1H)-\relu(W_1'H')\bigr\|_\infty
  \le\de B_\theta\|H-H'\|_\infty+\de B_H \eta .
\]
Thus the second term is at most $\de\dff B_\theta^{2}\|H-H'\|_\infty+\de\dff B_\theta B_H \eta$.
\end{proof}

\begin{lemma}[Stability of a clipped layer]\label{lem:layer-stability}
Let $H,H'\in\R^{\de\times S}$ with $\|H\|_\infty\le R_{\mathrm{act}}$ and $\|H'\|_\infty\le R_{\mathrm{act}}$, let $\theta=(\theta_{\mathrm{att}},\theta_{\mathrm{ff}})$ and $\theta'=(\theta'_{\mathrm{att}},\theta'_{\mathrm{ff}})$ have all their entries bounded by $B_\theta$ and satisfy $\|\theta-\theta'\|_\infty\le\eta$, and let
\[
  \mathcal L_{\theta,R_{\mathrm{act}}}(H)
  :=\Clip_{R_{\mathrm{act}}}\Bigl[\FFN_{\theta_{\mathrm{ff}}}\bigl(\Attn_{\theta_{\mathrm{att}}}(H)\bigr)\Bigr]
\]
be one layer of the recursion \eqref{eq:tf-recursion}.
Then, with $C_{\mathrm{cov},1}$ and $C_{\mathrm{cov},2}$ as in Proposition~\ref{prop:covering}, we have
\[
  \bigl\|\mathcal L_{\theta,R_{\mathrm{act}}}(H)-\mathcal L_{\theta',R_{\mathrm{act}}}(H')\bigr\|_\infty
  \le C_{\mathrm{cov},1} \|H-H'\|_\infty+C_{\mathrm{cov},2} \eta .
\]
\end{lemma}

\begin{proof}
The map $\Clip_{R_{\mathrm{act}}}$ is $1$-Lipschitz entrywise, so applying it cannot increase the entrywise supremum norm of the difference.
Set $Z:=\Attn_{\theta_{\mathrm{att}}}(H)$ and $Z':=\Attn_{\theta'_{\mathrm{att}}}(H')$.
Since the attention matrices are row-stochastic, the argument of Lemma~\ref{lem:attention-layer-stability} gives $\|(V_mH)A_m(H)^{ \top}\|_\infty\le\|V_mH\|_\infty\le\de B_\theta R_{\mathrm{act}}$ for each head, whence
\begin{equation}\label{eq:Z-bound}
  \|Z\|_\infty\vee\|Z'\|_\infty\ \le\ \bigl(1+M\de B_\theta\bigr)R_{\mathrm{act}} .
\end{equation}
Lemma~\ref{lem:ffn-stability}, applied with the input bound \eqref{eq:Z-bound}, gives
\[
  \bigl\|\FFN_{\theta_{\mathrm{ff}}}(Z)-\FFN_{\theta'_{\mathrm{ff}}}(Z')\bigr\|_\infty
  \le\bigl(1+\de\dff B_\theta^{2}\bigr)\|Z-Z'\|_\infty
  +2\de\dff B_\theta\bigl(1+M\de B_\theta\bigr)R_{\mathrm{act}} \eta ,
\]
and Lemma~\ref{lem:attention-layer-stability} bounds $\|Z-Z'\|_\infty$.
Collecting the coefficient of $\|H-H'\|_\infty$ gives $C_{\mathrm{cov},1}$, and that of $\eta$ gives $C_{\mathrm{cov},2}$.
\end{proof}

\subsection{Stability along the Recursion and Conclusion}

\begin{lemma}[Stability with respect to the full parameter vector]\label{lem:tf-stability}
Let $H\in\R^{\de\times S}$ with $\|H\|_\infty\le R_{\mathrm{act}}$, and let $\btheta,\btheta'$ satisfy $\|\btheta\|_\infty\le B_\theta$ and $\|\btheta'\|_\infty\le B_\theta$.
Then
\[
  \bigl\|\TF_{\btheta,R_{\mathrm{act}}}(H)-\TF_{\btheta',R_{\mathrm{act}}}(H)\bigr\|_\infty
  \ \le\ C_{\mathrm{cov},L} \|\btheta-\btheta'\|_\infty ,
  \qquad C_{\mathrm{cov},L}=C_{\mathrm{cov},2}\sum_{k=0}^{L-1}C_{\mathrm{cov},1}^{k} .
\]
\end{lemma}

\begin{proof}
Let $H^{(\ell)}$ and $\widetilde H^{(\ell)}$ be the two sequences produced by \eqref{eq:tf-recursion} from the common input $H$ with parameters $\btheta$ and $\btheta'$.
For $\ell\ge1$ both are outputs of $\Clip_{R_{\mathrm{act}}}$, hence bounded by $R_{\mathrm{act}}$ in supremum norm, and so is $H^{(0)}=H$ by hypothesis; Lemma~\ref{lem:layer-stability} therefore applies at every step and gives
\[
  \bigl\|H^{(\ell)}-\widetilde H^{(\ell)}\bigr\|_\infty
  \le C_{\mathrm{cov},1}\bigl\|H^{(\ell-1)}-\widetilde H^{(\ell-1)}\bigr\|_\infty
  +C_{\mathrm{cov},2}\|\btheta-\btheta'\|_\infty ,
\]
using $\|\theta^{(\ell)}-\theta'^{(\ell)}\|_\infty\le\|\btheta-\btheta'\|_\infty$.
Since $H^{(0)}=\widetilde H^{(0)}$, an induction on $\ell$ gives $\|H^{(\ell)}-\widetilde H^{(\ell)}\|_\infty\le C_{\mathrm{cov},2}\bigl(\sum_{k<\ell}C_{\mathrm{cov},1}^{k}\bigr) \|\btheta-\btheta'\|_\infty$, and $\ell=L$ is the claim.
\end{proof}

\begin{proof}[Proof of Proposition~\ref{prop:covering}]
The parameter set is the cube $[-B_\theta,B_\theta]^{P}$.
Fix $\delta>0$.
The grid $\delta\Z\cap[-B_\theta,B_\theta]$ has at most $1+2B_\theta/\delta$ points and every point of $[-B_\theta,B_\theta]$ lies within $\delta$ of one of them, so the product grid is a $\delta$-net of the cube for $\|\cdot\|_\infty$ of cardinality $J\le(1+2B_\theta/\delta)^{P}$.
Let $\btheta^{(1)},\dots,\btheta^{(J)}$ be its points.

Let $f_{\btheta}\in\cF$ and pick $j$ with $\|\btheta-\btheta^{(j)}\|_\infty\le\delta$.
For every prompt $Z\in\cZ_N$, the read map \eqref{eq:read} reads one entry and clips it, hence is $1$-Lipschitz for $\|\cdot\|_\infty$.
Thus we have
\[
  \bigl|f_{\btheta}(Z)-f_{\btheta^{(j)}}(Z)\bigr|
  \le\bigl\|\TF_{\btheta,R_{\mathrm{act}}}\bigl(\Emb_{\de}(Z)\bigr)
  -\TF_{\btheta^{(j)},R_{\mathrm{act}}}\bigl(\Emb_{\de}(Z)\bigr)\bigr\|_\infty
  \le C_{\mathrm{cov},L} \delta
\]
by Lemma~\ref{lem:tf-stability}, which applies because $\|\Emb_{\de}(Z)\|_\infty\le R_{\mathrm{act}}$ for every prompt.
The bound is uniform in $Z$, hence $\|f_{\btheta}-f_{\btheta^{(j)}}\|_\infty\le C_{\mathrm{cov},L}\delta$: the $J$ functions $f_{\btheta^{(j)}}$ form a $C_{\mathrm{cov},L}\delta$-net of $\cF$, and
\[
  \cN\bigl(C_{\mathrm{cov},L}\delta,\cF,\|\cdot\|_\infty\bigr)
  \le\Bigl(1+\frac{2B_\theta}{\delta}\Bigr)^{P} .
\]
If $C_{\mathrm{cov},L}=0$, the parameter-to-output map is constant and the covering number is one.
Otherwise take $\delta=\varepsilon/C_{\mathrm{cov},L}$ and then logarithms to obtain \eqref{eq:covering-bound}.
\end{proof}

\section{Proofs of the Main Risk Bounds}

\subsection{Proof of Proposition~\ref{prop:oracle-inequality}}

If $B=0$, the claim is immediate, so assume $B>0$.
For a generic task, let $U:=f_0(x)$ and $W:=(Z,U)$, and denote the law of $W$ by $P_W$.
On the product space $\cZ_N\times[-B,B]$, define
\[
    g_0(z,m):=m,\qquad \widetilde{f}(z,m):=f(z),\qquad
    \widetilde{\mathcal F}_N:=\{\widetilde{f}:f\in\mathcal F_N\}.
\]
The point evaluations are understood to be measurable, as required by the sampling model.
For each training task $t\in[T]$, set $U^{(t)}:=f_0^{(t)}(x^{(t)})$ and $W^{(t)}:=(Z^{(t)},U^{(t)})$.
Independently sampled tasks give i.i.d.\ pairs $(W^{(t)},y^{(t)})$, and
\[
    y^{(t)}=g_0(W^{(t)})+\xi^{(t)},\qquad
    \xi^{(t)}\sim N(0,\sigma_\xi^2),
\]
where the query noise $\xi^{(t)}$ is independent of $W^{(t)}$.
Although the latent regression function varies across tasks, $g_0(z,m)=m$ is a single fixed regression function on the extended space.
The common envelope implies $|U|\le B_f\le B$ almost surely.

For every $f\in\mathcal F_N$, the empirical objectives coincide:
\[
    \frac1T\sum_{t=1}^T\bigl(y^{(t)}-\widetilde{f}(W^{(t)})\bigr)^2
    =\frac1T\sum_{t=1}^T\bigl(y^{(t)}-f(Z^{(t)})\bigr)^2.
\]
Thus the extension of the assumed measurable estimator $\hat{f}_{\mathrm{ERM}}$ is an ERM over $\widetilde{\mathcal F}_N$; the added coordinate is not used by the estimator.
Moreover, we have
\[
    \|\widetilde{f}-g_0\|_{L^2(P_W)}^2
    =\E_{f_0,\bX,\bY,x}[(f(Z)-f_0(x))^2]
    =R_N(f),
    \qquad f\in\mathcal F_N,
\]
and hence
\[
    \inf_{\widetilde{f}\in\widetilde{\mathcal F}_N}\|\widetilde{f}-g_0\|_{L^2(P_W)}^2
    =\inf_{f\in\mathcal F_N}R_N(f).
\]
Taking suprema over the full product space gives $\|\widetilde{f}-\widetilde g\|_\infty=\|f-g\|_\infty$, so we have
\[
    \mathcal N(\delta,\widetilde{\mathcal F}_N,\|\cdot\|_\infty)
    =\mathcal N(\delta,\mathcal F_N,\|\cdot\|_\infty)
    .
\]

We apply \citet[Theorem~2.6]{hayakawa2020minimax} with $n=T$, $F=B$, and $\sigma=\sigma_\xi$, using the extension of this result from uniform design to an arbitrary design law and replacing the Lebesgue $L^2$-norm by $L^2(P_W)$.
Their proof in Appendix~B.1 uses only i.i.d.\ sampling, independent Gaussian noise, uniform boundedness of the target and candidates, and a supremum-norm covering; the argument therefore applies to $P_W$ with the same form of bound.
The same finite-net argument, with the entropy factor replaced by $1+\log\mathcal N(\delta,\mathcal F_N,\|\cdot\|_\infty)$, removes their technical lower-bound condition on the covering entropy.
If $\sigma_\xi=0$, the noise term vanishes and the same bound follows; if the covering number is infinite, the claimed bound is vacuous.
Consequently, with $\mathcal V$ defined as in the proposition, we have
\[
    \E_{\cD_T}\left[\|\widetilde{\hat{f}}_{\mathrm{ERM}}-g_0\|_{L^2(P_W)}^2\right]
    \le4\inf_{f\in\mathcal F_N}R_N(f)+C\left[\frac{\mathcal V}{T}+(B+\sigma_\xi)\delta\right]
    .
\]
By the risk identity above, the left-hand side equals $\overline{R}(\hat{f}_{\mathrm{ERM}})$, which proves the claim.
\hfill\qedsymbol

\subsection{Proofs of Theorem \ref{thm:main} and Corollary~\ref{cor:main}}\label{subsec:proof-main}

Throughout this proof, assume $T\ge N$.

For $f_{\btheta}\in\cF_N$, define
\[
    \mathcal E_{\mathrm{app}}(f_{\btheta})
    =\E_{f_0,\bX,\bY,x}|f_{\btheta}(Z)-\hat{f}_{\mathrm{Lep}}(x)|^2.
\]
Using $\widetilde{f}_{\mathrm{TF}}\in\cF_N$ and $(a+b)^2\le 2a^2+2b^2$, we have
\[
    \inf_{f\in\cF_N}R_N(f)\le R_N(\widetilde{f}_{\mathrm{TF}})
    \le 2\mathcal E_{\mathrm{app}}(\widetilde{f}_{\mathrm{TF}})+2R_N(\hat{f}_{\mathrm{Lep}})
    \lesssim\frac{1}{N}+\left(\frac{\log(eN)}{N}\right)^{\frac{2s}{2s+1}}
    ,
\]
where $\mathcal E_{\mathrm{app}}(\widetilde{f}_{\mathrm{TF}})\lesssim N^{-1}$ and $R_N(\hat{f}_{\mathrm{Lep}})\lesssim(\log(eN)/N)^{\frac{2s}{2s+1}}$ follow from Theorems~\ref{thm:consistency} and~\ref{thm:global-adaptive-s}, respectively.
By the parameter count in Proposition~\ref{prop:covering} and \eqref{eq:size-final}, the number of parameters of $\cF_N$ satisfies $P\lesssim N^{3/2}(\log(eN))^{3}$.
The constants $C_{\mathrm{cov},1}$ and $C_{\mathrm{cov},2}$ in Proposition~\ref{prop:covering} are polynomially bounded in $N$.
Since $L$ is fixed, we have
\[
    \log(C_{\mathrm{cov},L}\vee1)
    \le\log(C_{\mathrm{cov},2}\vee1)+\log L+(L-1)\log(C_{\mathrm{cov},1}\vee1)
    \lesssim\log(eN).
\]
Using \eqref{eq:covering-bound} and $T\ge N$, we have
\begin{align*}
    \log\cN\big(1/T,\cF_N,\|\cdot\|_\infty\big)
    &\le P\log\big(1+2B_\theta C_{\mathrm{cov},L} T\big)\\
    &\le P\big(\log 3+\log(B_\theta\vee1)+\log(C_{\mathrm{cov},L}{\vee 1})+\log T\big)\\
    &\lesssim{N^{3/2}(\log(eN))^{3}\log(eT)}
    ,
\end{align*}
where the last inequality follows from $\log(B_\theta\vee1)\le\log(B_\theta\vee R_{\mathrm{act}})\lesssim\log(eN)$.

Proposition~\ref{prop:oracle-inequality} with $B=B_f$ and $\delta=1/T$ gives
\begin{align*}    
    \overline{R}\big(\hat{f}_{\mathrm{ERM}}\big)
    &\lesssim\frac{1}{N}+\left(\frac{\log(eN)}{N}\right)^{\frac{2s}{2s+1}}+\frac{1+{N^{3/2}(\log(eN))^{3}}\log(eT)}{T}+\frac{1}{T}\\
    &\lesssim\left(\frac{\log(eN)}{N}\right)^{\frac{2s}{2s+1}}+\frac{{N^{3/2}(\log(eN))^{3}}\log(eT)}{T}
    ,
\end{align*}
where the last inequality follows since $1/T\le 1/N\le(\log(eN)/N)^{2s/(2s+1)}$.
In particular, since $T\ge N\ge N_{0}\ge3$, we have
\[
    \overline{R}\big(\hat{f}_{\mathrm{ERM}}\big)
    \lesssim\left(\frac{\log N}{N}\right)^{\frac{2s}{2s+1}}+\frac{{N^{3/2}(\log N)^{3}}\log T}{T}
    .
\]
This proves Theorem~\ref{thm:main} for some constant $C_{\mathrm{main}}>0$.

For Corollary~\ref{cor:main}, if $T\ge T_0:={N^{5/2}(\log N)^{5}}$, use the fact that $t\mapsto\log t/t$ is decreasing for $t\ge e$:
\[
    \frac{{N^{3/2}(\log N)^{3}}\log T}{T}
    \le\frac{{N^{3/2}(\log N)^{3}}\log T_0}{T_0}
    \lesssim\frac{1}{N\log N}
    \le\left(\frac{\log N}{N}\right)^{2s/(2s+1)}
\]
for sufficiently large $N$.
\hfill\qedsymbol

\section{Proofs of the Minimax and Affine Lower Bounds}
\label{icl:app:proofs}

\subsection{Bump Constructions}\label{icl:app:benchmark-proof}

Throughout this section, fix a nonnegative function $\psi\in C_c^\infty((0,1))$ with $\|\psi\|_{L^{2}([0,1])}=1$, and use $1/\infty=0$.
For an integer $m\ge1$, write $\psi_{m,j}(x)=\psi(mx-j+1)$ and $G_{m,c}=\sum_{j=1}^m c_j\psi_{m,j}$, where $c\in\R^m$.

\begin{lemma}[Besov scaling of disjoint bumps]
\label{icl:lem:bump}
Let $s>0$ and $1\le p,q\le\infty$.
There is a constant $C_{\mathrm{bump}}>0$, depending only on $(s,p,q,\psi)$ and the fixed difference order in the Besov norm, such that
\begin{equation}
 \|G_{m,c}\|_{\cB^s_{p,q}([0,1])}
 \le C_{\mathrm{bump}}m^{s-1/p}\|c\|_{\ell^p},
 \qquad
 \|G_{m,c}\|_\infty
 \le \|\psi\|_\infty\|c\|_{\ell^\infty}.
 \label{icl:eq:bump-scaling}
\end{equation}
\end{lemma}

\begin{proof}
Let $k>s$ be the integer difference order, and extend $G_{m,c}$ by zero to $\widetilde G_{m,c}$ on $\R$.
The smoothness of the bumps and the disjointness of their supports give $\|\widetilde G_{m,c}^{(\ell)}\|_p =m^{\ell-1/p}\|\psi^{(\ell)}\|_p\|c\|_{\ell^p}$ for every integer $\ell\ge0$.
This identity also holds for $p=\infty$.
Combining the bounds $\|\Delta_h^k\widetilde G_{m,c}\|_p\le2^k\|\widetilde G_{m,c}\|_p$ and $\|\Delta_h^k\widetilde G_{m,c}\|_p \le |h|^k\|\widetilde G_{m,c}^{(k)}\|_p$, and restricting to the admissible domain in $[0,1]$, yields
\begin{equation}
 \omega_k(G_{m,c},t)_p
 \le C_\psi m^{-1/p}\|c\|_{\ell^p}\min\{1,(mt)^k\}.
 \label{icl:eq:bump-modulus}
\end{equation}
For $q<\infty$, splitting the Besov integral at $t=m^{-1}$ gives
\[
 |G_{m,c}|_{\cB^s_{p,q}}^q
 \le C_\psi^q m^{-q/p}\|c\|_{\ell^p}^q
 \left(m^{kq}\int_0^{1/m}t^{(k-s)q}\frac{dt}{t}
       +\int_{1/m}^\infty t^{-sq}\frac{dt}{t}\right)
 \lesssim m^{(s-1/p)q}\|c\|_{\ell^p}^q.
\]
For $q=\infty$, take the supremum in \eqref{icl:eq:bump-modulus}.
The $L^p$ term is bounded by the same order since $m\ge1$; the envelope bound follows from disjointness.
\end{proof}

All the task distributions below are built from a common family of bump functions, indexed by the resolution, sparsity level, and amplitude.
For an integer $1\le K\le m$, an amplitude $\lambda>0$, a set $S\subseteq[m]$ of cardinality $K$, and signs $\varepsilon_j\in\{-1,1\}$ for $j\in S$, write
\[
 G_{S,\varepsilon}=\lambda\sum_{j\in S}\varepsilon_j\psi_{m,j}
 =G_{m,c},\qquad c_j=\lambda\varepsilon_j\mathbf 1\{j\in S\}.
\]

Since $\|c\|_{\ell^p}=\lambda K^{1/p}$ and $\|c\|_{\ell^\infty}=\lambda$, Lemma~\ref{icl:lem:bump} gives $\|G_{S,\varepsilon}\|_{\cB^s_{p,q}} \le C_{\mathrm{bump}}\,\lambda K^{1/p}m^{s-1/p}$ and $\|G_{S,\varepsilon}\|_\infty=\lambda\|\psi\|_\infty$.
The family is therefore admissible as soon as
\begin{equation}
 \lambda\le a
 \qquad\text{and}\qquad
 \lambda K^{1/p}m^{s-1/p}\le a ,
 \label{icl:eq:admissibility}
\end{equation}
for a constant $a>0$ fixed in each proof below, chosen so that $C_{\mathrm{bump}}a\le M_f$ and $a\|\psi\|_\infty\le B_f/2$.
The first condition constrains the height alone, while the second is a constraint on the product $\lambda K^{1/p}$, which governs the trade-off between the height and number of bumps.

The three choices below use the Besov budget up to a constant factor, in the sense that $\lambda K^{1/p}m^{s-1/p}\asymp a$.
The \emph{dense} family takes $K=m$ and $\lambda=am^{-s}$, so its envelope $am^{-s}\|\psi\|_\infty$ is bounded uniformly in the resolution for every $s>0$.
The \emph{single-bump} family takes $K=1$ and $\lambda=am^{1/p-s}$, so its envelope $am^{1/p-s}\|\psi\|_\infty$ remains bounded uniformly in $m$ only when $s\ge1/p$.
The \emph{intermediate} family takes $\lambda=a$ and $K=\lfloor m^{1-sp}\rfloor$, which is at least one precisely when $sp\le1$, and its envelope $a\|\psi\|_\infty$ does not depend on $m$ at all.
A sufficiently small fixed $a>0$ therefore places the dense and intermediate families in $\cB^s_{p,q}(M_f,B_f)$ uniformly in $m$, and the single-bump family as well once $s\ge1/p$.
Below $1/p$ the single-bump scaling violates the uniform boundedness constraint, and the intermediate family replaces it, which is the mechanism behind the two cases in the proof of Proposition~\ref{icl:prop:clipped}.

\subsection{The Classical Minimax Benchmark}
\label{icl:app:benchmark-assouad}

Fix $1\le p,q\le\infty$, $s>(1/p-1/2)_+$, and $M_f,B_f,\sigma_\xi>0$.
Assume $0<\mu_{\min}\le\mu_X\le\mu_{\max}<\infty$ on $[0,1]$.
All task distributions below are supported on $\cB^s_{p,q}(M_f,B_f)$, and constants may depend only on these fixed parameters.

\begin{proposition}[Minimax benchmark over task distributions]
\label{icl:prop:benchmark}
There is $c>0$ such that, for each $N\ge1$, a finitely supported task distribution $\Pi_N$ satisfies
\begin{equation}
 \overline R_{\Pi_N}(\hat f)\ge cN^{-2s/(2s+1)}
 \label{icl:eq:benchmark-known-prior}
\end{equation}
for every $T\ge0$ and every measurable estimator $\hat f$ learned from $\cD_T$, even if $\Pi_N$ is known to the estimator.
\end{proposition}

In particular, $\inf_{\hat f}\sup_\Pi\overline R_\Pi(\hat f) \ge cN^{-2s/(2s+1)}$ for all $N\ge1$ and $T\ge0$, with no architectural restriction on $\hat f$.

\begin{proof}
Choose a fixed $a>0$ such that $C_{\mathrm{bump}}a\le M_f$, $a\|\psi\|_\infty\le B_f/2$, and $a\le\sigma_\xi/(4\sqrt{\mu_{\max}})$.
Set $m=\lceil N^{1/(2s+1)}\rceil$.
For the dense family, write $f_{\boldsymbol{\varepsilon}}:=am^{-s}\sum_{j=1}^m\varepsilon_j\psi_{m,j}$, where $\boldsymbol{\varepsilon}\in\{-1,1\}^m$.
Let $\Pi_N=2^{-m}\sum_{\boldsymbol{\varepsilon}\in\{-1,1\}^m}\delta_{f_{\boldsymbol{\varepsilon}}}$.
Lemma~\ref{icl:lem:bump} ensures that this distribution is supported on the required class, independently of $T$.

Fix any estimator, allowing knowledge of $\Pi_N$ and independent randomization.
We may clip its output to $[-B_f,B_f]$: this cannot increase risk and makes the integrals below well defined.
Let $P_{\boldsymbol{\varepsilon}}$ be the test-context law conditional on the sign vector of the test task $\mathcal E=\boldsymbol{\varepsilon}$.
For neighboring vectors $\boldsymbol{\varepsilon},\boldsymbol{\varepsilon}'$ that differ only at coordinate $j$, Gaussian regression gives
\begin{equation}
 \operatorname{KL}(P_{\boldsymbol{\varepsilon}},P_{\boldsymbol{\varepsilon}'})
 =\frac{N}{2\sigma_\xi^2}
   \|f_{\boldsymbol{\varepsilon}}-f_{\boldsymbol{\varepsilon}'}\|_{L^2(\mu_X)}^2
 \le\frac{2Na^2\mu_{\max}}{\sigma_\xi^2}m^{-(2s+1)}
 \le\frac18.
 \label{icl:eq:benchmark-neighbor-kl}
\end{equation}
The law $Q_{N,T}$ of the training data and independent random seed is independent of $\mathcal E$.
Hence the joint conditional law of all observed information is $Q_{N,T}\otimes P_{\boldsymbol{\varepsilon}}$, whose total variation distance from $Q_{N,T}\otimes P_{\boldsymbol{\varepsilon}'}$ is at most $1/4$ by Pinsker's inequality.
Knowledge of $\Pi_N$ adds only a deterministic input, so this bound holds for every $T$.

For fixed training data, context, and seed, write $\hat g(x)=\hat f(\bX,\bY,x)$ and let $I_j=((j-1)/m,j/m)$.
Decode $\widehat{\mathcal E}_j=1$ if $\int_{I_j}\hat g(x)\psi_{m,j}(x)\mu_X(x)\,dx\ge0$, and $\widehat{\mathcal E}_j=-1$ otherwise.
Put $w_j=\int_{I_j}\psi_{m,j}(x)^2\mu_X(x)\,dx\ge\mu_{\min}/m$.
On $\{\widehat{\mathcal E}_j\ne\varepsilon_j\}$, the decoded sign implies $\varepsilon_j\int_{I_j}\hat g\psi_{m,j}\mu_X\le0$.
Since $f_{\boldsymbol{\varepsilon}}=a m^{-s}\varepsilon_j\psi_{m,j}$ on $I_j$, Cauchy--Schwarz yields
\begin{equation}
 \int_{I_j}|\hat g-f_{\boldsymbol{\varepsilon}}|^2\mu_X
 \ge a^2m^{-2s}w_j
 \ge a^2\mu_{\min}m^{-(2s+1)}
 \quad\text{on }\{\widehat{\mathcal E}_j\ne\varepsilon_j\}.
 \label{icl:eq:benchmark-decoding-loss}
\end{equation}
For each fixed choice of the other signs, the two testing error probabilities sum to at least $1-1/4=3/4$.
Averaging over the uniform sign vector therefore gives $2^{-m}\sum_{\boldsymbol{\varepsilon}}\Prob_{\boldsymbol{\varepsilon}}(\widehat{\mathcal E}_j\ne\varepsilon_j) \ge3/8$, where $\Prob_{\boldsymbol{\varepsilon}}$ also averages over the training data and randomization.
Integrating over the independent query and summing over $j$ gives
\[
 \overline R_{\Pi_N}(\hat f)
 =2^{-m}\sum_{\boldsymbol{\varepsilon}}\E_{\boldsymbol{\varepsilon}}
    \|\hat g-f_{\boldsymbol{\varepsilon}}\|_{L^2(\mu_X)}^2
 \ge\frac38a^2\mu_{\min}m^{-2s}
 \ge\frac38a^2\mu_{\min}2^{-2s}N^{-2s/(2s+1)},
\]
using $m\le2N^{1/(2s+1)}$.
This proves the claim uniformly in $T$ and the estimator, and hence the stated minimax consequence.
\end{proof}

The hard distribution may depend on $N$: this is a worst-case benchmark over task distributions, not a lower bound for every fixed $\Pi$.
It establishes optimality in the context size, but does not establish optimality of the sufficient pretraining budget.

\subsection{A Lower Bound for Clipped Affine In-Context Estimators}
\label{icl:app:clipped-proof}

A lower bound for an unclipped estimator need not survive clipping.
To handle it directly, let $G\sim N(0,1)$ and, for $B>0$ and $v\ge0$, write $H_v(u)=\E[\Clip_B(u+\sqrt v G)]$ and $c_G=\Prob(|G|\ge1)>0$.

\begin{lemma}[Gaussian noise after clipping]
\label{icl:lem:gaussian-clipping}
For every $\mu\in\R$ and $v\ge0$,
\begin{equation}
 \E[\Clip_B(\mu+\sqrt v G)^2]\ge c_G\min\{v,B^2\}.
 \label{icl:eq:clipping-noise-lower}
\end{equation}
Moreover, $H_v$ is $1$-Lipschitz.
\end{lemma}

\begin{proof}
For $v>0$, the Gaussian tail $\Prob(|\mu+\sqrt v G|>u)$ is even in $\mu$ and nondecreasing for $\mu\ge0$.
Indeed, its derivative is $v^{-1/2}\{\varphi((u-\mu)/\sqrt v) -\varphi((u+\mu)/\sqrt v)\}\ge0$ for $u,\mu\ge0$, where $\varphi$ is the standard Gaussian density.
Thus
\[
 \E[\Clip_B(\mu+\sqrt v G)^2]
 =\int_0^B2u\,\Prob(|\mu+\sqrt v G|>u)\,du
 \ge\E[\min\{vG^2,B^2\}]
 \ge c_G\min\{v,B^2\}.
\]
The case $v=0$ is immediate.
Finally, coupling the two expectations with the same $G$ and using the Lipschitz property of clipping gives $|H_v(u)-H_v(u')|\le|u-u'|$.
\end{proof}

\begin{proof}[Proof of Proposition~\ref{icl:prop:clipped}]
Recall $s_{\mathrm{lin}}=s-1/p+1/2$, which is positive on the stated range.
Constants may depend on the fixed class parameters and $\sigma_\xi$, but not on $N$, $T$, or the estimator.
We prove both cases from a single family, indexed by a sparsity level $K$ and an amplitude $\lambda$; the two cases differ only in how $K$ and $\lambda$ are chosen.
\paragraph{The task distribution.}
Choose $0<a\le\min\{1,M_f/C_{\mathrm{bump}},B_f/(2\|\psi\|_\infty)\}$, fix an integer $m\ge2$ and an integer $1\le K\le m/2$, and let $\lambda>0$ satisfy \eqref{icl:eq:admissibility}.
Draw $S\subseteq[m]$ uniformly among the subsets of cardinality $K$, draw the signs $\varepsilon_j\in\{\pm1\}$ independently and uniformly for $j\in S$, and let $\Pi_{m,K,\lambda}$ be the law of the function $G_{S,\varepsilon}$ of Section~\ref{icl:app:benchmark-proof}.
The bounds recorded there give $\|G_{S,\varepsilon}\|_\infty\le B_f/2\le B/2$ and $\|G_{S,\varepsilon}\|_{\cB^s_{p,q}}\le C_{\mathrm{bump}}a\le M_f$, so $\Pi_{m,K,\lambda}$ is admissible.
Each individual bump has energy $\tau^2:=\lambda^2/m$.

\paragraph{Conditional pointwise bound.}
Fix $\hat f\in\cF_{\mathrm{aff},B}$ and write $\hat g(x)=\hat f(\bX,\bY,x)$.
Conditional on $\cD_T$, $\bX$, and $x$, the coefficients $b$ and $w=(w_1,\ldots,w_N)$ are fixed because they do not depend on the fresh responses.
The test task still has law $\Pi_{m,K,\lambda}$, even if this law is known to the estimator.
For $x\in I_j:=((j-1)/m,j/m)$, put $t=\lambda\psi_{m,j}(x)\in[0,B/2]$, $h_j=\lambda(\psi_{m,j}(X_1),\ldots,\psi_{m,j}(X_N))^\top$, $d=w^\top h_j$, $v=\sigma_\xi^2\|w\|_2^2$, and $q_j=\|h_j\|_2^2/\sigma_\xi^2$.
These quantities depend neither on $S$ nor on the signs.
We claim that, with $c_*=c_G/8$,
\begin{equation}
 L(\cD_T,\bX,x)
 :=\E_{f_0\sim\Pi_{m,K,\lambda},\xi}
       [(\hat g(x)-f_0(x))^2\mid\cD_T,\bX,x]
 \ge c_*\frac{t^2}{m/K+q_j}.
 \label{icl:eq:clipped-pointwise-lower}
\end{equation}
The case $t=0$ is immediate; assume $t>0$.

Condition in addition on $S$ and on the signs $(\varepsilon_k)_{k\ne j}$.
Because $\hat f$ is affine in the responses, the contribution of the bumps carried by the intervals $I_k$, $k\ne j$, to $\sum_i w_iY_i$ is then a fixed number, which we absorb into the intercept and still denote by $b$.
The raw prediction is therefore Gaussian with variance $v$ and mean $b+\varepsilon_j d$ when $j\in S$, and mean $b$ when $j\notin S$.
Recall that $\Pr(j\in S)=K/m$ and that, given $j\in S$, the sign $\varepsilon_j$ is uniform.

If $|d|\le t/2$, condition on any $S$ containing $j$.
The raw predictions under $\varepsilon_j=\pm1$ are Gaussian with means $b\pm d$ and common variance $v$, while the targets are $\pm t$.
By Jensen's inequality, their risks are at least $e_+^2$ and $e_-^2$, where $e_+=H_v(b+d)-t$ and $e_-=H_v(b-d)+t$.
Lemma~\ref{icl:lem:gaussian-clipping} implies $|e_+-e_-|\ge2t-2|d|\ge t$, whence $e_+^2+e_-^2\ge t^2/2$.
The two signs are equiprobable, so the conditional risk given such an $S$ is at least $t^2/4$, uniformly in $b$ and in the signs of the other bumps.
Averaging over $S$ gives $L(\cD_T,\bX,x)\ge Kt^2/(4m)\ge c_*t^2/(m/K+q_j)$.
This includes $v=0$ and arbitrary $b$.

If $|d|>t/2$, then $q_j>0$ and $d^2\le vq_j$ by Cauchy--Schwarz, hence $v>t^2/(4q_j)$.
Condition now on any $S$ not containing $j$.
The target at $x$ is zero, while the raw prediction is Gaussian with variance $v$ and an arbitrary mean.
Such $S$ have probability $1-K/m\ge1/2$, so Lemma~\ref{icl:lem:gaussian-clipping} gives
\[
 L(\cD_T,\bX,x)
 \ge\frac{c_G}{2}\min\{v,B^2\}
 \ge\frac{c_G}{2}\min\left\{\frac{t^2}{4q_j},B^2\right\}
 \ge\frac{c_Gt^2}{8(1+q_j)}
 \ge c_*\frac{t^2}{m/K+q_j}.
\]
Here both terms in the minimum are at least $t^2/[4(1+q_j)]$ because $t\le B$, and the last step uses $m/K\ge1$.
This proves \eqref{icl:eq:clipped-pointwise-lower} in both cases.

\paragraph{Averaging.}
The quantity $q_j$ does not depend on the query within $I_j$.
Integrating \eqref{icl:eq:clipped-pointwise-lower} over the uniform query gives conditional risk at least $c_*\sum_{j=1}^m\tau^2/(m/K+q_j)$, since $\int_{I_j}t^2\,dx=\tau^2$ for every $j$.
Under the uniform test design, $\E_{\bX}q_j=N\tau^2/\sigma_\xi^2$.
Convexity of $u\mapsto(m/K+u)^{-1}$ and Jensen's inequality yield
\begin{equation}
 \overline R_{\Pi_{m,K,\lambda}}(\hat f)
 \ge c_*\frac{m\tau^2}{m/K+N\tau^2/\sigma_\xi^2}
 = c_*\frac{\lambda^2}{m/K+N\lambda^2/(m\sigma_\xi^2)} .
 \label{icl:eq:clipped-mixture-risk-lower}
\end{equation}
This argument holds for every realized training sample, with no restriction on $T$.

\paragraph{Case $s>1/p$: a single bump.}
Take $K=1$ and $\lambda=am^{1/p-s}$.
Both conditions in \eqref{icl:eq:admissibility} hold, the first because $m^{1/p-s}\le1$ when $s\ge1/p$ and the second with equality.
Here $\tau^2=a^2m^{-2s_{\mathrm{lin}}}$ and \eqref{icl:eq:clipped-mixture-risk-lower} reduces to $c_*m\tau^2/(m+N\tau^2/\sigma_\xi^2)$.
Set $m_N=\max\{2,\lceil N^{1/(2s_{\mathrm{lin}}+1)}\rceil\}$.
Since $Nm_N^{-(2s_{\mathrm{lin}}+1)}\le1$ and $m_N\le2N^{1/(2s_{\mathrm{lin}}+1)}$,
\[
 \overline R_{\Pi_N}(\hat f)
 \ge\frac{c_*a^2m_N^{-2s_{\mathrm{lin}}}}
 {1+(a^2/\sigma_\xi^2)Nm_N^{-(2s_{\mathrm{lin}}+1)}}
 \ge\frac{c_*a^2 2^{-2s_{\mathrm{lin}}}}{1+a^2/\sigma_\xi^2}
       N^{-2s_{\mathrm{lin}}/(2s_{\mathrm{lin}}+1)}.
\]

\paragraph{Case  $1/p-1/2<s\le1/p$: the intermediate family.}
When $s<1/p$, the preceding single-bump scaling is no longer admissible, since its height grows with $m$ and eventually exceeds the envelope.
We instead keep the height fixed and allow the number of bumps to increase.
This construction also covers the boundary case $s=1/p$.
Take $\lambda=a$ and $K=\lfloor m^{1-sp}\rfloor$, which is at least $1$ precisely because $sp\le1$, and at most $m/2$ once $m\ge2^{1/(sp)}$; note that $sp>1-p/2>0$ for $p<2$, so this threshold depends only on $s$ and $p$.
The first condition in \eqref{icl:eq:admissibility} is immediate and the second holds because $K^{1/p}\le m^{(1-sp)/p}=m^{1/p-s}$.
Moreover $K\ge m^{1-sp}/2$, hence $m/K\le2m^{sp}$, and \eqref{icl:eq:clipped-mixture-risk-lower} gives
\[
 \overline R_{\Pi_{m,K,a}}(\hat f)
 \ge c_*\frac{a^2}{2m^{sp}+(a^2/\sigma_\xi^2)N/m}.
\]
Set $m_N=\max\{2,\lceil 2^{1/(sp)}\rceil, \lceil N^{1/(sp+1)}\rceil\}$.
Then $m_N^{sp}\le\bigl(cN^{1/(sp+1)}\bigr)^{sp}$ and $N/m_N\le N^{sp/(sp+1)}$ for a constant $c$ depending only on $s$ and $p$, so both terms in the denominator are of order $N^{sp/(sp+1)}$ and
\[
 \overline R_{\Pi_N}(\hat f)
 \ge c'\,N^{-sp/(sp+1)}
\]
for a constant $c'>0$ depending only on the fixed class parameters, $\sigma_\xi$, $s$ and $p$.

\paragraph{Conclusion.}
In both cases the same $\Pi_N$ works for every $T$ and every clipped affine rule, even when $\Pi_N$ is known.
Taking the infimum over such rules and the supremum over admissible task distributions proves the stated bound with $\alpha(s,p)$ as defined.
Finally, $\alpha(s,p)<2s/(2s+1)$ throughout the stated range: in the first case because $u\mapsto2u/(2u+1)$ is increasing and $s_{\mathrm{lin}}<s$ for $p<2$, and in the second because $u\mapsto u/(u+1)$ is increasing and $sp<2s$ for $p<2$.
\end{proof}

\begin{remark}
The two cases meet at $s=1/p$.
There $sp=1$, so $K=\lfloor m^0\rfloor=1$ and the intermediate family reduces to the single bump of the first case, while both exponents equal $1/2$.
\end{remark}

\section{Simulation Details}\label{app:simulation}

This appendix describes the synthetic task distribution, the learned and classical estimators, and three complementary evaluations: overall prediction MSE, local prediction MSE, and response-influence distance.
The latter two analyses use the same pretrained checkpoints and heterogeneous test tasks, but examine different aspects of the estimators' behavior across locations with different local fine-scale structure.

\subsection{Task Distribution}\label{app:simulation-task-dgp}

\paragraph{Sampling and observation model.}
Within each task, the context covariates are sampled independently from the uniform distribution on $[0,1]$.
Query locations are sampled independently from the same distribution during pretraining and validation, whereas predictions on the final test set are evaluated on the deterministic $128$-point midpoint grid described in Appendix~\ref{app:simulation-evaluation}.
The context responses are generated as $Y_i=f_0(X_i)+\xi_i$, where the noise variables are drawn independently with $\xi_i\sim N(0,0.15^2)$.

\paragraph{Wavelet representation and active resolution levels.}
We generate the regression function $f_0$ from a finite periodized Daubechies-8 (\texttt{db8}) wavelet expansion.
Let $\phi_{j,k}$ and $\psi_{j,k}$ denote the corresponding scaling and wavelet functions.
The generated functions take the form
\[
    f_0(x)
    =\sum_{k=0}^{15}c_k\phi_{4,k}(x)
    +\sum_{j\in\mathcal{J}}\sum_{k=0}^{2^{j}-1}w_{j,k}\psi_{j,k}(x)
    .
\]
The coarse coefficients $c_k$ are randomly generated, while the detail coefficients $w_{j,k}$ are sparse and spatially concentrated around a small number of randomly chosen locations.
Their magnitudes decay proportionally to $2^{-j/4}$ as the resolution level increases.
This scaling is motivated by the wavelet characterization of $\cB^{3/4}_{1,\infty}$ and produces functions with localized fine-scale irregularities.

We consider two task distributions.
For \emph{heterogeneous} tasks, detail coefficients are active at levels $\mathcal{J}=\{4,\ldots,8\}$, allowing localized structure at relatively fine scales.
For the \emph{smooth} control, we use only $\mathcal{J}=\{4,5,6\}$, so that the generated functions are dominated by coarser-scale variation.
Apart from this difference, the two regimes use the same generation mechanism.

\paragraph{Sparse locations and coefficient sampling.}
To generate the spatially localized coefficients, we sample $K\in\{3,4\}$ uniformly and draw anchor proposals from $\operatorname{Unif}[0.1,0.9]$, seeking a separation of at least $0.12$ from previously chosen anchors.
The procedure makes at most $200$ proposals per anchor and retains the final proposal if none satisfies the separation target.
The $16$ coarse coefficients are sampled as independent $Z_{k}\sim N(0,1)$ and initially normalized to $c_{k}^{(0)}=0.25Z_{k}/\sum_{l=0}^{15}|Z_{l}|$.
For each active detail level $j$, we associate wavelet index $k$ with the periodic center $(k+15/2)/2^{j}\pmod 1$ and activate the index closest in circular distance to each anchor; duplicate indices are counted only once.
On the resulting active set $I_{j}$, we draw the signs $S_{j,k}\in\{-1,1\}$ independently with equal probability and draw the magnitudes according to $V_{j,k}\sim\operatorname{Unif}[0.5,1.5]$.
Writing $U_{j,k}=S_{j,k}V_{j,k}$ for $k\in I_{j}$ and $U_{j,k}=0$ otherwise, the initial detail coefficients are
\[
    w_{j,k}^{(0)}
    =0.75a_{j}2^{-j/4}\frac{U_{j,k}}{\sum_{l=0}^{2^{j}-1}|U_{j,l}|}
    ,
\]
where $(a_{4},a_{5},a_{6},a_{7},a_{8})=(0.5,0.6,0.7,0.8,0.8)$.
In smooth-control tasks, levels $7$ and $8$ are set to zero; level $9$ is inactive in both regimes.
All coefficients are then multiplied by $1.25$.

All generated functions are rescaled when necessary so that $|f_0(x)|\le5$ holds.
If necessary, an additional common factor is then applied to all coefficients so that the maximum absolute reconstructed value on the numerical grid is at most $5$.

\paragraph{Numerical function evaluation.}
The periodized \texttt{db8} scaling and wavelet atoms are constructed using \texttt{PyWavelets} \texttt{wavefun(level=8)}, sampled on an $8{,}192$-point periodic grid.
Function values at arbitrary context or query locations are obtained by periodic linear interpolation of this grid, and the bound $B_{f}=5$ is enforced using its grid maximum.
The coefficients used for the local fine-scale-energy diagnostic in Appendix~\ref{app:simulation-fine-energy} are the final coefficients after both scaling steps.
During pretraining, heterogeneous and smooth tasks are sampled with probabilities $0.75$ and $0.25$, respectively.
We emphasize that these synthetic distributions are finite-resolution constructions designed to probe spatial adaptation, and they should not be interpreted as sampling from the entire Besov ball.

\subsection{Neural Estimators and Pretraining}\label{app:simulation-neural}

\paragraph{TF (3 blocks).}
The model has $L=3$, $d_e=32$, $d_{\mathrm{ff}}=128$, and six full-width softmax attention heads per block, followed by a bias-free ReLU feed-forward layer, with residual connections.
A fixed embedding uses $N$ data tokens, six indexed auxiliary tokens, and one output token; it includes the query location, clipped responses, type indicators, and a constant coordinate, but no positional encoding of context order.
Responses are clipped at $5+0.15\sqrt{6\log(eN)}$, and block outputs are clipped at $R_{\mathrm{act}}=32$.
The second coordinate of the final output token is read and clipped to $[-5,5]$.
Training uses a straight-through derivative for block clipping.
There is no layer normalization or dropout.
This $79{,}872$-parameter model is trained from random initialization.

To specify the embedding precisely, let $e_{1},\ldots,e_{32}$ denote the standard basis of $\R^{32}$ and set $B_{Y}(N)=5+0.15\sqrt{6\log(eN)}$.
The initial tokens of TF (3 blocks) are
\begin{align*}
    h_{i}^{(0)}&=xe_{1}+X_{i}e_{2}+\Clip_{B_{Y}(N)}(Y_{i})e_{3}+e_{16}+e_{18}
    ,\quad i\in[N]
    ,\\
    h_{N+j}^{(0)}&=je_{1}+e_{9+j}+e_{18},\quad j\in[6]
    ,\\
    h_{N+7}^{(0)}&=e_{17}+e_{18}
    .
\end{align*}
All unspecified coordinates are zero.
The six auxiliary tokens are indexed but are not assigned prespecified bandwidths or Lepski comparisons; their role is learned from data.
The final prediction is $\Clip_{5}([H^{(3)}]_{2,N+7})$.

\paragraph{Multiscale MLP.}
This reference model computes Gaussian NW estimates at $12$ fixed, geometrically spaced bandwidths from $0.004$ to $0.36$.
A ReLU network with dimensions $62\to64\to64\to12$ produces softmax weights for their convex combination.
Its engineered inputs summarize cross-scale differences, noise-standardized differences, local response variation, local covariate displacements, bandwidth-dependent sample sizes, the query location, and $N$.
The known noise standard deviation is used to construct these features.
The output is clipped to $[-5,5]$.
Thus, it supplies multiscale smoothing explicitly rather than learning this computation from the raw prompt alone.

Let $h_{b}$ ($b\in[12]$) be geometrically spaced between $0.004$ and $0.36$.
Writing the unnormalized Gaussian weights as $\omega_{b,i}(x)$, we define
\begin{align*}
    &\omega_{b,i}(x)
    =\exp\left(-\frac{(X_{i}-x)^{2}}{2h_{b}^{2}}\right)
    ,\qquad
    a_{b,i}(x)
    =\frac{\omega_{b,i}(x)}{\sum_{l=1}^{N}\omega_{b,l}(x)}
    ,\qquad
    m_{b}(x)
    =\sum_{i=1}^{N}a_{b,i}(x)Y_{i}
    ,\\
    &v_{b}(x)
    =\max\left\{0,\sum_{i=1}^{N}a_{b,i}(x)Y_{i}^{2}
    -m_{b}(x)^{2}\right\}
    ,
    d_{b}(x)
    =\sum_{i=1}^{N}a_{b,i}(x)(X_{i}-x)
    ,
    s_{b}(N)
    =\frac{0.15}{\sqrt{\max\{2\sqrt{\pi}Nh_{b},1\}}}
    .
\end{align*}
Its $62$ features consist of five $12$-vectors with respective entries
\[
    m_{b}-m_{12}
    ,\qquad
    \Clip_{30}\left(\frac{m_{b}-m_{12}}{s_{b}(N)}\right)
    ,\qquad
    \sqrt{v_{b}+10^{-6}}
    ,\qquad
    \frac{\log(1+Nh_{b})}{5}
    ,\qquad
    \frac{d_{b}}{h_{b}}
    ,
\]
and the two scalars $x$ and $\log(N)/6$.
The $62\to64\to64\to12$ ReLU MLP maps these features to softmax weights over the $12$ Gaussian NW predictions.
The comparator uses the known noise standard deviation $\sigma=0.15$ to normalize cross-scale differences explicitly.

\paragraph{Optimization and model selection.}
Each model is trained once, with weights shared across all $N$ and both regimes, using squared loss against an independently noisy query response.
Each update samples $N$ uniformly from $\{32,64,128,256\}$ and generates a fresh batch of $64,64,32,16$ functions, respectively, with one context and one uniform query per function.
We use AdamW with $(\beta_1,\beta_2)=(0.9,0.999)$, $\epsilon=10^{-8}$, weight decay $10^{-4}$, and gradient-norm clipping at $1$.
An initial $400$-update linear warm-up reaches $4\times10^{-4}$, followed by cosine decay to $2\times10^{-5}$.
TF (3 blocks) completes $192{,}000$ updates under this schedule; training then resumes from the saved model, optimizer, and random states for another $192{,}000$ updates at constant learning rate $2\times10^{-5}$.
The checkpoint at $336{,}000$ updates minimizes noisy validation MSE among the prespecified milestones $192{,}000$, $240{,}000$, $288{,}000$, $336{,}000$, and $384{,}000$.
Training continues beyond the selected checkpoint.
Validation uses $128$ fixed tasks per $N$, $16$ random queries per task, and equal weight for each $N$.
Multiscale MLP completes $24{,}000$ updates with the warm-up/cosine schedule and uses its validation-selected $23{,}000$-update checkpoint.
By their selected checkpoints, the models had been trained on $14{,}791{,}040$ and $1{,}017{,}280$ fresh functions, respectively.
Thus, this comparison does not use matched training budgets.

The two TF (3 blocks) training phases use an NVIDIA A100-SXM4-40GB and an NVIDIA L4, respectively, with approximately $4.3$ and $4.4$ hours of active training.
These computational details pertain to the training protocol, rather than to either of the two subsequent evaluation procedures.

\subsection{Classical Estimators and Tuning}\label{app:simulation-classical}

The NW estimators use normalized weights $w_{i,h}(x)\propto K((X_i-x)/h)$ with the biweight kernel $K(u)=(1-u^2)^2\mathbf{1}\{|u|\le1\}$.
Global NW uses a single validation-selected bandwidth for each $N$.
Taskwise NW instead minimizes leave-one-out squared error on the $N$ observed pairs, with clipped predictions, and uses the selected bandwidth for every query in that task.
In the case of an exact tie, the smaller bandwidth is selected.
For each candidate bandwidth $h$, define its unnormalized denominator $D_{h}(x)=\sum_{i=1}^{N}K((X_{i}-x)/h)$.
A candidate is \emph{valid} at $x$ if $D_{h}(x)>10^{-12}$.
When the unnormalized denominator is at most $10^{-12}$, NW uses the nearest observed response, averaging the responses of observations tied for the smallest distance; the held-out pair is also excluded from this fallback during cross-validation.

Lepski's method selects the largest valid bandwidth whose estimate $\widehat m_h(x)$ satisfies
\begin{align*}
    |\widehat m_h(x)-\widehat m_\eta(x)|
    \le A_N\sqrt{2\log(m_N+1)(\widehat v_h(x)+\widehat v_\eta(x))}
    \quad\text{for every smaller valid }\eta
    ,
\end{align*}
where $m_N$ is the number of candidate bandwidths and $\widehat v_h(x)=\widehat\sigma^2\sum_iw_{i,h}(x)^2$.
Let $\Delta_{i}=Y_{(i+1)}-Y_{(i)}$ denote the adjacent response differences after sorting by $X$.
The noise standard deviation is estimated by
\[
    \widehat\sigma
    =\max\left\{10^{-8},
    \frac{\operatorname{MAD}(\Delta)}
    {\sqrt{2}\Phi^{-1}(3/4)}\right\}
    ,
\]
where $\operatorname{MAD}(\Delta)=\operatorname{median}_{i}|\Delta_{i}-\operatorname{median}_{l}\Delta_{l}|$ and $\Phi$ is the standard normal CDF.
The denominator provides the usual Gaussian calibration for the MAD of differences of independent noise terms.
Invalid candidates are omitted from these comparisons rather than imputed.

The largest bandwidth in each candidate grid is $8$.
Since $X_{i},x\in[0,1]$, the biweight kernel gives $D_{8}(x)\ge N(1-8^{-2})^{2}>10^{-12}$.
Thus, this bandwidth is always valid, ensuring that the Lepski selector has at least one valid candidate.
This practical normalized-NW selector differs from the kernel estimator in the theoretical construction.

RBF-KRR uses $K_\ell(u,v)=\exp\{-(u-v)^2/(2\ell^2)\}$ and solves $(\mathbf K_\ell+\alpha I)a=Y$, without multiplying $\alpha$ by $N$.
Its bandwidth and penalty, as well as the global NW bandwidth and $A_N$, are selected on held-out noisy validation data and frozen before final testing.
All final predictions are clipped to $[-5,5]$.

The three biweight methods (global NW, taskwise LOOCV NW, and Lepski) use the same ordered candidate grid at each context length.
Table~\ref{tab:sim-baseline-calibration} records its size $m_{N}$ and minimum $h_{\min}$, together with the separately calibrated global NW bandwidth, Lepski threshold multiplier, and RBF-KRR settings.
The complete stored grids, rather than interpolations between the displayed endpoints, are used in evaluation.

\begin{table}[t]
    \centering
    \caption{Frozen baseline calibration for each context length.
    The strictly increasing biweight bandwidth grid contains $m_{N}$ candidates, from $h_{\min}$ to $8$; the complete stored grid, rather than an interpolated approximation, is used in evaluation.
    Global NW and Lepski use $h_{\mathrm{glob}}$ and $A_{N}$, respectively, selected using noisy validation data.
    RBF-KRR uses the selected length scale $\ell_{N}$ and penalty $\alpha_{N}$, with $K_{\ell}+\alpha_{N}I$ (not $K_{\ell}+N\alpha_{N}I$).}
    \label{tab:sim-baseline-calibration}
    \small
    \setlength{\tabcolsep}{8pt}
    \begin{tabular}{rrrrrrr}
        \toprule
        $N$ & $m_{N}$ & $h_{\min}$ & $h_{\mathrm{glob}}$ & $A_{N}$ & $\ell_{N}$ & $\alpha_{N}$ \\
        \midrule
        $32$  & $41$ & $0.034889$ & $8.000000$ & $5.271919$ & $0.015$ & $1.0$ \\
        $64$  & $44$ & $0.020152$ & $0.867439$ & $6.177994$ & $0.015$ & $1.0$ \\
        $128$ & $54$ & $0.005715$ & $0.030061$ & $0.572356$ & $0.015$ & $1.0$ \\
        $256$ & $58$ & $0.003196$ & $0.019332$ & $0.434912$ & $0.015$ & $0.1$ \\
        \bottomrule
    \end{tabular}
\end{table}
These calibrations are frozen before the $384$-task test sets are evaluated.

\subsection{Overall Prediction MSE}
\label{app:simulation-evaluation}

The overall-risk experiment in Figure~\ref{fig:simulation-risk} compares all six methods across the four context lengths, separately for heterogeneous and smooth-control tasks.
For each task, it averages the prediction error over all $128$ query locations, without stratification by local structure.
For each $N$ and each regime, we draw $F=384$ fresh functions and contexts, independently across context lengths and task regimes, and evaluate all methods on the same tasks.
For a fixed estimator $g$, we report
\begin{align*}
    \widehat R_{N,\mathrm{test}}(g)
    =\frac1F\sum_{t=1}^{F}\frac1Q\sum_{r=1}^{Q}[g(X^{(t)},Y^{(t)},x_r)
    -f_0^{(t)}(x_r)]^2
    ,\qquad
    Q=128
    ,\qquad
    x_r
    =\frac{r-1/2}{Q}
    .
\end{align*}
This is a midpoint-grid approximation to noiseless prediction risk, conditional on the trained model.
Pointwise $95\%$ percentile intervals use $3{,}000$ bootstrap resamples of functions, keeping all queries of a function together and pairing resamples across methods.
No final-test outcomes enter checkpoint selection or tuning.

\subsection{Local Prediction MSE by Fine-Scale Energy}
\label{app:simulation-fine-energy}

Table~\ref{tab:simulation-fine-energy-mse} reports a complementary, within-task evaluation at $N=256$ on the same heterogeneous test tasks and selected estimators as Figure~\ref{fig:simulation-risk}.
Rather than averaging over every query point, we separate locations with strong (High) and weak (Low) fine-scale wavelet components.
The estimators receive neither the evaluation groups nor their construction at inference time.

\paragraph{Fine-scale component and local energy.}
For task $t$, let $w_{j,k}^{(t)}$ denote the final wavelet coefficients after the common $1.25$ multiplier and the possible envelope rescaling described in Appendix~\ref{app:simulation-task-dgp}.
We isolate the two finest active levels of a heterogeneous function by defining
\[
    g_t(u)
    =\sum_{j\in\{7,8\}}\sum_{k=0}^{2^{j}-1}w_{j,k}^{(t)}\psi_{j,k}(u)
    .
\]
For $x\in[0.15,0.85]$, its local root-mean-squared fine-scale energy is
\[
    H_t(x)
    =\left[16\int_{x-1/32}^{x+1/32}|g_t(u)|^{2}\mathrm{d}u\right]^{1/2}
    .
\]
The score measures the magnitude of the level-$7$ and level-$8$ components.
For numerical evaluation, $g_t$ is represented by periodic linear interpolation on the same $8{,}192$-point grid used to generate $f_0$.

\paragraph{High- and Low-energy query locations.}
Of the $128$ midpoint queries for a task, exactly $90$ lie in the interior interval $[0.15,0.85]$.
We rank these $90$ points by $H_t(x)$ and define $\mathcal{Q}_{t}^{\mathrm{High}}$ and $\mathcal{Q}_{t}^{\mathrm{Low}}$ as the sets of the $22$ highest-scoring and $22$ lowest-scoring locations, respectively.
Scores no greater than $10^{-12}\max\{1,\|g_t\|_{\infty}\}$ are set to zero before ranking.
Ties are resolved by independent, fixed random keys, with zero-based task index $t$.
Thus the two groups are disjoint and predictor-independent, and every method is evaluated on exactly the same group locations for a given task.
Smooth-control tasks have no level-$7$ or level-$8$ contributions, so this particular energy-based stratification is used only for heterogeneous tasks.
At $N=256$, the mean energy scores over the selected High and Low locations are $0.33454$ and $7.86\times10^{-7}$, respectively.

\paragraph{Group-specific prediction risk.}
For estimator $m$ and group $\mathcal{A}\in\{\mathrm{High},\mathrm{Low}\}$, the reported quantity is
\begin{align*}
    \widehat R_{\mathcal{A}}(m)
    &=\frac{1}{F}\sum_{t=1}^{F}\frac{1}{|\mathcal{Q}_{t}^{\mathcal{A}}|}\sum_{x\in\mathcal{Q}_{t}^{\mathcal{A}}}\left[\widehat f_{m}(\bX^{(t)},\bY^{(t)},x)-f_{0}^{(t)}(x)\right]^{2}
    .
\end{align*}
where $F=384$ and $|\mathcal{Q}_{t}^{\mathcal{A}}|=22$.
As in Appendix~\ref{app:simulation-evaluation}, these are squared prediction errors relative to noiseless function values, averaged first across the selected query locations within a task and then equally across tasks.
All six methods retain their previously selected neural checkpoints or classical tuning parameters and the same $[-5,5]$ output clipping.

For a comparator $m$, define the relative gain of TF (3 blocks) as
\[
    G_{\mathcal{A}}(m)
    =100\left[1-\frac{\widehat R_{\mathcal{A}}(\mathrm{TF})}{\widehat R_{\mathcal{A}}(m)}\right]
    .
\]
A positive gain indicates lower MSE for TF (3 blocks).

\subsection{Response-Influence Distance by Fine-Scale Energy}\label{app:simulation-response-influence}

We use the same heterogeneous test tasks, pretrained checkpoints, frozen baseline settings, and fine-scale-energy groups $\mathcal{Q}_{t}^{\mathrm{High}}$ and $\mathcal{Q}_{t}^{\mathrm{Low}}$ as in Appendix~\ref{app:simulation-fine-energy}.
The primary analysis uses $N=256$; the remaining context lengths are evaluated as additional checks.

\paragraph{Response-influence distance.}
For method $m$, task $t$, and query location $x$, define the response sensitivity as $J_{m,i}^{(t)}(x)=\partial\widehat{f}_{m}(\bX^{(t)},\bY^{(t)},x)/\partial Y_{i}^{(t)}$.
We summarize the spatial extent of the absolute sensitivities by
\[
    d_{m}^{(t)}(x)
    =\frac{\sum_{i=1}^{N}|J_{m,i}^{(t)}(x)|\,|X_{i}^{(t)}-x|}{\sum_{i=1}^{N}|J_{m,i}^{(t)}(x)|}
    .
\]
This is an average observation-to-query distance, weighted by the magnitude of the prediction's local response dependence.
It need not equal the bandwidth selected by a kernel estimator, nor does it isolate the effect of a possible internal bandwidth-selection step.

For $\mathcal{A}\in\{\mathrm{High},\mathrm{Low}\}$, we average first over the $22$ selected queries in each task and then over the $F=384$ tasks:
\[
    \widehat{d}_{\mathcal{A}}(m)
    =\frac{1}{F}\sum_{t=1}^{F}\frac{1}{|\mathcal{Q}_{t}^{\mathcal{A}}|}
    \sum_{x\in\mathcal{Q}_{t}^{\mathcal{A}}}d_{m}^{(t)}(x)
    .
\]
We also report the ratio $\widehat{d}_{\mathrm{Low}}(m)/\widehat{d}_{\mathrm{High}}(m)$.

\paragraph{Sensitivity computation.}
For TF (3 blocks) and Multiscale MLP, the Jacobian is obtained by automatic differentiation through the entire inference map, including any response-dependent computations and clipping.
For global-bandwidth NW and RBF-KRR, we use analytic response derivatives.
For taskwise NW and the Lepski baseline, which select bandwidths by discrete rules, we differentiate the fitted kernel prediction conditional on its selected bandwidth remaining fixed; the derivative therefore does not measure finite perturbations that cross selection boundaries.
All methods are evaluated on the same held-out contexts and query locations.
The response-influence distance is well defined at all selected query locations for $N=256$ and $N=128$.

\paragraph{Results across context lengths.}
Table~\ref{tab:simulation-response-influence-ratio} reports the Low-to-High ratios for TF (3 blocks), Lepski, and global-bandwidth NW across context lengths.
At $N=256$, TF (3 blocks) gives $\widehat{d}_{\mathrm{High}}=0.15868$ and $\widehat{d}_{\mathrm{Low}}=0.09200$, whereas Lepski gives $0.01200$ and $0.07373$, respectively.
The TF ratios remain below one at all four tested context lengths, while the Lepski ratios exceed one substantially at $N=128$ and $256$.
For comparison, global-bandwidth NW remains close to one at every $N$.
The conclusion for TF is unchanged when the energy-window radius is changed from $1/32$ to either $1/64$ or $1/16$; at $N=256$, its ratios are $0.5824$ and $0.6412$, respectively, compared with $0.5798$ for the primary radius.

\begin{table}[t]
    \centering
    \caption{Low-to-High ratio $\widehat{d}_{\mathrm{Low}}(m)/\widehat{d}_{\mathrm{High}}(m)$ of response-influence distance on heterogeneous tasks.
    Ratios below one indicate a larger response-influence distance in High regions.
    The primary energy-window radius is $1/32$.}
    \label{tab:simulation-response-influence-ratio}
    \small
    \setlength{\tabcolsep}{3pt}
    \begin{tabular}{rrrr}
        \toprule
        $N$ & TF (3 blocks) & Lepski & Global NW \\
        \midrule
        $32$ & 0.8646 & 1.0080 & 1.0074 \\
        $64$ & 0.7362 & 0.9873 & 0.9979 \\
        $128$ & 0.6322 & 3.3844 & 0.9967 \\
        $256$ & 0.5798 & 6.1433 & 0.9963 \\
        \bottomrule
    \end{tabular}
\end{table}

\bibliography{main}
\end{document}